\documentclass{article} % For LaTeX2e
\usepackage{iclr2027_conference,times}

\usepackage{amsmath,amsfonts,bm}

\def\eqref#1{equation~\ref{#1}}
\def\1{\bm{1}}

\DeclareMathAlphabet{\mathsfit}{\encodingdefault}{\sfdefault}{m}{sl}
\SetMathAlphabet{\mathsfit}{bold}{\encodingdefault}{\sfdefault}{bx}{n}

\usepackage{hyperref}
\usepackage{url}

\usepackage{kotex}
\usepackage{multirow}
\usepackage{amsmath}
\usepackage{algorithm}
\usepackage{algpseudocode}
\usepackage{amsfonts}
\usepackage{amsthm}
\usepackage{bm}
\usepackage{anyfontsize}
\usepackage[most]{tcolorbox}
\usepackage{comment}
\usepackage{amssymb}
\usepackage{wrapfig}
\usepackage{needspace}
\newtheorem{theorem}{Theorem}
\usepackage[table]{xcolor}
\usepackage{makecell}

\tcbuselibrary{breakable}

\newtheorem{proposition}{Proposition}
\newtheorem{corollary}{Corollary}
\newtheorem{lemma}{Lemma}
\newtheorem{approximation}{Approximation}
\newtheorem{empirical}{Empirical Support}

\title{Gated Task Arithmetic: Controlling Task-Specific Input Information Flow in Model Merging}

\author{
Seungho Lee$^{1}$, Kyungsu Lee$^{2}$, Zuchi Bazarvaani$^{1}$,
Jeongmin Ahn$^{1}$, Insuk Seo$^{1}$, \\
\textbf{Inho Kang}$^{3}$ \textbf{\& Seung-Hoon Na}$^{1*}$ \\
$^{1}$Ulsan National Institute of Science and Technology \\
\texttt{\{mina9853, sunset, jeongmin0209, insukvomn, nash\}@unist.ac.kr} \\
\AND
\textnormal{$^{2}$Jeonbuk National University} \\
\texttt{ksl@jbnu.ac.kr} \\
\And
\textnormal{$^{3}$Naver Corporation} \\
\texttt{once.ihkang@navercorp.com}
}

\iclrfinalcopy % Uncomment for camera-ready version, but NOT for submission.
\begin{document}

\maketitle

\begin{abstract}

Model merging has emerged as an effective approach for consolidating multiple
task-specific fine-tuned models into a single unified model.
Among existing approaches, data-free merging is particularly attractive as it
does not require access to the original training data.
A central challenge in model merging is to preserve task-specific knowledge
while mitigating interference among task vectors.
However, existing merging methods mainly manipulate task vectors themselves,
without explicitly controlling the input representations on which they operate.
After merging, each task vector may therefore operate on input representations
associated with other tasks, potentially introducing cross-task interference.
In this work, we propose \textbf{Gated Task Arithmetic (GTA)}, a data-free
model merging method that introduces a task-specific input gate for each task
vector.
GTA constructs a gated task vector as
$\widetilde{\bm{\tau}}_t=\bm{\tau}_t\bm{G}_t$ and performs task arithmetic
over the resulting gated task vectors.
We design $\bm{G}_t$ as a \textbf{task-preserving and
interference-suppressing gate (PSI-Gate)}, designed to preserve input
representations associated with its corresponding task while suppressing
those associated with other tasks.
To learn the PSI-Gates without the original training data, we introduce a
\textbf{task-preserving and interference-suppressing surrogate loss
(PSI surrogate loss)} using task-vector-derived surrogate input
representations.
Under row-shared Adam-type updates, we characterize the
identity-preserving spectral bias of finite-step gate optimization
from identity initialization.
Under task-vector Gram covariance estimates, the optimal PSI-Gates
yield the closed-form ACTMat merge.
We extensively evaluate GTA across ViT models with varying numbers of vision
tasks, as well as LLaMA and Qwen2 models fine-tuned on diverse natural
language tasks.
GTA consistently achieves strong merging performance across different model
architectures, scales, and modalities, improving the recovery rate of
task-vector performance by more than 16 percentage points over existing
merging methods in the best case.

\end{abstract}

\section{Introduction}
With the emergence of foundation models, adapting large-scale pretrained
models to diverse downstream tasks has produced numerous task-specific models,
making their separate storage, deployment, and management increasingly
inefficient~\citep{bommasani2022opportunitiesrisksfoundationmodels}.
Model merging offers an effective alternative by constructing a single model
without additional data-intensive training~\citep{NEURIPS2022_70c26937,
pmlr-v162-wortsman22a}, typically by aggregating
``task vectors,'' defined as the parameter differences between a shared base
model and its fine-tuned variants~\citep{ilharco2023editing}.
However, task vectors learned from different tasks may conflict with one
another, as their parameter updates can differ in both direction and magnitude.
Such conflicts give rise to \emph{task interference}, a key challenge in
model merging that can substantially degrade the performance of the merged
model.
%However, task vectors learned from different tasks may conflict with one another, as their directions and magnitudes can differ across parameter dimensions. Such conflicts give rise to \emph{task interference}, a key challenge in model merging that can substantially degrade the performance of the merged model.

To address task interference, extensive work has been conducted on model
merging.
Pruning-based methods remove or rescale interfering components of task
vectors~\citep{yu2024languagemodelssupermario, yadav2023tiesmerging,
deep2024dellamergingreducinginterferencemodel}.
Singular value decomposition (SVD)-based methods mitigate interference by
orthogonalizing task-vector subspaces or adjusting their singular
values~\citep{Gargiulo_2025_CVPR, marczak2025no,
skorobogat2026subspaceboosted}.
Optimization-based methods formulate explicit merging objectives and optimize
merging coefficients, task vectors, or correction directions~\citep{
yang2024adamerging, xiong2025multitaskmodelmergingadaptive,
wei2025modeling, cheng2025startedinterferenceendit}.

However, existing merging methods mainly manipulate task vectors themselves,
without explicitly considering the input representations on which they operate.
A task vector $\bm{\tau}_t$ is originally optimized for its corresponding task
and therefore specializes in the input representations of that task.
After merging, however, each task vector may also operate on input
representations associated with other tasks, potentially introducing
cross-task interference.

\begin{figure}[t]
    \centering
    \includegraphics[width=0.48\linewidth]{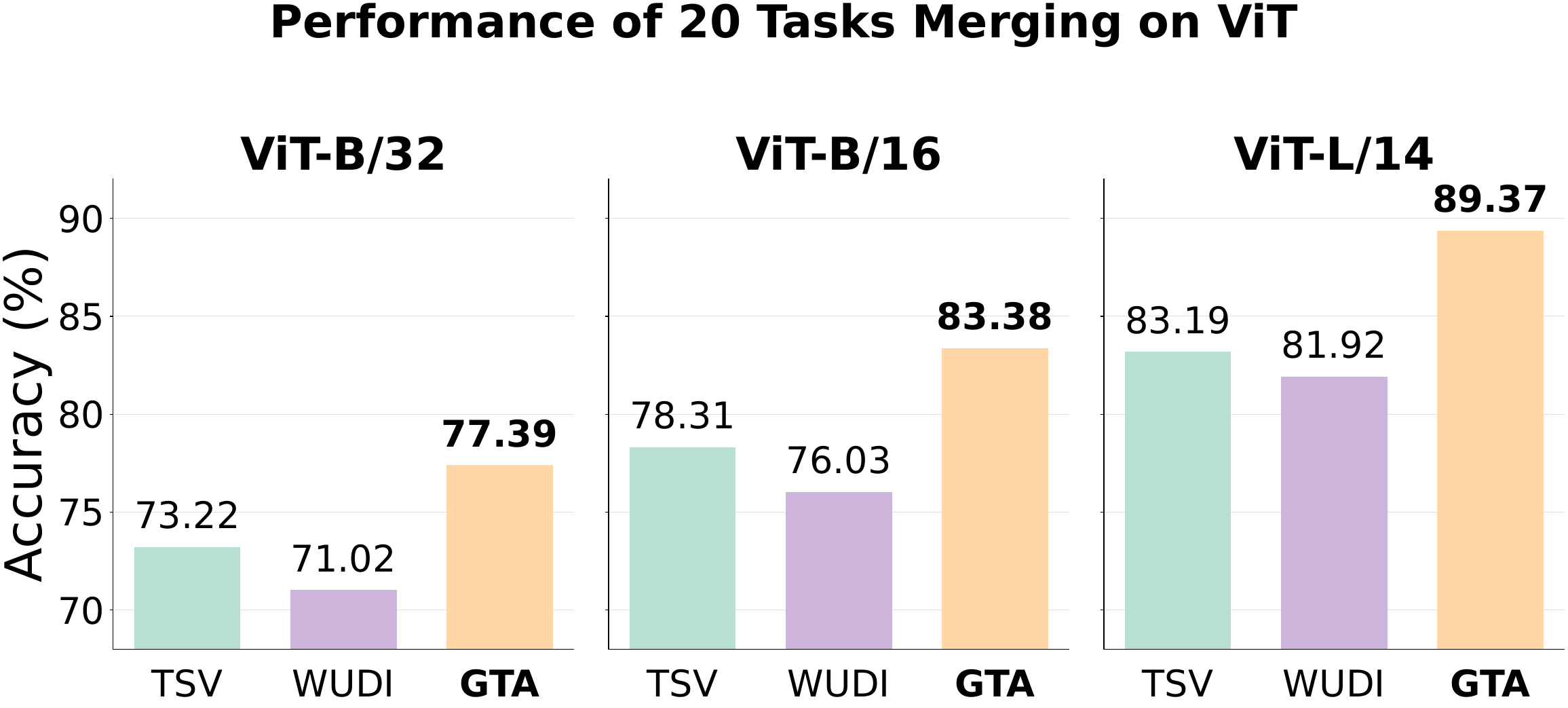}
    \hfill
    \includegraphics[width=0.48\linewidth]{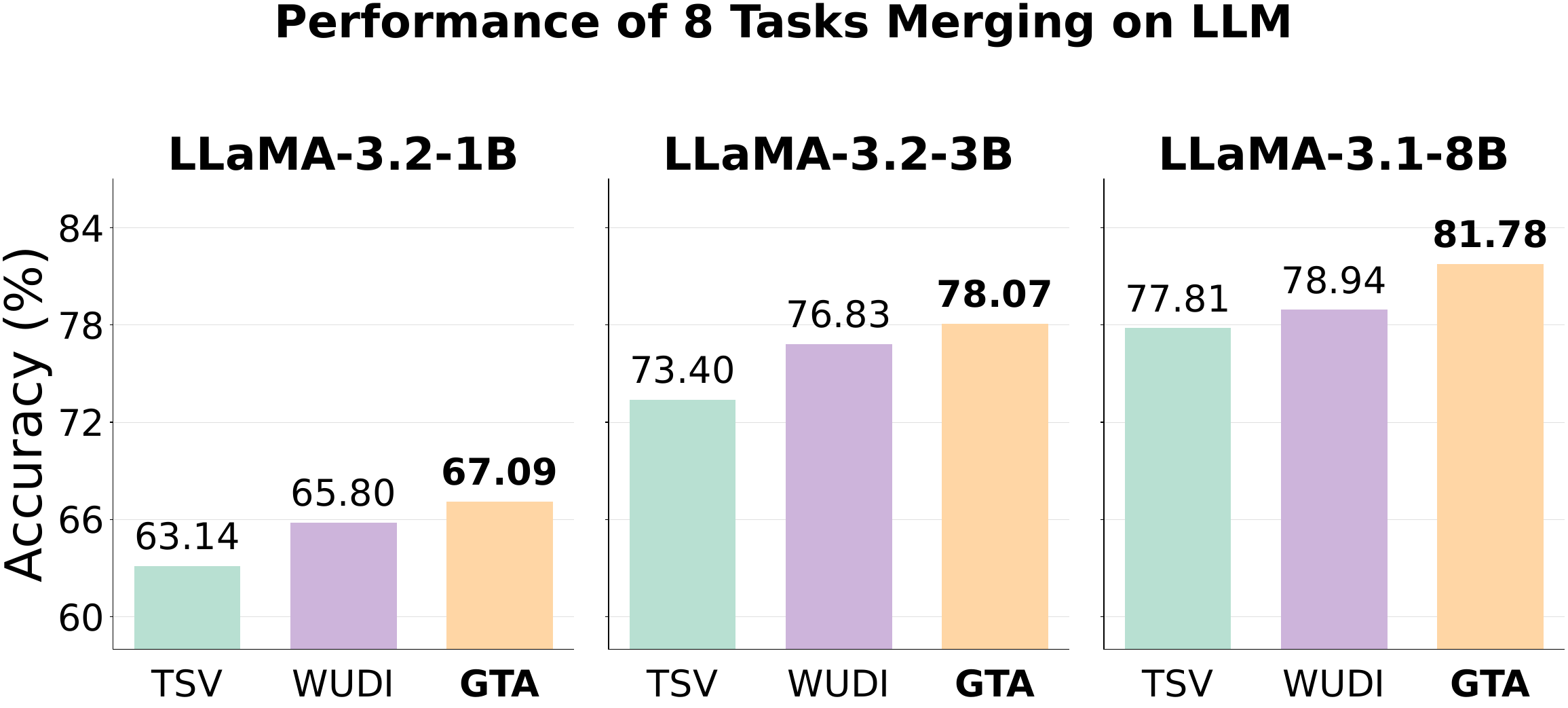}
    \caption{Merging performance across vision and language models using three
ViT model sizes on 20 vision tasks (left) and three LLaMA model sizes on
8 natural language classification tasks (right).
GTA consistently outperforms TSV-Merging and WUDI-Merging across all six
model configurations.}
    \label{fig:intro_graph}
\end{figure}
\begin{comment}
    \caption{Merging performance across vision and language models: ViT models of three sizes fine-tuned on 20 vision tasks (left), and LLaMA models of three sizes fine-tuned on 8 natural language classification tasks (right). TaskGate consistently outperforms TSV-Merging and WUDI-Merging across all six evaluated model configurations.}
\end{comment}

To directly control the input information supplied to each task vector,
we propose \textbf{Gated Task Arithmetic (GTA)}, which introduces a
task-specific input gate $\bm{G}_t$ for each task vector $\bm{\tau}_t$.
Specifically, GTA constructs a gated task vector as $
    \widetilde{\bm{\tau}}_t
    =
    \bm{\tau}_t \bm{G}_t,
$
and merges the resulting gated task vectors as
$
    \bm{\tau}_{\mathrm{GTA}}
    =
    \sum_{t=1}^{T} \widetilde{\bm{\tau}}_t
    =
    \sum_{t=1}^{T} \bm{\tau}_t \bm{G}_t.
$
We design $\bm{G}_t$ as a
\textbf{task-preserving and interference-suppressing gate (PSI-Gate)},
which preserves task-relevant input information while suppressing the
influence of input representations associated with other tasks.
Consequently, each task vector selectively operates on its task-relevant
input information, reducing cross-task interference during merging.

We further introduce a
\textbf{task-preserving and interference-suppressing surrogate loss
(PSI surrogate loss)} to learn each PSI-Gate $\bm{G}_t$ without access
to the original training data.
Using surrogate input representations
$\widehat{\bm{H}}_i$ constructed from task vectors,
the PSI surrogate loss encourages two complementary properties:
task preservation,
$\bm{G}_t\widehat{\bm{H}}_t \approx \widehat{\bm{H}}_t$,
and interference suppression,
$\bm{G}_t\widehat{\bm{H}}_j \approx \bm{0}$ for $j \neq t$.

\begin{comment}
revised 11.19
We further introduce a
\textbf{task-preserving and interference-suppressing surrogate loss
(PSI surrogate loss)} to learn each PSI-Gate $\bm{G}_t$ without access
to the original training data.
The PSI surrogate loss encourages two complementary properties:
task preservation,
$\bm{G}_t\bm{H}_t \approx \bm{H}_t$, and interference suppression,
$\bm{G}_t\bm{H}_j \approx \bm{0}$ for $j \neq t$,
where $\bm{H}_i$ denotes a batch of input representations from task $i$.
\end{comment}

Our contributions are summarized as follows:

\begin{enumerate}
    \item \textbf{Gated Task Arithmetic (GTA)} -
    We formulate model merging through task-vector-specific input information
    flow by equipping each task vector with an independent PSI-Gate and
    merging the gated vectors as
    $\bm{\tau}_{\mathrm{GTA}}=\sum_t\bm{\tau}_t\bm{G}_t$.

\item \textbf{Data-free PSI-Gate learning with finite-step bias} -
We derive surrogate input representations directly from task vectors
and learn PSI-Gates with the PSI surrogate loss, which promotes
task preservation and interference suppression.
Under task-vector Gram covariance estimates, the optimal PSI-Gates
yield the closed-form ACTMat solution~\citep{
hameed2026modelmergingdatafreecovariance}.
We further characterize the identity-preserving spectral bias
of finite-step optimization under row-shared Adam-type updates,
and empirically demonstrate the benefits of finite-step
optimization under entrywise Adam.

\begin{comment}    \item \textbf{Data-free PSI-Gate learning with finite-step bias} -
    We derive surrogate input representations directly from task vectors and
    learn PSI-Gates with the PSI surrogate loss, which promotes task
    preservation and interference suppression. Under task-vector Gram
    covariance estimates and the stated convergence conditions, the
    closed-form ACTMat
    solution~\citep{hameed2026modelmergingdatafreecovariance} corresponds to
    GTA's $K\rightarrow\infty$ limit, whereas finite-step optimization from
    identity retains a preservation-oriented spectral bias.
\end{comment}
   \item \textbf{Strong performance across vision and language models} -
We extensively evaluate GTA across ViT, LLaMA, and Qwen2 models with varying
model sizes and numbers of merged tasks.
GTA achieves strong performance across vision and language settings,
improving the recovery rate of task-vector performance by more than
16 percentage points in the best case.
\end{enumerate}

\section{Related Work}

\textbf{Averaging and weighted-sum-based merging.}
Early methods combine fine-tuned models through parameter averaging or
weighted summation~\citep{NEURIPS2020_fb269786}.
Model Soups~\citep{pmlr-v162-wortsman22a} averages compatible fine-tuned
models, while Fisher Merging~\citep{NEURIPS2022_70c26937} and
RegMean~\citep{jin2023dataless} use Fisher information and input activation
statistics, respectively.
Task Arithmetic~\citep{ilharco2023editing} instead represents task-specific
adaptation as task vectors and combines them through addition and scaling.

\textbf{Pruning-based merging.}
TIES-Merging~\citep{yadav2023tiesmerging} removes small-magnitude components
and resolves sign conflicts, while DARE~\citep{yu2024languagemodelssupermario}
randomly drops and rescales task-vector parameters.
DELLA-Merging~\citep{deep2024dellamergingreducinginterferencemodel} further
uses magnitude-aware stochastic pruning.

\textbf{SVD-based merging.}
TSV-Merging~\citep{Gargiulo_2025_CVPR} reduces interference through
singular-vector removal and whitening, while Isotropic
Merging~\citep{marczak2025no} adjusts the singular-value spectrum over common
and task-specific subspaces.
Subspace Boosting~\citep{skorobogat2026subspaceboosted} addresses rank
collapse by boosting small singular values.
PRIME~\citep{lee-etal-2026-prime} combines ultra-low-rank principal
task vector merging with orthogonal residual projection, while
AlphaMerging~\citep{Bazarvaani_2026_CVPR} projects each task vector
onto the orthogonal complement of the dominant subspace of other tasks
before merging.

\textbf{Optimization-based merging.}
AdaMerging~\citep{yang2024adamerging} learns task- and layer-wise merging
coefficients using unlabeled data, while AWD~\citep{xiong2025multitaskmodelmergingadaptive}
encourages orthogonality among task vectors.
DOGE~\citep{wei2025modeling} formulates merging as constrained optimization,
whereas WUDI-Merging~\citep{cheng2025startedinterferenceendit} constructs
corrected merging directions from task vectors in a data-free manner.

\textbf{Data-free activation-aware merging.}
ACTMat~\citep{hameed2026modelmergingdatafreecovariance} estimates activation
covariances from task-vector Gram matrices for RegMean's activation-matching
objective. GTA learns task-specific input gates $\bm{G}_t$ for
contributions $\bm{\tau}_t\bm{G}_t$ using task-vector-derived surrogate inputs.
Under task-vector Gram covariance estimates, merging the optimal
PSI-Gates recovers the closed-form ACTMat solution.
In practice, GTA uses finite-step Adam optimization from identity
initialization to balance task preservation and interference suppression.

\begin{comment}
\textbf{Data-free activation-aware merging.}
ACTMat~\citep{hameed2026modelmergingdatafreecovariance} estimates activation
covariances from task-vector Gram matrices for RegMean's activation-matching
objective. GTA learns task-specific input gates $\bm{G}_t$ for contributions
$\bm{\tau}_t\bm{G}_t$ using surrogate inputs whose second moments coincide
with these Gram matrices.
Under Theorem~\ref{thm:finite_step_gate}'s assumptions, the limiting GD
merge coincides with closed-form ACTMat, whereas finite-step GD from
identity retains an identity-preserving spectral bias.
More generally, the gate-learning formulation accommodates optimizers
beyond GD, as illustrated by the heavy-ball extension and
adaptive-optimizer experiments in Appendix~\ref{app:finite_step_beyond_gd}.
\end{comment}

\section{Methodology}
\begin{comment}
\subsection{Preliminaries}
Before introducing TaskGate, we briefly define Task Vector and Task Arithmetic~\citep{ilharco2023editing}.

For each task $t \in \mathcal{T}$, the Task Vector is defined as the difference between the fine-tuned model parameters $\bm{W}_t$ and the base model parameters $\bm{W}_{\mathrm{base}}$.
\begin{equation}
\bm{\tau}_t = \bm{W}_t - \bm{W}_{\mathrm{base}} \in \mathbb{R}^{d_{\mathrm{out}} \times d_{\mathrm{in}}}
\label{equ:task_vector}
\end{equation}
Here, $n = \left \lvert \mathcal{T} \right \rvert$. In this paper, Task Vector operations are applied at the matrix level rather than over the entire parameter set.

Task Arithmetic merges multiple Task Vectors by scaling their sum with coefficient $\alpha$.
\begin{equation}
\bm{\tau}_m^{\left ( \mathrm{TA} \right )} = \alpha \sum_{t \in \mathcal{T}}\bm{\tau}_t
\label{equ:task_arithmetic}
\end{equation}
Here, $\bm{\tau}_m$ is used to denote a merged Task Vector.
\end{comment}

\subsection{Preliminaries}

We first review task vectors and Task Arithmetic~\citep{ilharco2023editing}.
For each task $t\in\mathcal{T}$, a task vector is defined as the parameter
difference between the fine-tuned model and its shared base model:
$
    \bm{\tau}_t
    =
    \bm{W}_t-\bm{W}_{\mathrm{base}}
    \in\mathbb{R}^{d_{\mathrm{out}}\times d_{\mathrm{in}}}.
    \label{equ:task_vector}
$
Let $n=|\mathcal{T}|$ denote the number of tasks.
Throughout this paper, task-vector operations are applied independently to
each parameter matrix.

Task Arithmetic constructs a merged task vector by scaling the sum of
individual task vectors:$
    \bm{\tau}_m^{(\mathrm{TA})}
    =
    \alpha\sum_{t\in\mathcal{T}}\bm{\tau}_t,
    \label{equ:task_arithmetic}
$
where $\alpha$ is a scaling coefficient and $\bm{\tau}_m$ denotes the
merged task vector.

\begin{figure}[t]
    \centering
    \begingroup
    \def\MainNoEqEmbedded{1}
    \resizebox{\linewidth}{!}{\input{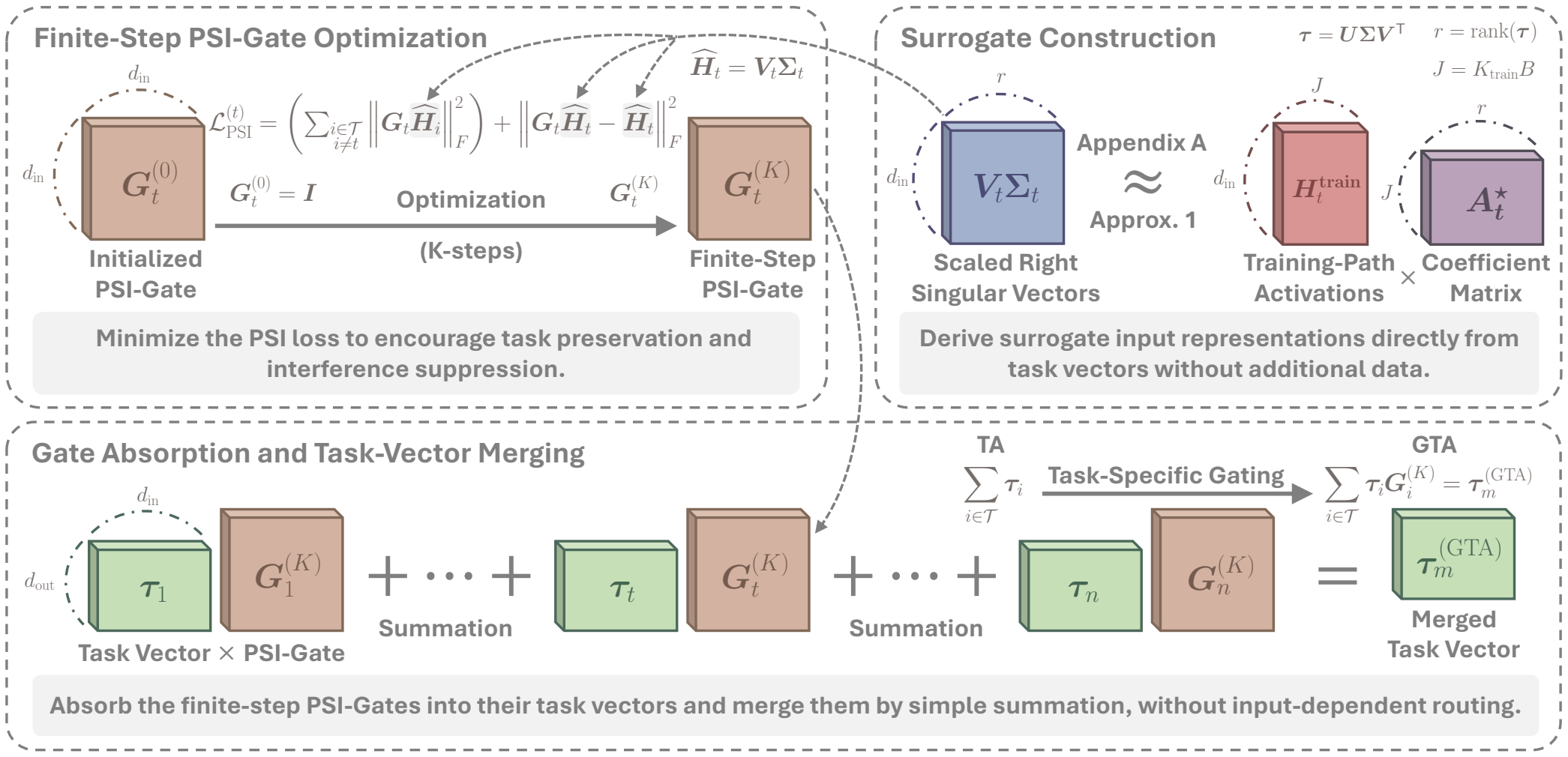}}
    \endgroup
    \setlength{\abovecaptionskip}{0pt}
    \caption{
Overview of \textbf{GTA}. For each task $t$, GTA constructs a data-free surrogate input
representation $\widehat{\bm H}_t=\bm V_t\bm\Sigma_t$
from the scaled right singular vectors of its task vector.
The activation-span relation is exact under the assumptions of
Theorem~\ref{thm:input_activation} and treated as an approximation for practical
checkpoints (Section~\ref{sec:data-free_surrogate_input_representations}).
Each task-preserving and interference-suppressing gate (PSI-Gate)
is initialized with the identity matrix and optimized for $K$
steps to minimize the PSI surrogate loss, which encourages
preservation of its own task's surrogate representation and
suppression of those of other tasks.
The learned gates are absorbed into their task vectors by right
multiplication, and the gated task vectors are merged by summation,
requiring no additional gate computation or input-dependent routing
at inference time.
  }
    \label{fig:taskgate}
\end{figure}

\begin{comment} 
\caption{Overview of TaskGate. TaskGate controls task-vector-specific input information flow with an independent linear gate for each task vector. It constructs a data-free surrogate input representation from each task vector's right singular vectors and singular values, and optimizes the gate to preserve its own surrogate input representation while suppressing those of other tasks. Finally, each optimized gate is absorbed into its corresponding task vector by right multiplication, and the gated task vectors are summed without input-dependent routing at inference time.}
\end{comment}
   
\subsection{Gated Task Arithmetic with PSI-Gates}
We consider an arbitrary linear layer $l$ and omit the layer index $l$
throughout this section for notational simplicity.
Let $\mathcal{D}_t \subseteq \mathbb{R}^{d_{\mathrm{in}}}$ denote the set of
input representations associated with task $t$ at this layer.
For each task $t$, we consider a batch of input representations
$\{\bm{h}_{t,j}\}_{j=1}^{N_t} \subseteq \mathcal{D}_t$ and define
\begin{equation}
    \bm{H}_t
    =
    [\bm{h}_{t,1},\ldots,\bm{h}_{t,N_t}]
    \in \mathbb{R}^{d_{\mathrm{in}}\times N_t}.
\end{equation}

We define \textit{layer-level task interference} as the discrepancy between the
outputs of the merged and task-specific weights on the same task-specific
input representations:
\begin{equation}
    \mathcal{I}(\bm{\tau}_m)
    =
    \sum_{t\in\mathcal{T}}
    \left\|
        (\bm{\tau}_m-\bm{\tau}_t)\bm{H}_t
    \right\|_F^2.
    \label{equ:interference}
\end{equation}
%This measure captures the output mismatch induced by merging on task-specific input representations at a single linear layer.
%A similar output-discrepancy view of interference is used in WUDI~\citep{cheng2025startedinterferenceendit}.

For Task Arithmetic with $\alpha=1$, Eq.~\ref{equ:interference} becomes
$
    \mathcal{I}(\bm{\tau}_m^{(\mathrm{TA})})
    =
    \sum_{t\in\mathcal{T}}
    \left\|
        \sum_{\substack{i\in\mathcal{T},\,i\neq t}}
        \bm{\tau}_i\bm{H}_t
    \right\|_F^2
$.
Thus, for the input representations of task $t$, interference arises from
the task vectors associated with the other tasks.

To control this cross-task interaction, we introduce
\textbf{Gated Task Arithmetic (GTA)}.
For each task vector $\bm{\tau}_t$, GTA introduces an input-side linear gate
$\bm{G}_t\in\mathbb{R}^{d_{\mathrm{in}}\times d_{\mathrm{in}}}$ and defines
the gated task vector as
$
    \widetilde{\bm{\tau}}_t
    =
    \bm{\tau}_t\bm{G}_t
$.
The resulting merged task vector is
$
    \bm{\tau}_m^{(\mathrm{GTA})}
    =
    \sum_{t\in\mathcal{T}}\bm{\tau}_t\bm{G}_t
$.

We design $\bm{G}_t$ as a
\textbf{task-preserving and interference-suppressing gate (PSI-Gate)}.
Ideally, the PSI-Gate for task $t$ should satisfy
\begin{equation}
    \bm{G}_t\bm{H}_i
    =
    \begin{cases}
        \bm{H}_i, & i=t,\\
        \bm{0},   & i\neq t,
    \end{cases}
    \label{equ:psi_ideal}
\end{equation}

corresponding to task preservation and interference suppression,
respectively.
These conditions describe an ideal design objective whose exact
realizability depends on the task subspaces; see
Appendix~\ref{app:psi-gate-feasibility} for the feasibility condition
and an empirical analysis of subspace overlap.

\begin{proposition}[Interference Elimination under Ideal PSI-Gates]
\label{prop:ideal_psi}
If all PSI-Gates satisfy Eq.~\ref{equ:psi_ideal}, the layer-level task
interference of GTA is zero:
$
    \mathcal{I}(\bm{\tau}_m^{(\mathrm{GTA})})=0
$.
\end{proposition}

\noindent
This follows because, for each task $t$,
$\bm{G}_t\bm{H}_t=\bm{H}_t$ and
$\bm{G}_i\bm{H}_t=\bm{0}$ for all $i\neq t$.

\subsection{Data-Free Surrogate Input Representations}
\label{sec:data-free_surrogate_input_representations}

The ideal PSI-Gate conditions require task-specific input
representations $\bm{H}_t$, which are unavailable in
data-free model merging.
We therefore derive surrogate input representations
directly from task vectors, based on the following
exact connection under a restricted class of AdamW updates.

\begin{comment}
\subsection{Data-Free Surrogate Input Representations}

The ideal PSI-Gate conditions require task-specific input
representations $\bm{H}_t$, which are unavailable in data-free
model merging.
We therefore derive surrogate input information directly
from task vectors, motivated by the following exact connection
under plain SGD.
\end{comment}

\begin{theorem}[Input-Activation Representation of Task Vectors]
\label{thm:input_activation}
Consider a linear layer $\bm{z}=\bm{W}\bm{h}$
with a task vector
$\bm{\tau}=\bm{W}_K-\bm{W}_0
=\bm{U}\bm{\Sigma}\bm{V}^{\top}$
of rank $r$.
Let $\bm{H}^{\mathrm{train}}\in
\mathbb{R}^{d_{\mathrm{in}}\times J}$
collect input activations along the fine-tuning
trajectory, where $J=KB$ for $K$ updates
with batch size $B$.

Assume that the layer input is independent of
$\bm{W}$ and that the loss depends on $\bm{W}$
only through $\bm{z}$. Suppose the weights are updated using AdamW
(Algorithm~\ref{alg:adamw_matrix})
with zero weight decay and ``row-shared'' adaptive scaling,
$\bm{D}_k=\bm{a}_k\bm{1}^{\top}$,
where $\bm{D}_k$ denotes the adaptive scaling matrix
and $\bm{a}_k\in\mathbb{R}^{d_{\mathrm{out}}}$
contains one scaling factor per output row.

Then there exists a coefficient matrix
$\bm{A}\in\mathbb{R}^{J\times r}$ such that
\begin{equation}
\bm{V}\bm{\Sigma}
=
\bm{H}^{\mathrm{train}}\bm{A}.
\label{eq:input_activation_representation}
\end{equation}
Plain SGD is recovered as a special case with
$\beta_1=0$ and $\bm{D}_k=\bm{1}\bm{1}^{\top}$.
\end{theorem}

The AdamW update rule and row-shared adaptive scaling
are detailed in Appendix~\ref{app:adamw_details}.
The proof of Theorem~\ref{thm:input_activation},
based on the residual-inclusive AdamW analysis,
is provided in Appendix~\ref{sec:proof_of_theorem1}.
Under the stated conditions, the columns of
$\bm{V}\bm{\Sigma}$ are gradient-weighted
linear combinations of training-path input activations,
yielding the following corollary.

\begin{corollary}[Task-Vector-Derived Surrogate Input Representation]
\label{cor:surrogate_representation}
For task $t$, define
$\widehat{\bm{H}}_t:=\bm{V}_t\bm{\Sigma}_t$.
Under the assumptions of
Theorem~\ref{thm:input_activation},
there exists a coefficient matrix $\bm{A}_t$
such that
\begin{equation}
\widehat{\bm{H}}_t
=
\bm{H}^{\mathrm{train}}_t\bm{A}_t,
\label{equ:surrogate_representation}
\end{equation}
where $\bm{H}^{\mathrm{train}}_t$ collects
training-path input activations for task $t$.
Thus, the columns of $\widehat{\bm{H}}_t$
lie in the span of these activations.
\end{corollary}

\begin{comment}
    \begin{corollary}[Task-Vector-Derived Surrogate Input Representation]
\label{cor:surrogate_representation}
For task $t$, define
$\widehat{\bm{H}}_t:=\bm{V}_t\bm{\Sigma}_t$.
Under the assumptions of
Theorem~\ref{thm:activation_representation},
\begin{equation}
    \widehat{\bm{H}}_t
    =
    \bm{H}^{\mathrm{train}}_t\bm{A}_t,
    \label{equ:surrogate_representation}
\end{equation}
where $\bm{H}^{\mathrm{train}}_t$ collects training-path
input activations for task $t$.
Thus, the columns of $\widehat{\bm{H}}_t$ lie
in the span of these activations.
\end{corollary}
\end{comment}
Our LLaMA and Qwen2 checkpoints were fine-tuned
using AdamW with zero weight decay and \textit{entrywise}
adaptive scaling. Thus, the conditions for the exact
representation in Theorem~\ref{thm:input_activation}
and Corollary~\ref{cor:surrogate_representation}
are not satisfied. Instead, Lemma~\ref{lem:adamw_representation}
in Appendix~\ref{sec:proof_of_theorem1} gives
\begin{equation}
\bm{V}_t\bm{\Sigma}_t
+\bm{R}_{\mathrm{scale},t}
=
\bm{H}_t^{\mathrm{train}}\bm{A}_t,
\end{equation}
where $\bm{R}_{\mathrm{scale},t}$ arises from
entrywise adaptive scaling.
Computing this residual requires fine-tuning
trajectory information, including gradients
and optimizer states, which is unavailable
in data-free model merging.
We therefore adopt the following approximation.

\begin{approximation}[Data-Free Input-Activation Approximation under AdamW]
\label{app:datafree_surrogate_representation_AdamW}
For AdamW-trained checkpoints with zero weight decay,
we assume that the task-vector-derived surrogate
$\widehat{\bm{H}}_t=\bm{V}_t\bm{\Sigma}_t$
is approximately representable within the span
of training-path input activations:
\begin{equation}
\widehat{\bm{H}}_t
\approx
\bm{H}_t^{\mathrm{train}}\bm{A}_t^\star,
\end{equation}
where $\bm{A}_t^\star$ is a least-squares
coefficient matrix.
This approximation requires only the component
of $\bm{R}_{\mathrm{scale},t}$ outside the
training-path activation span to be small,
rather than the entire residual.
\end{approximation}

We examine this approximation empirically in
Appendix~\ref{sec:theorem1_beyond_sgd}
through controlled projection-error measurements,
an activation-span projection ablation,
and task-specific input alignment analysis.
Standard GTA constructs $\widehat{\bm{H}}_t$
directly from task vectors, without accessing
training activations or fine-tuning trajectory information.

\subsection{PSI Surrogate Loss}

Using the surrogate input representations
$\{\widehat{\bm{H}}_i\}_{i\in\mathcal{T}}$, we learn each PSI-Gate
$\bm{G}_t$ with two complementary objectives: task preservation and
interference suppression.

\paragraph{Task preservation.}
To preserve the input information associated with task $t$, we define the
task-preservation loss as
$\mathcal{L}_{\mathrm{pre}}^{(t)}
=
\|\bm{G}_t\widehat{\bm{H}}_t-\widehat{\bm{H}}_t\|_F^2$.
This loss encourages the PSI-Gate to retain the task-specific input
information encoded in $\widehat{\bm{H}}_t$.

\paragraph{Interference suppression.}
To suppress input information associated with other tasks, we define the
interference-suppression loss as
$\mathcal{L}_{\mathrm{sup}}^{(t)}
=
\sum_{i\in\mathcal{T},\,i\neq t}
\|\bm{G}_t\widehat{\bm{H}}_i\|_F^2$.
This loss encourages the PSI-Gate to suppress input information encoded in
the surrogate representations of the other tasks.

\paragraph{PSI surrogate loss.}
Combining the two objectives, we define the
\textbf{task-preserving and interference-suppressing surrogate loss
(PSI surrogate loss)} as
\begin{equation}
    \mathcal{L}_{\mathrm{PSI}}^{(t)}
    =
    \mathcal{L}_{\mathrm{pre}}^{(t)}
    +
    \mathcal{L}_{\mathrm{sup}}^{(t)}.
    \label{equ:psi_loss}
\end{equation}
The PSI surrogate loss encourages the PSI-Gate to approximate the ideal
conditions in Eq.~\ref{equ:psi_ideal} using only information derived from
the task vectors, without access to the original training data.

\subsection{Gate Optimization and Gated Merging}

We initialize each PSI-Gate with the identity matrix,
$\bm{G}_t^{(0)}=\bm{I}$, and optimize only the gates
using Adam with zero weight decay, keeping the task
vectors and surrogate input representations fixed.

As in Algorithm~\ref{alg:adamw_matrix}, standard Adam
uses entrywise adaptive scaling
(Eq.~\ref{eq:entrywise_scaling}).
To analyze finite-step optimization, we instead
consider Adam-type updates with row-shared
adaptive scaling,
$\bm{D}_{t,k}=\bm{a}_{t,k}\bm{1}^{\top}$.
Let $\bm{\Gamma}_{t,k}
=\nabla_{\bm{G}_t}\mathcal{L}_{\mathrm{PSI}}^{(t)}
(\bm{G}_t^{(k-1)})$.
The updates are
\begin{equation}
\begin{aligned}
\bm{M}_{t,k}
&=\beta_1\bm{M}_{t,k-1}
+(1-\beta_1)\bm{\Gamma}_{t,k},\\
\bm{G}_t^{(k)}
&=\bm{G}_t^{(k-1)}
-\zeta\operatorname{diag}(\bm{a}_{t,k})
\widehat{\bm{M}}_{t,k},
\end{aligned}
\label{eq:row_shared_adam_update}
\end{equation}
where $\widehat{\bm{M}}_{t,k}
=\bm{M}_{t,k}/(1-\beta_1^k)$,
$\bm{M}_{t,0}=\bm{0}$, and $\zeta>0$
is the learning rate.

Although the PSI surrogate loss admits a closed-form
solution, GTA performs finite-step gate optimization
from identity initialization.
The following theorem characterizes the resulting
identity-preserving spectral bias under row-shared
adaptive scaling.

\begin{comment}
We initialize each PSI-Gate with the identity matrix,
$\bm{G}_t^{(0)}=\bm{I}$, and optimize only the gate with Adam (weight decay $\lambda=0$)
while keeping the task vectors and surrogate input
representations fixed.
To characterize finite-step optimization analytically,
we consider full-batch GD and heavy-ball momentum:
\[
\begin{aligned}
\bm{G}_t^{(k+1)}
&=
\bm{G}_t^{(k)}
-
\zeta\nabla_{\bm{G}_t}
\mathcal{L}_{\mathrm{PSI}}^{(t)}
\bigl(\bm{G}_t^{(k)}\bigr) \\
&\quad
+
\beta\bigl(
    \bm{G}_t^{(k)}-\bm{G}_t^{(k-1)}
\bigr),
\qquad k\geq0,
\end{aligned}
\]
where $\zeta>0$ is the constant learning rate and
$\beta\in[0,1)$ is the momentum coefficient.
We set
$\bm{G}_t^{(-1)}=\bm{G}_t^{(0)}=\bm{I}$,
so the first update has no momentum contribution.
Setting $\beta=0$ recovers GD.

Although the PSI surrogate loss admits a closed-form
solution, GTA performs a finite number of optimization
steps from the identity initialization.
The following theorem characterizes how this initialization
persists under finite-step GD and heavy-ball momentum.
The complete statement and proof are provided in
Appendix~\ref{sec:finite_step_analysis}.
\end{comment}

%Consider Adam-type updates with zero weight decay, zero-initialized moments, and row-shared adaptive scaling $\bm{D}_{t,k}=\bm{a}_{t,k}\bm{1}^{\top}$, where $\bm{a}_{t,k}$ has positive entries. Starting from $\bm{G}_t^{(0)}=\bm{I}$, the gate after $K$ updates satisfies

\begin{theorem}[Identity-Preserving Bias of Finite-Step Optimization]
\label{thm:finite_step_gate}
Let $\bm{G}_t^*=\bm{C}_t\bm{S}^{-1}$ denote
the optimal PSI-Gate, where
$\bm{C}_t=\widehat{\bm{H}}_t
\widehat{\bm{H}}_t^\top$ and
$\bm{S}=\sum_{i\in\mathcal{T}}\bm{C}_i
\succ\bm{0}$.

Under the row-shared Adam-type updates in
Eq.~\ref{eq:row_shared_adam_update},
with positive scaling factors and identity
initialization, the gate after $K$ updates satisfies
\begin{equation}
\bm{G}_t^{(K)}
=
\bm{G}_t^*
+
\sum_{j=1}^{d_{\mathrm{in}}}
\bm{e}_j\bm{e}_j^\top
(\bm{I}-\bm{G}_t^*)p_{t,j,K}(\bm{S}),
\label{equ:finite_step_gate}
\end{equation}
where $\bm{e}_j$ is the $j$th standard basis
vector and $p_{t,j,K}$ is a row-specific
polynomial determined by the first-moment
updates and adaptive scaling factors.

For any fixed finite $K$ and fixed scaling
sequence, $p_{t,j,K}(0)=1$ and
$\lim_{x\to0}p_{t,j,K}(x)=1$.

As a special case, setting $\beta_1=0$
and $\bm{D}_{t,k}=\bm{1}\bm{1}^{\top}$
recovers GD, yielding
\begin{equation}
\bm{G}_t^{(K)}
=
\bm{G}_t^*
+
(\bm{I}-\bm{G}_t^*)
(\bm{I}-2\zeta\bm{S})^K.
\label{equ:finite_step_gate_gd}
\end{equation}
\end{theorem}
The complete analysis and proof are provided in
Appendix~\ref{sec:finite_step_analysis}.

Theorem~\ref{thm:finite_step_gate} shows that,
under row-shared Adam-type updates, finite-step
optimization retains an identity-preserving bias.
For a fixed optimization budget and realized scaling
sequence, the displacement from identity is
attenuated along sufficiently small-eigenvalue
directions of $\bm{S}$.
This result characterizes the finite-step behavior
without requiring convergence to the optimal gate.

\begin{comment}
    Theorem~\ref{thm:finite_step_gate} shows that,
under row-shared Adam-type updates, finite-step
optimization retains an identity-preserving bias.
For a fixed optimization budget and realized scaling
sequence, the displacement from identity is attenuated
along sufficiently small-eigenvalue directions of
$\bm{S}$.
However, the row-specific residual polynomials
do not necessarily exhibit monotone decay or convergence.
\end{comment}

The optimal PSI-Gate,
$\bm{G}_t^*=\bm{C}_t\bm{S}^{-1}$,
is independent of the optimizer.
When task-vector Gram matrices are used as the
covariance estimates of
ACTMat~\citep{hameed2026modelmergingdatafreecovariance},
merging the optimal gates yields the
closed-form ACTMat solution.

\begin{empirical}[Finite-Step Optimization under Entrywise Adam]
\label{emp:finite_step_adam}
Theorem~\ref{thm:finite_step_gate} characterizes
finite-step optimization under row-shared Adam-type
updates. Since GTA uses entrywise Adam scaling,
the same polynomial representation is not guaranteed.

As shown in Appendix~\ref{app:finite_step_beyond_gd},
finite-step gates learned with Adam and momentum GD
achieve higher merging accuracy than closed-form
ACTMat across three ViT-B/32 task settings.
For Adam, increasing the update budget from
$K=300$ to $K=1200$ reduces the PSI surrogate
loss but increases preservation loss and decreases
merging accuracy in all three settings.
These results support the role of finite-step
optimization in balancing task preservation
and interference suppression under entrywise Adam.
\end{empirical}

\begin{comment}
\begin{empirical}[Finite-Step Optimization under Entrywise Adam]
\label{emp:finite_step_adam}
Theorem~\ref{thm:finite_step_gate} characterizes
finite-step optimization under row-shared Adam-type
updates. Although GTA uses entrywise Adam scaling,
which need not satisfy the row-shared condition,
the experiments in Appendix~\ref{app:finite_step_beyond_gd}
show that finite-step gates learned with Adam and
momentum GD outperform closed-form ACTMat across
three ViT-B/32 task settings.

For Adam, increasing the update budget from
$K=300$ to $K=1200$ consistently reduces the
PSI surrogate loss but increases preservation
loss and decreases merging accuracy.
These results support the effectiveness of
finite-step optimization under entrywise Adam,
without assuming the row-wise polynomial dynamics
of Theorem~\ref{thm:finite_step_gate}.
\end{empirical}
\end{comment}

\begin{comment}
Appendix~\ref{app:finite_step_beyond_gd} complements this
analysis with momentum-GD and Adam experiments across
three ViT-B/32 task settings.
Finite-step gates learned with either optimizer achieve
higher merging accuracy than closed-form ACTMat.
Within Adam, increasing the update budget from $K=300$
to $K=1200$ reduces the PSI surrogate loss while increasing
preservation loss and decreasing accuracy in all three
settings.
These results empirically support the role of the finite
optimization budget in balancing task preservation and
interference suppression under Adam, whose adaptive updates
need not follow the residual-polynomial dynamics above.
\end{comment}

After $K$ optimization steps, GTA constructs the merged
task vector as
\begin{equation}
    \bm{\tau}_m^{(\mathrm{GTA})}
    =
    \sum_{t\in\mathcal{T}}
    \bm{\tau}_t\bm{G}_t^{(K)}.
    \label{equ:final_gta}
\end{equation}
The merged task vector is then added to the base model
parameters to obtain the final merged model.
Since each PSI-Gate is absorbed into its corresponding
task vector through matrix multiplication, GTA requires
no input-dependent routing or additional modules at
inference time.

\section{Experiments}

\subsection{Settings}

\paragraph{Models \& Datasets}
We evaluate GTA across diverse task types, model architectures, and model
sizes using models fine-tuned on vision, natural language classification,
and reasoning tasks.
We first use task-specific fine-tuned models provided by
\emph{FusionBench}~\citep{tang2025fusionbench} to evaluate the merging of
ViT~\citep{dosovitskiy2021an} models across 20 vision tasks.
We also evaluate LLaMA~\citep{grattafiori2024llama3herdmodels} models
fine-tuned on 8 natural language classification tasks to examine merging
performance across different model sizes, including LLaMA-3.2-1B,
LLaMA-3.2-3B, and LLaMA-3.1-8B.
To extend our evaluation beyond classification to natural language reasoning,
we merge Qwen2-7B~\citep{yang2024qwen2technicalreport} models fine-tuned on
5 reasoning datasets with chain-of-thought (CoT) reasoning.
Together, these settings evaluate GTA across a range of model merging
scenarios rather than a single task type or model family.
Details of the models and datasets are provided in
Appendix~\ref{sec:models_and_datasets}.

\paragraph{Hyperparameters}
We configure the main hyperparameters of the comparison methods and GTA as
follows.
For Task Arithmetic (TA)~\citep{ilharco2023editing}, we set the merging
coefficient to $\alpha=1/n$, where $n$ is the number of tasks being merged.
This experimental setting differs from the reference setting $\alpha=1$
used in our interference analysis.
For TIES~\citep{yadav2023tiesmerging}, we retain a fraction of $0.2$ of the
task-vector parameters after pruning.
For Task Singular Vectors (TSV)~\citep{Gargiulo_2025_CVPR}, we set the rank
used for merging to $r/n$, while for Subspace
Boosting~\citep{skorobogat2026subspaceboosted}, we use $\beta=0.0$ to control
singular-value flattening.
For WUDI~\citep{cheng2025startedinterferenceendit}, we follow the
hyperparameter settings reported in the original paper.
For \textbf{GTA}, we initialize each PSI-Gate with the identity matrix and
optimize only the gates while keeping the task vectors and their surrogate
input representations fixed.
Specifically, we minimize the PSI surrogate loss in
Eq.~\ref{equ:psi_loss} using Adam~\citep{kingma2017adammethodstochasticoptimization}
for $K=300$ gate updates with a learning rate of $\zeta=10^{-3}$.
For ACTMat~\citep{hameed2026modelmergingdatafreecovariance},
we follow the official implementation with $\alpha=1$ and
default \texttt{torch.linalg.pinv} settings, without jitter or damping.

\paragraph{Evaluation Metrics}
We evaluate task performance using accuracy (ACC) for vision and
natural language classification, and exact match (EM) for natural
language reasoning.
For the 20 vision tasks, we follow the task-specific evaluation
procedures provided by FusionBench.
For the 8 natural language classification tasks, we implement label
prediction in a custom evaluation loop using Transformers and PyTorch,
following the candidate-scoring principle of the
\emph{LM Evaluation Harness}~\citep{eval-harness}.
We predict the label by taking the argmax over the logits of
single-token candidate labels at the answer position and compute
accuracy against the ground-truth labels.
For the 5 natural language reasoning tasks, we extract final answers
from generated text using the designated answer markers and compute
EM against the reference answers.

We additionally introduce \textbf{Task Recovery Rate (TRR)} as a complementary
metric to quantify how much of the performance gain from fine-tuning is
preserved after merging.
Absolute accuracy alone does not distinguish the base model's existing
capabilities from the additional gains obtained through fine-tuning.
In particular, when the base model already achieves high accuracy on a task,
a merged model may retain high accuracy even if much of the fine-tuning gain
is lost.
TRR therefore normalizes the improvement of the merged model over the base
model by the corresponding improvement of the task-specific fine-tuned model.
Let $\operatorname{ACC}_t(\bm{W})$ denote the accuracy of a model with
parameters $\bm{W}$ on task $t$, and let $\bm{W}_{\mathrm{base}}$,
$\bm{W}_t$, and $\bm{W}_m$ denote the parameters of the base model,
the model fine-tuned on task $t$, and the merged model, respectively.
We define TRR as
\begin{equation}
\operatorname{TRR}_t(\bm{W}_m)
=
\frac{
    \operatorname{ACC}_t(\bm{W}_m)
    -
    \operatorname{ACC}_t(\bm{W}_{\mathrm{base}})
}{
    \operatorname{ACC}_t(\bm{W}_t)
    -
    \operatorname{ACC}_t(\bm{W}_{\mathrm{base}})
}.
\label{equ:trr}
\end{equation}
When the fine-tuned model outperforms the base model, TRR represents the
fraction of the fine-tuning gain recovered by the merged model.
A TRR of $0$ indicates performance equal to that of the base model, whereas
a TRR of $1$ indicates performance equal to that of the task-specific
fine-tuned model.
TRR therefore provides a relative measure for comparing merging performance
across tasks with different base accuracies and fine-tuning gains.
However, when the fine-tuning gain is small, even a minor difference in
accuracy can cause a large change in TRR.
We therefore report and interpret TRR together with absolute accuracy.
TRR is undefined when the fine-tuned and base models have equal accuracy,
since its denominator is zero.

\subsection{Results}

\begin{table}[ht]
    \centering
    \renewcommand{\arraystretch}{1.1}
    \resizebox{\textwidth}{!}{
    \begin{tabular}{l|ccc|ccc|ccc}
        \hline
        \rowcolor{blue!10}
        & \multicolumn{3}{c|}{\textbf{ViT-B/32}} & \multicolumn{3}{c|}{\textbf{ViT-B/16}} & \multicolumn{3}{c}{\textbf{ViT-L/14}} \\
        \cline{2-10}
        \rowcolor{blue!10}
        \multirow{-2}{*}{\textbf{Method}} & \textbf{8 Tasks} & \textbf{14 Tasks} & \textbf{20 Tasks} & \textbf{8 Tasks} & \textbf{14 Tasks} & \textbf{20 Tasks}& \textbf{8 Tasks} & \textbf{14 Tasks} & \textbf{20 Tasks} \\
        \hline \hline
        \rowcolor{cyan!5}
        \multicolumn{10}{l}{\textbf{Non-Merged}} \\
        \hline
        \textit{Base} & 48.08 & 56.94 & 55.65 & 55.36 & 61.97 & 59.85 & 64.93 & 69.10 & 65.61 \\
        \hline
        \textit{Fine-Tuned} & 90.38 & 90.38 & 89.77 & 92.38 & 91.33 & 91.62 & 94.30 & 93.37 & 93.52 \\
        \hline \hline
        \rowcolor{cyan!5}
        \multicolumn{10}{l}{\textbf{Merged}} \\
        \hline
        \multirow{2}{*}{TA}
        & 66.32 & 65.36 & 61.10 & 72.33 & 69.75 & 64.81 & 79.87 & 77.53 & 71.15 \\
        & \textcolor{gray}{(43.1\%)} & \textcolor{gray}{(25.2\%)} & \textcolor{gray}{(16.0\%)} & \textcolor{gray}{(45.8\%)} & \textcolor{gray}{(26.5\%)} & \textcolor{gray}{(15.6\%)} & \textcolor{gray}{(50.9\%)} & \textcolor{gray}{(34.7\%)} & \textcolor{gray}{(19.8\%)} \\
        \hline
        \multirow{2}{*}{TIES}
        & 69.59 & 62.33 & 54.42 & 78.24 & 67.31 & 59.87 & 82.49 & 74.84 & 65.08 \\
        & \textcolor{gray}{(50.9\%)} & \textcolor{gray}{(16.1\%)} & \textcolor{gray}{-(3.6\%)} & \textcolor{gray}{(61.8\%)} & \textcolor{gray}{(18.2\%)} & \textcolor{gray}{(0.1\%)}  & \textcolor{gray}{(59.8\%)} & \textcolor{gray}{(23.6\%)} & \textcolor{gray}{(-1.9\%)} \\
        \hline
        \multirow{2}{*}{TSV}
        & 83.07 & 78.79 & 73.22 & 87.10 & 82.13 & 78.31 & 90.57 & 88.21 & 83.19 \\
        & \textcolor{gray}{(82.7\%)} & \textcolor{gray}{(65.4\%)} & \textcolor{gray}{(51.5\%)} & \textcolor{gray}{(85.7\%)} & \textcolor{gray}{(68.7\%)} & \textcolor{gray}{(58.1\%)} & \textcolor{gray}{(87.3\%)} & \textcolor{gray}{(78.7\%)} & \textcolor{gray}{(63.0\%)} \\
        \hline
        Subspace & 84.04 & 77.32 & 70.19 & 89.03 & 81.75 & 73.55 & 91.57 & 88.33 & 80.71 \\
        Boosting & \textcolor{gray}{(85.0\%)} & \textcolor{gray}{(61.0\%)} & \textcolor{gray}{(42.6\%)} & \textcolor{gray}{(91.0\%)} & \textcolor{gray}{(67.4\%)} & \textcolor{gray}{(43.1\%)} & \textcolor{gray}{(90.7\%)} & \textcolor{gray}{(79.2\%)} & \textcolor{gray}{(54.1\%)} \\
        \hline
        \multirow{2}{*}{WUDI}
        & 84.60 & 79.49 & 71.02 & 89.15 & 83.77 & 76.03 & 92.24 & 89.50 & 81.92 \\
        & \textcolor{gray}{(86.3\%)} & \textcolor{gray}{(67.4\%)} & \textcolor{gray}{(45.1\%)} & \textcolor{gray}{(91.3\%)} & \textcolor{gray}{(74.3\%)} & \textcolor{gray}{(50.9\%)} & \textcolor{gray}{(93.0\%)} & \textcolor{gray}{(84.1\%)} & \textcolor{gray}{(58.4\%)} \\
        \hline
        \multirow{2}{*}{ACTMat}
        & 82.83 & 76.96 & 72.23 & 88.83 & 81.24 & 78.23 & 92.10 & 89.33 & 85.94 \\
        & \textcolor{gray}{(82.2\%)} & \textcolor{gray}{(59.9\%)} & \textcolor{gray}{(48.6\%)} & \textcolor{gray}{(90.4\%)} & \textcolor{gray}{(65.6\%)} & \textcolor{gray}{(57.9\%)} & \textcolor{gray}{(92.5\%)} & \textcolor{gray}{(83.4\%)} & \textcolor{gray}{(72.8\%)} \\
        \hline
        \rowcolor{gray!8}
        & \textbf{86.51} & \textbf{81.60} & \textbf{77.39} & \textbf{90.28} & \textbf{85.22} & \textbf{83.38} & \textbf{93.09} & \textbf{91.13} & \textbf{89.37} \\
        \rowcolor{gray!8}
        \multirow{-2}{*}{\textbf{GTA}}
        & \textcolor{gray}{\textbf{(90.8\%)}} & \textcolor{gray}{\textbf{(73.8\%)}} & \textcolor{gray}{\textbf{(63.7\%)}} & \textcolor{gray}{\textbf{(94.3\%)}} & \textcolor{gray}{\textbf{(79.2\%)}} & \textcolor{gray}{\textbf{(74.1\%)}} & \textcolor{gray}{\textbf{(95.9\%)}} & \textcolor{gray}{\textbf{(90.8\%)}} & \textcolor{gray}{\textbf{(85.1\%)}} \\
        \hline
    \end{tabular}
    }
    \caption{Model merging performance on vision tasks using ViT-B/32,
    ViT-B/16, and ViT-L/14. Each column reports the average accuracy (\%)
    over the corresponding set of 8, 14, or 20 tasks. Gray values in
    parentheses indicate the Task Recovery Rate (TRR, \%), computed using
    the average accuracies of the merged, base, and task-specific fine-tuned
    models. \textit{Base} and \textit{Fine-Tuned} provide non-merged reference
    results.}
    \label{tab:main_clip}
\end{table}

\begin{comment}
 \caption{
    Model merging performance on vision tasks using ViT-B/32, ViT-B/16, and ViT-L/14. Each column reports the average accuracy (\%) across the corresponding set of 8, 14, or 20 tasks. Gray values in parentheses indicate the Task Recovery Rate (TRR, \%), computed from the corresponding average accuracies of the merged, base, and task-specific fine-tuned models. \textit{Base} and \textit{Fine-Tuned} provide non-merged reference results.}
\end{comment}
    
\begin{table}[ht]
    \centering
    \renewcommand{\arraystretch}{1.1}
    \resizebox{0.70\textwidth}{!}{
    \begin{tabular}{l|ccccc|c}
        \hline
        \rowcolor{blue!10}
        \textbf{Method} & \textbf{GSM8K} & \textbf{SQA} & \textbf{OBQA} & \textbf{E-SNLI} & \textbf{ECQA} & \textbf{Avg.} \\
        \hline \hline
        \rowcolor{cyan!5}
        \multicolumn{7}{l}{\textbf{Non-Merged}} \\
        \hline
        \textit{Base} & 18.20 & 62.30 & 78.60 & 71.97 & 67.59 & 59.73  \\
        \hline
        \textit{Fine-Tuned} & 76.04 & 74.24 & 88.60 & 90.60 & 79.54 & 81.80  \\
        \hline \hline
        \rowcolor{cyan!5}
        \multicolumn{7}{l}{\textbf{Merged}} \\
        \hline
        \multirow{2}{*}{TA}
        & 75.82 & 72.34 & 82.60 & 89.99 & 76.94 & 79.54  \\
        & \textcolor{gray}{(99.6\%)}  & \textcolor{gray}{(84.1\%)}   & \textcolor{gray}{(40.0\%)}   & \textcolor{gray}{(96.7\%)}   & \textcolor{gray}{(78.2\%)}   & \textcolor{gray}{(89.7\%)} \\
        \hline
        \multirow{2}{*}{TIES}
        & 77.10 & 70.89 & 81.00 & 90.80 & 78.40 & 79.64 \\
        & \textcolor{gray}{(101.8\%)} & \textcolor{gray}{(72.0\%)}   & \textcolor{gray}{(24.0\%)}   & \textcolor{gray}{(101.0\%)}  & \textcolor{gray}{(90.5\%)}   & \textcolor{gray}{(90.2\%)} \\
        \hline
        \multirow{2}{*}{TSV}
        & 74.83 & 72.78 & 83.40 & 90.78 & 78.90 & 80.14 \\
        & \textcolor{gray}{(97.9\%)}  & \textcolor{gray}{(87.8\%)}   & \textcolor{gray}{(48.0\%)}   & \textcolor{gray}{(100.9\%)}  & \textcolor{gray}{(94.7\%)}   & \textcolor{gray}{(92.4\%)} \\
        \hline
        Subspace & 74.45 & 75.25 & 83.60 & 90.39 & 78.53 & 80.45 \\
        Boosting & \textcolor{gray}{(97.2\%)}  & \textcolor{gray}{(108.5\%)}  & \textcolor{gray}{(50.0\%)}   & \textcolor{gray}{(98.9\%)}   & \textcolor{gray}{(91.6\%)}   & \textcolor{gray}{(93.8\%)}  \\
        \hline
        \multirow{2}{*}{WUDI}
        & 75.06 & 73.51 & 86.00 & 90.83 & 77.62 & 80.60 \\
        & \textcolor{gray}{(98.3\%)}  & \textcolor{gray}{(93.9\%)}   & \textcolor{gray}{(74.0\%)}   & \textcolor{gray}{(101.2\%)}  & \textcolor{gray}{(84.0\%)}   & \textcolor{gray}{(94.6\%)}  \\
        \hline
        \multirow{2}{*}{ACTMat}
        & 75.28    & 73.65    & 84.20    & 90.70     & 78.58    & 80.48 \\
        & \textcolor{gray}{(98.7\%)} & \textcolor{gray}{(95.1\%)} & \textcolor{gray}{(56.0\%)} & \textcolor{gray}{(100.5\%)} & \textcolor{gray}{(92.0\%)} & \textcolor{gray}{(94.0\%)} \\
        \hline
        \rowcolor{gray!8}
        & \textbf{75.21} & \textbf{75.55} & \textbf{86.00} & \textbf{90.54} & \textbf{78.76} & \textbf{81.21} \\
        \rowcolor{gray!8}
        \multirow{-2}{*}{\textbf{GTA}}
        & \textcolor{gray}{\textbf{(98.6\%)}}  & \textcolor{gray}{\textbf{(111.0\%)}}  & \textcolor{gray}{\textbf{(74.0\%)}}   & \textcolor{gray}{\textbf{(99.7\%)}}   & \textcolor{gray}{\textbf{(93.5\%)}}   & \textcolor{gray}{\textbf{(97.3\%)}} \\
        \hline
    \end{tabular}
    }
    \caption{Model merging performance on five natural language reasoning tasks
    using Qwen2-7B. Each task column reports exact match (EM, \%) for the final
    answers extracted from the generated text, while \textit{Avg.} reports the
    average EM over all five tasks. Gray values in parentheses indicate the
    Task Recovery Rate (TRR, \%). For \textit{Avg.}, TRR is computed using the
    average EM scores of the merged, base, and task-specific fine-tuned models.
    \textit{Base} and \textit{Fine-Tuned} are shown as non-merged references.}
    \label{tab:main_qwen2}
\end{table}

\paragraph{Merging Results across Vision and Language Tasks}
Table~\ref{tab:main_clip} shows that GTA achieves the highest average
accuracy and corresponding TRR among the compared merging methods across all
evaluated ViT architectures and task-count settings.
In the 20-task setting, GTA outperforms the strongest baseline by $4.17$,
$5.07$, and $3.43$ percentage points in average accuracy on ViT-B/32,
ViT-B/16, and ViT-L/14, respectively, with corresponding TRR improvements of
$12.2$, $16.0$, and $12.3$ percentage points.
These improvements indicate that the benefit of GTA extends beyond settings
with a small number of task-specific models.
The higher TRR further shows that GTA preserves a larger fraction of the
performance gains obtained through fine-tuning, rather than merely retaining
the capabilities of the base model.

Table~\ref{tab:main_qwen2} shows that GTA also performs strongly on
generative language reasoning tasks with Qwen2-7B.
GTA achieves the highest average exact-match score of $81.21\%$ and the
highest average TRR of $97.3\%$, outperforming the strongest baseline by
$0.61$ and $2.7$ percentage points, respectively.
Across the three LLaMA model sizes, GTA outperforms ACTMat by $1.45$
percentage points on LLaMA-3.2-1B, performs comparably on LLaMA-3.2-3B
($78.07$ vs.\ $78.09$), and outperforms it by $0.39$ percentage points on
LLaMA-3.1-8B.
Detailed task-level results for all three LLaMA scales are provided in
Appendix~\ref{sec:results}.
Together, these results demonstrate that GTA remains effective across model
families, model scales, task types, and evaluation protocols.

\paragraph{Interference Reduction on Real Input Activations}
We evaluate whether PSI-Gates learned from the data-free surrogate
$\widehat{\bm{H}}_t=\bm{V}_t\bm{\Sigma}_t$ reduce task interference
on real input activations without additional global scaling.
Following Eq.~\ref{equ:interference}, we compare TA and GTA
with $\alpha=1$ using the same fixed input activation matrix
$\bm{H}_t$ for each task $t$:
\begin{equation}
\begin{aligned}
\mathcal{I}^{(\mathrm{TA})}
&=
\sum_{t\in\mathcal{T}}
\left\|
    \left(
        \sum_{i\in\mathcal{T}}\bm{\tau}_i
        -
        \bm{\tau}_t
    \right)
    \bm{H}_t
\right\|_F^2,\\
\mathcal{I}^{(\mathrm{GTA})}
&=
\sum_{t\in\mathcal{T}}
\left\|
    \left(
        \sum_{i\in\mathcal{T}}\bm{\tau}_i\bm{G}_i
        -
        \bm{\tau}_t
    \right)
    \bm{H}_t
\right\|_F^2.
\end{aligned}
\label{equ:interference_diff}
\end{equation}
These quantities measure deviations from task-specific FT outputs
at fixed layer inputs before and after gating, respectively.

\begin{figure}[ht]
    \centering
    \includegraphics[width=1.0\linewidth]{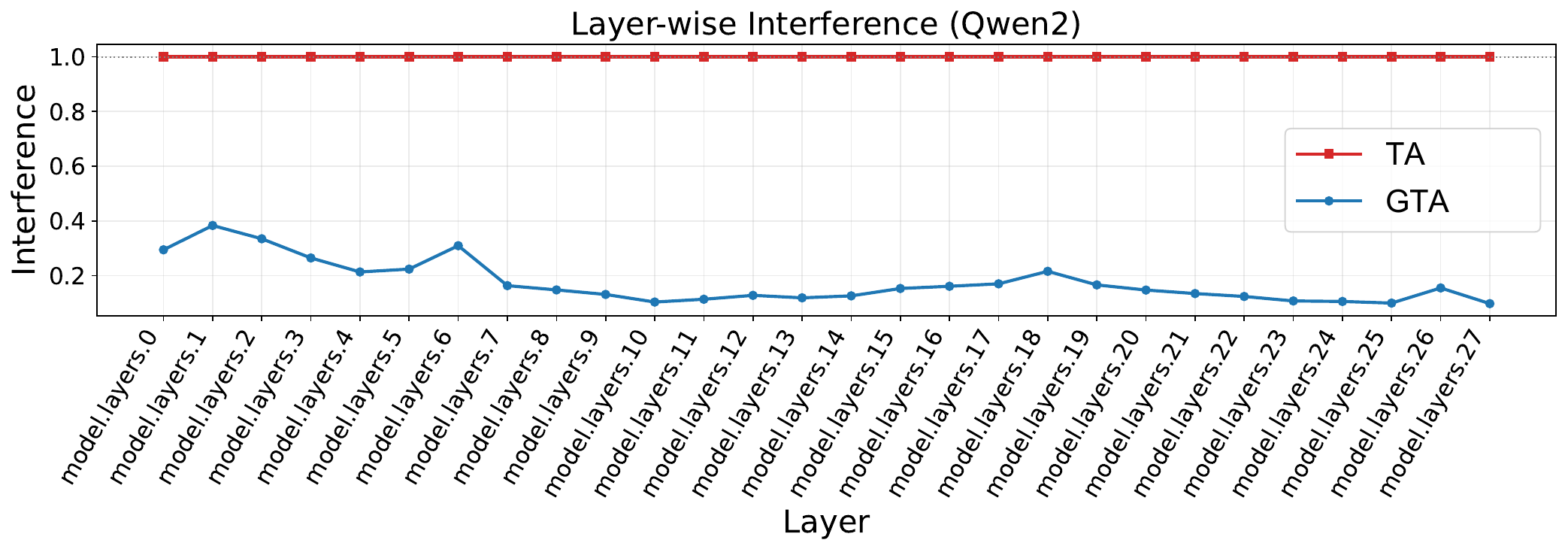}
    \setlength{\abovecaptionskip}{0pt}
    \caption{Layer-level task interference on real input activations
    for Qwen2-7B when merging five natural language reasoning tasks.
    Measurements use 100 samples per task with seed 42.
    Both TA and GTA use $\alpha=1$.
    Interference is normalized by the unscaled TA reference:
    ``TA'' corresponds to $1$, while ``GTA'' corresponds to
    $\mathcal{I}^{(\mathrm{GTA})}/\mathcal{I}^{(\mathrm{TA})}$.
    Values are averaged within each layer for visualization;
    ratios below 1 indicate reduced interference after gating.}
    \label{fig:interference_qwen2}
\end{figure}

Figure~\ref{fig:interference_qwen2} shows that GTA reduces
layer-level task interference relative to unscaled TA while
retaining $\alpha=1$, demonstrating interference reduction
without additional global scaling.
However, lower interference at fixed inputs does not necessarily
imply higher downstream accuracy or exact match.
Additional results across vision and language models,
comparisons with Scaled TA and ACTMat, and further discussion
of this diagnostic are provided in
Appendix~\ref{sec:interference_results}.

\paragraph{Preservation of Individual Task-Vector Performance.}
The preceding analysis shows that GTA reduces layer-level task
interference at fixed real input activations.
We next examine how gating affects the task-specific capabilities
of individual task vectors.
For each task $t$, we independently apply the original task vector
$\bm{\tau}_t$ and its gated counterpart
$\bm{\tau}_t\bm{G}_t^{(K)}$ to the base model and evaluate both
on task $t$.

\begin{table}[ht]
    \centering
    \renewcommand{\arraystretch}{1.1}
    \begin{tabular}{l|ccccc|c}
        \hline
        \rowcolor{green!10}
        \textbf{Method} & \textbf{GSM8K} & \textbf{SQA} & \textbf{OBQA} & \textbf{E-SNLI} & \textbf{ECQA} & \textbf{Avg.} \\
        \hline \hline
        \rowcolor{lime!10}
        \multicolumn{7}{l}{\textbf{Original}} \\
        \hline
        $\bm{W}_{\mathrm{base}}$ & 18.20 & 62.30 & 78.60 & 71.97 & 67.59 & 59.73 \\
        \hline
        $\bm{\tau}_t$ & 76.04 & 74.24 & 88.60 & 90.60 & 79.54 & 81.80 \\
        \hline \hline
        \rowcolor{lime!10}
        \multicolumn{7}{l}{\textbf{Gated}} \\
        \hline
        \multirow{3}{*}{$\bm{\tau}_t\bm{G}_t$}
        & 76.12 & 75.69 & 86.60 & 90.81 & 78.99 & 81.64 \\
        & \textcolor{gray}{(100.1\%)} & \textcolor{gray}{(112.2\%)} & \textcolor{gray}{(80.0\%)} & \textcolor{gray}{(101.1\%)} & \textcolor{gray}{(95.4\%)} & \textcolor{gray}{(99.3\%)} \\
        & \textcolor{cyan}{+0.08} & \textcolor{cyan}{+1.46} & \textcolor{red}{-2.00} & \textcolor{cyan}{+0.20} & \textcolor{red}{-0.55} & \textcolor{red}{-0.16} \\
        \hline
    \end{tabular}
\caption{Individual task-vector performance before and after PSI-Gating on
Qwen2-7B. For each task $t$, $\bm{\tau}_t$ denotes the original task
vector, while $\bm{\tau}_t\bm{G}_t^{(K)}$ denotes its gated counterpart.
Each entry reports exact match (EM, \%) on task $t$ when the corresponding
task vector is applied individually to the base model. Gray values in
parentheses indicate the Task Recovery Rate (TRR, \%), computed using
$\bm{W}_{\mathrm{base}}$,
$\bm{W}_{\mathrm{base}}+\bm{\tau}_t$, and
$\bm{W}_{\mathrm{base}}+\bm{\tau}_t\bm{G}_t^{(K)}$, with the original task
vector serving as the task-specific reference. The bottom row reports the EM
difference between $\bm{W}_{\mathrm{base}}+\bm{\tau}_t\bm{G}_t^{(K)}$ and
$\bm{W}_{\mathrm{base}}+\bm{\tau}_t$.}
    \label{tab:gated_qwen2}
\end{table}
   
As shown in Table~\ref{tab:gated_qwen2}, gating retains most
individual task-vector performance in this Qwen2-7B setting:
the average EM decreases by $0.16$ percentage points,
from $81.80\%$ to $81.64\%$, while the average TRR is $99.3\%$.
Task-level effects include both improvements and decreases,
indicating that preservation is not exact.
The layerwise surrogate preservation objective does not guarantee
preservation of end-to-end task performance.
Results for other models and further discussion of incomplete
preservation are provided in Appendix~\ref{sec:gated_results}.

\paragraph{Further Analyses and Computational Cost.}
Appendices~\ref{sec:hyperparameter_sensitivity},
\ref{sec:gate_init}, and~\ref{app:finite_step_beyond_gd}
support GTA's finite-step design.
Accuracy remains stable over $K=100$--$600$ on LLaMA-3.1-8B,
while longer ViT optimization can reduce accuracy despite lower PSI loss.
Identity yields the highest average accuracy among tested initializations,
and GTA outperforms the tested shared-coefficient
identity--ACTMat interpolations at $\alpha=1$.

Appendix~\ref{app:psi-gate-feasibility} establishes that an
unrestricted linear gate achieves exact preservation and suppression
if and only if the target subspace intersects the sum of the other
task subspaces only at zero.
GTA seeks approximate preservation and suppression.
Appendix~\ref{app:runtime_comparison} reports merging runtime
and peak GPU memory.

\section{Conclusion}
We introduced \textbf{Gated Task Arithmetic (GTA)}, a data-free model
merging method that learns task-specific PSI-Gates from task-vector-derived
surrogate inputs. The learned gates are absorbed into the merged weights,
introducing no additional gate computation or input-dependent routing
at inference time.

Our theoretical analysis establishes an exact connection between the
surrogates and training-path input activations under restricted optimizer
conditions. It further characterizes the identity-preserving bias of
finite-step optimization under row-shared Adam-type updates.
Under the assumptions of Theorem~2 and task-vector Gram covariance
estimates, merging task vectors with the optimal PSI-Gates recovers
the closed-form ACTMat solution.

Across the evaluated vision and language models, GTA achieves strong
merging performance and task recovery. Analyses using real activations
and individual task vectors provide evidence of reduced layer-level
interference and retained task-specific capabilities.
Complementary ablations with entrywise Adam show that additional
optimization can lower the PSI surrogate loss while increasing
preservation loss and reducing downstream accuracy, providing empirical
support for finite-step optimization.

Together, these findings support task-specific input gating and
finite-step optimization from identity initialization as effective
design choices for data-free model merging.

\section*{AI use statement}
Generative AI tools were used to assist with the writing and editing of the manuscript, including improving clarity, readability, and overall language quality. They were also used to help refine the presentation of technical descriptions and explanations.

\section*{Acknowledgments}
This work was supported by NAVER Corporation and by an Institute
of Information \& Communications Technology Planning \& Evaluation
(IITP) grant funded by the Korean government (MSIT)
(No.~RS-2020-II201336, Artificial Intelligence Graduate School
Support (UNIST)).
We also sincerely thank Dr.~Jeonghwan Kim for the insightful
discussions and constructive feedback that helped improve this paper.

\newpage

\bibliography{iclr2027_conference}
\bibliographystyle{iclr2027_conference}

\newpage

\appendix
\section{Proofs of Theorems 1 and 2 and Empirical Analysis of Approximation 1}
%\section{Proofs of Theorems 1 and 2 and Empirical Analysis of Approximation 1}
%\label{app:theoretical_empirical_analysis}

\subsection{AdamW Updates and Row-Shared Adaptive Scaling}
\label{app:adamw_details}

\begin{algorithm}[H]
\caption{AdamW updates in matrix form}
\label{alg:adamw_matrix}
\begin{algorithmic}[1]
    \Require Initial weights
        $\bm{W}_0\in
        \mathbb{R}^{d_{\mathrm{out}}\times d_{\mathrm{in}}}$,
        update budget $K$, batch size $B$
    \Require Base learning rate $\alpha$,
        schedule multipliers $\{\eta_k\}_{k=1}^{K}$,
        weight-decay coefficient $\lambda$
    \Require Moment decay factors $\beta_1,\beta_2\in[0,1)$,
        numerical stabilizer $\epsilon>0$

    \State Initialize
        $\bm{M}_0\gets\bm{0}$,
        $\bm{N}_0\gets\bm{0}$

    \For{$k=1,\ldots,K$}
        \State Compute the mini-batch loss gradient:
        \Statex \hspace{\algorithmicindent}\hspace{\algorithmicindent}
            $\displaystyle
            \bm{\Gamma}_k
            \gets
            \nabla_{\bm{W}}L_k(\bm{W}_{k-1})
            =
            \frac{1}{B}
            \sum_{b=1}^{B}
            \bm{g}_{k,b}\bm{h}_{k,b}^{\top}$

        \State Update the first moment:
        \Statex \hspace{\algorithmicindent}\hspace{\algorithmicindent}
            $\bm{M}_k
            \gets
            \beta_1\bm{M}_{k-1}
            +(1-\beta_1)\bm{\Gamma}_k$

        \State Update the entrywise second moment:
        \Statex \hspace{\algorithmicindent}\hspace{\algorithmicindent}
            $\bm{N}_k
            \gets
            \beta_2\bm{N}_{k-1}
            +(1-\beta_2)
            (\bm{\Gamma}_k\odot\bm{\Gamma}_k)$

        \State Apply bias correction:
        \Statex \hspace{\algorithmicindent}\hspace{\algorithmicindent}
            $\displaystyle
            \widehat{\bm{M}}_k
            \gets
            \frac{\bm{M}_k}{1-\beta_1^k},
            \qquad
            \widehat{\bm{N}}_k
            \gets
            \frac{\bm{N}_k}{1-\beta_2^k}$

        \State Compute entrywise adaptive scaling:
        \Statex \hspace{\algorithmicindent}\hspace{\algorithmicindent}
            $\displaystyle
            [\bm{D}_k]_{p,q}
            \gets
            \frac{1}{
                \sqrt{[\widehat{\bm{N}}_k]_{p,q}}
                +\epsilon
            }
            \quad\text{for all }p,q$

        \State Update the weights with decoupled weight decay:
        \Statex \hspace{\algorithmicindent}\hspace{\algorithmicindent}
            $\displaystyle
            \bm{W}_k
            \gets
            (1-\eta_k\lambda)\bm{W}_{k-1}
            -
            \alpha\eta_k
            \bigl(
                \bm{D}_k\odot\widehat{\bm{M}}_k
            \bigr)$
    \EndFor

    \State \Return $\bm{W}_K$
\end{algorithmic}
\end{algorithm}

\paragraph{Row-shared adaptive scaling.}
In Algorithm~\ref{alg:adamw_matrix},
$\bm{D}_k\in
\mathbb{R}^{d_{\mathrm{out}}\times d_{\mathrm{in}}}$
denotes the entrywise adaptive scaling matrix.
We consider a special case in which the adaptive
scaling factors are shared across input coordinates
within each output row:
\begin{equation}
\bm{D}_k=\bm{a}_k\bm{1}^{\top},
\label{eq:row_shared_scaling}
\end{equation}
where
$\bm{a}_k\in\mathbb{R}^{d_{\mathrm{out}}}$
contains the row-wise scaling factors and
$\bm{1}\in\mathbb{R}^{d_{\mathrm{in}}}$
is the all-ones vector.

We refer to this condition as
\emph{row-shared adaptive scaling}.
The scaling factors may vary across output rows
and update steps but remain constant across
input coordinates within each row. 
This condition is related to the blockwise
adaptive preconditioning studied by
\citet{zhao2025deconstructing}.
Under this condition,
\begin{equation}
\bm{D}_k\odot\widehat{\bm{M}}_k
=
\operatorname{diag}(\bm{a}_k)
\widehat{\bm{M}}_k.
\end{equation}
This preserves the gradient outer-product
structure required for the exact
input-activation representation.

\paragraph{Entrywise adaptive scaling.}
As in Algorithm~\ref{alg:adamw_matrix},
AdamW uses an entrywise adaptive scaling matrix
$\bm{D}_k$, defined by
\begin{equation}
[\bm{D}_k]_{p,q}
=
\frac{1}{
\sqrt{[\widehat{\bm{N}}_k]_{p,q}}+\epsilon},
\label{eq:entrywise_scaling}
\end{equation}
where $\widehat{\bm{N}}_k$ is the bias-corrected
second-moment estimate and $\epsilon>0$ is
a numerical stabilization constant.

Unlike row-shared adaptive scaling in
Eq.~\ref{eq:row_shared_scaling},
entrywise scaling allows different factors
across both input and output coordinates.
Consequently, the row-shared condition
does not generally hold for standard Adam.
With zero weight decay, the same formulation
applies to Adam-based PSI-Gate optimization.

\subsection{Proof of Theorem 1: Analysis of Input-Activation Representation}
\label{sec:proof_of_theorem1}

\paragraph{Residual-inclusive representation under AdamW.}
We extend the input-activation representation in
Theorem~\ref{thm:input_activation} to general AdamW updates.
Unlike the special case of row-wise shared adaptive scaling,
general AdamW applies different scaling factors to individual
weight entries. We show that the resulting task vector
admits an input-activation representation with residual terms
arising from entrywise adaptive scaling and weight decay.

\begin{tcolorbox}[
    breakable,
    colback=gray!10,
    colframe=gray!65,
    boxrule=0.8pt,
    arc=2mm,
    left=10pt, right=10pt, top=8pt, bottom=8pt
]
\begin{lemma}[Residual-Inclusive Input-Activation Representation under AdamW]
\label{lem:adamw_representation}
Consider a linear layer $\bm{z}=\bm{W}\bm{h}$,
where $\bm{W}_0$ and $\bm{W}_K$ denote its initial and
fine-tuned weights, respectively.
Define the task vector as
\begin{equation}
\bm{\tau}
=
\bm{W}_K-\bm{W}_0
\in\mathbb{R}^{d_{\mathrm{out}}\times d_{\mathrm{in}}}.
\end{equation}

For each sample, assume that the input activation
$\bm{h}$ does not depend on the weights $\bm{W}$ of
this layer and that the loss depends on $\bm{W}$ only
through $\bm{z}=\bm{W}\bm{h}$.
Suppose that $\bm{W}$ is updated using AdamW as specified
in Algorithm~\ref{alg:adamw_matrix}, allowing general
entrywise adaptive scaling and weight decay.

Let $k=1,\ldots,K$ index the optimizer updates,
$B$ denote the batch size, and $\alpha\eta_k$
denote the learning rate at update $k$.
For sample $b$ at update $k$, let
$\bm{h}_{k,b}\in\mathbb{R}^{d_{\mathrm{in}}}$
denote the input activation and
$\bm{g}_{k,b}\in\mathbb{R}^{d_{\mathrm{out}}}$
the corresponding gradient with respect to
the layer output.

The mini-batch gradient is given by
\begin{equation}
\bm{\Gamma}_k
=
\frac{1}{B}
\sum_{b=1}^{B}
\bm{g}_{k,b}\bm{h}_{k,b}^{\top}.
\end{equation}

For each update $k$, decompose the adaptive scaling
matrix $\bm{D}_k$ as
\begin{equation}
\bm{D}_k
=
\bm{a}_k\bm{1}^{\top}+\bm{E}_k,
\end{equation}
where
\begin{equation}
\bm{a}_k
=
\frac{1}{d_{\mathrm{in}}}\bm{D}_k\bm{1},
\qquad
\bm{E}_k
=
\bm{D}_k-\bm{a}_k\bm{1}^{\top}.
\end{equation}
Here, $\bm{a}_k\in\mathbb{R}^{d_{\mathrm{out}}}$
represents the row-wise shared scaling factors,
while $\bm{E}_k$ captures deviations from
row-wise shared scaling.

Let
$\bm{\tau}=\bm{U}\bm{\Sigma}\bm{V}^{\top}$
be the compact singular value decomposition of
$\bm{\tau}$, with $r=\operatorname{rank}(\bm{\tau})$.
Let $J=KB$, and define
\begin{equation}
\bm{H}^{\mathrm{train}}
=
[\bm{h}_{1,1},\ldots,\bm{h}_{K,B}]
\in\mathbb{R}^{d_{\mathrm{in}}\times J}.
\end{equation}

Then there exists a coefficient matrix
$\bm{A}\in\mathbb{R}^{J\times r}$ such that
\begin{equation}
\label{eq:adamw_residual_representation}
\boxed{
\bm{V}\bm{\Sigma}+\bm{R}
=
\bm{H}^{\mathrm{train}}\bm{A},
}
\end{equation}
where
\begin{equation}
\bm{R}
=
\bm{R}_{\mathrm{wd}}
+
\bm{R}_{\mathrm{scale}}
\in\mathbb{R}^{d_{\mathrm{in}}\times r},
\end{equation}
with
\begin{equation}
\bm{R}_{\mathrm{wd}}
=
\lambda
\left(
\sum_{k=1}^{K}
\eta_k\bm{W}_{k-1}
\right)^{\top}\bm{U},
\end{equation}
and
\begin{equation}
\bm{R}_{\mathrm{scale}}
=
\alpha
\left(
\sum_{k=1}^{K}
\eta_k
(\bm{E}_k\odot\widehat{\bm{M}}_k)
\right)^{\top}\bm{U}.
\end{equation}

Specifically, the coefficient matrix $\bm{A}$ can
be constructed as
\begin{equation}
[\bm{A}]_{j,i}
=
-\frac{\alpha}{B}
\sum_{k=s}^{K}
\eta_k\omega_{k,s}
\bm{g}_{s,b}^{\top}
\operatorname{diag}(\bm{a}_k)\bm{u}_i.
\label{eq:adamw_coefficient_matrix}
\end{equation}
where $j=(s-1)B+b$, $\bm{u}_i$ denotes the
$i$th column of $\bm{U}$, and
\begin{equation}
\omega_{k,s}
=
\frac{(1-\beta_1)\beta_1^{k-s}}
{1-\beta_1^k}.
\end{equation}
\end{lemma}
\end{tcolorbox}

\begin{proof}
We first decompose the AdamW updates into an
activation-dependent component and two residual
components. We then show that the activation-dependent
component can be expressed as a linear combination
of training-path input activations.

\medskip
\noindent\textbf{1. Gradient of the linear layer.}
Consider a linear layer $\bm{z}=\bm{W}\bm{h}$,
where $\bm{h}$ is the input activation and
$\bm{z}$ is the layer output.
For a single sample, let
$\bm{g}=\partial\ell/\partial\bm{z}$
denote the output gradient.

Under the stated linear-layer assumptions,
the chain rule gives
\begin{equation}
\frac{\partial\ell}
{\partial[\bm{W}]_{p,q}}
=
\sum_{j=1}^{d_{\mathrm{out}}}
\frac{\partial\ell}{\partial z_j}
\frac{\partial z_j}
{\partial[\bm{W}]_{p,q}}
=
g_p h_q.
\end{equation}
Hence,
\begin{equation}
\nabla_{\bm{W}}\ell
=
\bm{g}\bm{h}^{\top}.
\end{equation}

For a mini-batch of size $B$ at update $k$,
the gradient of the mean loss is
\begin{equation}
\bm{\Gamma}_k
=
\frac{1}{B}
\sum_{b=1}^{B}
\bm{g}_{k,b}\bm{h}_{k,b}^{\top}.
\label{eq:adamw_proof_gradient}
\end{equation}
Here, the activations and gradients are evaluated
at their corresponding fine-tuning steps.

\medskip
\noindent\textbf{2. Expanding the first moment.}
AdamW maintains the first-moment estimate
\begin{equation}
\bm{M}_k
=
\beta_1\bm{M}_{k-1}
+
(1-\beta_1)\bm{\Gamma}_k,
\end{equation}
with $\bm{M}_0=\bm{0}$.

Expanding this recurrence gives
\begin{equation}
\bm{M}_k
=
(1-\beta_1)
\sum_{s=1}^{k}
\beta_1^{k-s}\bm{\Gamma}_s.
\end{equation}
After bias correction,
\begin{equation}
\begin{aligned}
\widehat{\bm{M}}_k
&=
\frac{\bm{M}_k}{1-\beta_1^k}\\
&=
\sum_{s=1}^{k}
\omega_{k,s}\bm{\Gamma}_s,
\end{aligned}
\label{eq:adamw_proof_first_moment}
\end{equation}
where
\begin{equation}
\omega_{k,s}
=
\frac{(1-\beta_1)\beta_1^{k-s}}
{1-\beta_1^k},
\qquad 1\le s\le k.
\end{equation}

Thus, the bias-corrected first moment remains
a weighted sum of the gradients from previous
fine-tuning steps.

\medskip
\noindent\textbf{3. Decomposing adaptive scaling.}
The AdamW update is
\begin{equation}
\bm{W}_k
=
(1-\eta_k\lambda)\bm{W}_{k-1}
-
\alpha\eta_k
(\bm{D}_k\odot\widehat{\bm{M}}_k).
\label{eq:adamw_proof_update}
\end{equation}

As defined in the lemma, decompose the
adaptive scaling matrix as
\begin{equation}
\bm{D}_k
=
\bm{a}_k\bm{1}^{\top}+\bm{E}_k,
\end{equation}
where
\begin{equation}
\bm{a}_k
=
\frac{1}{d_{\mathrm{in}}}
\bm{D}_k\bm{1},
\qquad
\bm{E}_k
=
\bm{D}_k-\bm{a}_k\bm{1}^{\top}.
\end{equation}

The first component applies the same scaling
across input coordinates within each output row,
while $\bm{E}_k$ captures the remaining
entrywise scaling.

Using
\begin{equation}
(\bm{a}_k\bm{1}^{\top})
\odot\widehat{\bm{M}}_k
=
\operatorname{diag}(\bm{a}_k)
\widehat{\bm{M}}_k,
\end{equation}
we obtain
\begin{equation}
\begin{aligned}
\bm{W}_k-\bm{W}_{k-1}
={}&
-\alpha\eta_k
\operatorname{diag}(\bm{a}_k)
\widehat{\bm{M}}_k\\
&-\alpha\eta_k
(\bm{E}_k\odot\widehat{\bm{M}}_k)\\
&-\eta_k\lambda\bm{W}_{k-1}.
\end{aligned}
\label{eq:adamw_proof_decomposition}
\end{equation}

The first term retains the gradient
outer-product structure, whereas the
remaining terms arise from entrywise
adaptive scaling and weight decay.

\medskip
\noindent\textbf{4. Accumulating the AdamW updates.}
Since
$\bm{\tau}=\bm{W}_K-\bm{W}_0$,
summing Eq.~\ref{eq:adamw_proof_decomposition}
over all $K$ updates gives
\begin{equation}
\begin{aligned}
\bm{\tau}
&=
\sum_{k=1}^{K}
(\bm{W}_k-\bm{W}_{k-1})\\
&=
\bm{\Delta}_{\mathrm{shared}}
-
\bm{\Delta}_{\mathrm{scale}}
-
\bm{\Delta}_{\mathrm{wd}},
\end{aligned}
\label{eq:adamw_proof_task_decomposition}
\end{equation}
where
\begin{equation}
\bm{\Delta}_{\mathrm{shared}}
=
-\alpha\sum_{k=1}^{K}
\eta_k
\operatorname{diag}(\bm{a}_k)
\widehat{\bm{M}}_k,
\label{eq:adamw_proof_shared}
\end{equation}
\begin{equation}
\bm{\Delta}_{\mathrm{scale}}
=
\alpha\sum_{k=1}^{K}
\eta_k
(\bm{E}_k\odot\widehat{\bm{M}}_k),
\label{eq:adamw_proof_scale}
\end{equation}
and
\begin{equation}
\bm{\Delta}_{\mathrm{wd}}
=
\lambda\sum_{k=1}^{K}
\eta_k\bm{W}_{k-1}.
\label{eq:adamw_proof_wd}
\end{equation}

\medskip
\noindent\textbf{5. Expressing the shared component
using input activations.}
Substituting
Eq.~\ref{eq:adamw_proof_first_moment}
into Eq.~\ref{eq:adamw_proof_shared} gives
\begin{equation}
\begin{aligned}
\bm{\Delta}_{\mathrm{shared}}
&=
-\alpha\sum_{k=1}^{K}
\eta_k\operatorname{diag}(\bm{a}_k)
\sum_{s=1}^{k}
\omega_{k,s}\bm{\Gamma}_s\\
&=
-\alpha\sum_{s=1}^{K}
\sum_{k=s}^{K}
\eta_k\omega_{k,s}
\operatorname{diag}(\bm{a}_k)
\bm{\Gamma}_s.
\end{aligned}
\end{equation}

Using Eq.~\ref{eq:adamw_proof_gradient},
we further obtain
\begin{equation}
\begin{aligned}
\bm{\Delta}_{\mathrm{shared}}
={}&
-\frac{\alpha}{B}
\sum_{s=1}^{K}
\sum_{b=1}^{B}
\sum_{k=s}^{K}
\eta_k\omega_{k,s}\\
&\qquad\cdot
\operatorname{diag}(\bm{a}_k)
\bm{g}_{s,b}\bm{h}_{s,b}^{\top}.
\end{aligned}
\end{equation}

Define
\begin{equation}
\bm{c}_{s,b}
=
-\frac{\alpha}{B}
\sum_{k=s}^{K}
\eta_k\omega_{k,s}
\operatorname{diag}(\bm{a}_k)
\bm{g}_{s,b}.
\label{eq:adamw_proof_coefficient}
\end{equation}
Then,
\begin{equation}
\bm{\Delta}_{\mathrm{shared}}
=
\sum_{s=1}^{K}
\sum_{b=1}^{B}
\bm{c}_{s,b}\bm{h}_{s,b}^{\top}.
\label{eq:adamw_proof_outer_product}
\end{equation}

Thus, despite first-moment accumulation,
the shared component remains a sum of
outer products involving training-path
input activations.

\medskip
\noindent\textbf{6. Input-activation representation via SVD.}
Let
$\bm{\tau}=\bm{U}\bm{\Sigma}\bm{V}^{\top}$
be the compact SVD, with rank $r$.
Since $\bm{U}^{\top}\bm{U}=\bm{I}_r$,
\begin{equation}
\bm{\tau}^{\top}\bm{U}
=
\bm{V}\bm{\Sigma}.
\label{eq:adamw_proof_svd}
\end{equation}

From Eq.~\ref{eq:adamw_proof_task_decomposition},
\begin{equation}
\begin{aligned}
\bm{\tau}^{\top}\bm{U}
={}&
\bm{\Delta}_{\mathrm{shared}}^{\top}\bm{U}\\
&-\bm{\Delta}_{\mathrm{scale}}^{\top}\bm{U}\\
&-\bm{\Delta}_{\mathrm{wd}}^{\top}\bm{U}.
\end{aligned}
\end{equation}

Define the residual components as
\begin{equation}
\bm{R}_{\mathrm{scale}}
=
\bm{\Delta}_{\mathrm{scale}}^{\top}\bm{U},
\qquad
\bm{R}_{\mathrm{wd}}
=
\bm{\Delta}_{\mathrm{wd}}^{\top}\bm{U},
\end{equation}
and let
\begin{equation}
\bm{R}
=
\bm{R}_{\mathrm{scale}}
+
\bm{R}_{\mathrm{wd}}.
\end{equation}

It follows that
\begin{equation}
\bm{V}\bm{\Sigma}+\bm{R}
=
\bm{\Delta}_{\mathrm{shared}}^{\top}\bm{U}.
\label{eq:adamw_proof_residual_relation}
\end{equation}

From Eq.~\ref{eq:adamw_proof_outer_product},
the right-hand side becomes
\begin{equation}
\bm{\Delta}_{\mathrm{shared}}^{\top}\bm{U}
=
\sum_{s=1}^{K}
\sum_{b=1}^{B}
\bm{h}_{s,b}\bm{c}_{s,b}^{\top}\bm{U}.
\end{equation}

Let $J=KB$ and index each sample by
$j=(s-1)B+b$.
Define
\begin{equation}
\bm{H}^{\mathrm{train}}
=
[\bm{h}_{1,1},\ldots,\bm{h}_{K,B}]
\in\mathbb{R}^{d_{\mathrm{in}}\times J}.
\end{equation}

For each $i=1,\ldots,r$, define
the coefficient matrix
$\bm{A}\in\mathbb{R}^{J\times r}$ by
\begin{equation}
[\bm{A}]_{j,i}
=
\bm{c}_{s,b}^{\top}\bm{u}_i,
\qquad j=(s-1)B+b.
\label{eq:adamw_proof_A}
\end{equation}
Equivalently,
\begin{equation}
[\bm{A}]_{j,i}
=
-\frac{\alpha}{B}
\sum_{k=s}^{K}
\eta_k\omega_{k,s}
\bm{g}_{s,b}^{\top}
\operatorname{diag}(\bm{a}_k)\bm{u}_i.
\end{equation}

By construction,
\begin{equation}
\bm{\Delta}_{\mathrm{shared}}^{\top}\bm{U}
=
\bm{H}^{\mathrm{train}}\bm{A}.
\end{equation}

Combining this with
Eq.~\ref{eq:adamw_proof_residual_relation}
gives
\begin{equation}
\boxed{
\bm{V}\bm{\Sigma}+\bm{R}
=
\bm{H}^{\mathrm{train}}\bm{A},
}
\end{equation}
where
$\bm{R}=\bm{R}_{\mathrm{wd}}
+\bm{R}_{\mathrm{scale}}$,
as defined in the lemma.
This completes the proof.
\end{proof}

\newpage

\subsection{Empirical Analysis for Approximation 1}
\label{sec:theorem1_beyond_sgd}

We examine the empirical validity of
Approximation~\ref{app:datafree_surrogate_representation_AdamW}
through activation-span representability,
the effect of projection residual removal on GTA,
and alignment with task-specific input representations.

\begin{tcolorbox}[
    breakable,
    colback=gray!10,
    colframe=gray!65,
    boxrule=0.8pt,
    arc=2mm,
    left=10pt, right=10pt, top=8pt, bottom=8pt
]
\textbf{Theoretical and Empirical Rationale for Approximation 1.}

Theorem~\ref{thm:input_activation} establishes
the exact input-activation representation
under AdamW with zero weight decay and
row-shared adaptive scaling.
In this case, the adaptive-scaling residual
$\bm{R}_{\mathrm{scale}}$ vanishes.
For general AdamW updates, however,
Lemma~\ref{lem:adamw_representation}
shows that this residual remains.

Importantly, Approximation 1 does not require
$\bm{R}_{\mathrm{scale}}$ itself to be small.
To clarify this, let
$\bm{P}_H=\bm{H}\bm{H}^{+}$
denote the orthogonal projector onto the
training-path activation span, where
$\bm{H}^{+}$ is the Moore--Penrose pseudoinverse.
We define the projection residual as
\begin{equation}
\bm{R}_{\mathrm{proj}}
=
(\bm{I}-\bm{P}_H)\bm{V}\bm{\Sigma}.
\end{equation}

For AdamW with zero weight decay,
Lemma~\ref{lem:adamw_representation} gives
\begin{equation}
\bm{R}_{\mathrm{proj}}
=
-(\bm{I}-\bm{P}_H)
\bm{R}_{\mathrm{scale}}.
\end{equation}

Thus, the projection residual captures only
the component of $\bm{R}_{\mathrm{scale}}$
outside the training-path activation span.
Approximation 1 requires this component
to be small, rather than the entire
adaptive-scaling residual.

We provide three complementary empirical
analyses to examine this approximation.

\begin{itemize}
    \item \textbf{Small activation-span approximation
    errors under Adam-family fine-tuning.}
    Controlled experiments show numerical
    projection errors of $0.97$--$5.02\%$
    under Adam-family optimizers.
    These measurements provide upper bounds
    on the minimum representation errors
    within the corresponding training-path
    activation spans.

    \item \textbf{Minimal changes in GTA accuracy
    after activation-span projection.}
    Using 100 sampled inputs per task on ViT-B/32,
    the projection residual relative to the
    sampled activation span accounts for
    approximately $1\%$ of the surrogate norm.
    Removing this component changes average
    GTA accuracy by at most $0.13$ percentage
    points across the 8-, 14-, and 20-task settings.

    \item \textbf{Higher alignment with
    corresponding task inputs.}
    Across ViT-B/32, LLaMA-3.2-1B, and Qwen2-7B,
    the task-vector-derived surrogates show
    higher alignment with input statistics
    from their corresponding tasks than with
    those from other tasks.
    This supports the presence of task-dependent
    input information in the surrogates.
\end{itemize}

Together, the theoretical characterization
and empirical findings support the practical
use of $\bm{V}\bm{\Sigma}$ as a data-free
surrogate for task-specific input information.
Although the results do not establish that
$\bm{R}_{\mathrm{scale}}$ is small under general
AdamW, they provide evidence for the weaker
condition of approximate activation-span
representability adopted in Approximation 1.
\end{tcolorbox}

\subsubsection{1. Projection error under controlled fine-tuning.}

We first examine whether the task-vector-derived
surrogate $\bm{V}\bm{\Sigma}$ can be approximately
represented by training-path input activations
under Adam-family fine-tuning.

\medskip
\noindent\textbf{Activation-span representation.}
Consider a linear layer with a task vector
$\bm{\tau}=\bm{U}\bm{\Sigma}\bm{V}^{\top}$.
For optimizer update $k$, let
$\bm{H}_k\in\mathbb{R}^{d_{\mathrm{in}}\times N_k}$
collect the input activations observed
before the update, where $N_k$ is the
number of collected activation vectors.
We define
\begin{equation}
\bm{H}
=
[\bm{H}_1,\ldots,\bm{H}_K]
\in\mathbb{R}^{d_{\mathrm{in}}\times N},
\qquad
N=\sum_{k=1}^{K}N_k.
\end{equation}

To quantify how closely
$\bm{V}\bm{\Sigma}$ can be represented
within the column span of $\bm{H}$,
we consider the least-squares problem
\begin{equation}
\bm{A}^{\star}
=
\arg\min_{\bm{A}}
\|\bm{V}\bm{\Sigma}-\bm{H}\bm{A}\|_F^2.
\end{equation}
One solution is
\begin{equation}
\bm{A}^{\star}
=
\bm{H}^{+}\bm{V}\bm{\Sigma},
\end{equation}
where $\bm{H}^{+}$ denotes the
Moore--Penrose pseudoinverse.

Recall that
$\bm{P}_H=\bm{H}\bm{H}^{+}$
is the orthogonal projector onto
the training-path activation span.
The minimum representation error is
therefore
\begin{equation}
\begin{aligned}
\epsilon_{\min}
&=
\min_{\bm{A}}
\frac{
\|\bm{V}\bm{\Sigma}-\bm{H}\bm{A}\|_F
}{
\|\bm{V}\bm{\Sigma}\|_F
}\\
&=
\frac{
\|(\bm{I}-\bm{P}_H)
\bm{V}\bm{\Sigma}\|_F
}{
\|\bm{V}\bm{\Sigma}\|_F
}.
\end{aligned}
\label{eq:minimum_activation_span_error}
\end{equation}

Thus, a small $\epsilon_{\min}$
indicates that a coefficient matrix
exists for which
$\bm{H}\bm{A}$ closely approximates
$\bm{V}\bm{\Sigma}$.
This is the activation-span
representability condition considered
in Approximation~\ref{app:datafree_surrogate_representation_AdamW}.

\medskip
\noindent\textbf{Numerical evaluation of the projection error.}
We construct an orthonormal basis
of the training-path activation span
using singular value decomposition.

Let
\begin{equation}
\bm{H}
=
\bm{U}_H\bm{\Sigma}_H\bm{Z}_H^{\top}
\label{eq:activation_matrix_svd}
\end{equation}
be the SVD of $\bm{H}$, where
$\bm{U}_H$ contains the left singular
vectors and
$\bm{\Sigma}_H$ contains the singular
values in descending order.

For numerical stability, we retain
the singular directions satisfying
\begin{equation}
\frac{\sigma_i(\bm{H})}
{\sigma_{\max}(\bm{H})}
>
\delta_H,
\qquad
\delta_H
=
\max\left\{
10^{-6},
\max(d_{\mathrm{in}},N)\epsilon_{64}
\right\},
\label{eq:zcqz-numerical-span}
\end{equation}
where $\epsilon_{64}$ denotes FP64
machine epsilon.

Let $r_H$ be the number of retained
singular values.
We define
\begin{equation}
\bm{Q}_H
=
[\bm{u}_{H,1},\ldots,\bm{u}_{H,r_H}]
\in\mathbb{R}^{d_{\mathrm{in}}\times r_H},
\label{eq:activation_span_basis}
\end{equation}
where $\bm{u}_{H,i}$ is the $i$th
left singular vector of $\bm{H}$.

Since
$\bm{Q}_H^\top\bm{Q}_H=\bm{I}_{r_H}$,
the orthogonal projector onto the
retained numerical activation span is
\begin{equation}
\bm{P}_H^{\mathrm{num}}
=
\bm{Q}_H\bm{Q}_H^\top.
\label{eq:numerical_activation_projection}
\end{equation}

We measure the relative numerical
projection error as
\begin{equation}
e_{\mathrm{rel}}
=
100
\frac{
\|(\bm{I}-\bm{P}_H^{\mathrm{num}})
\bm{V}\bm{\Sigma}\|_F
}{
\|\bm{V}\bm{\Sigma}\|_F
}.
\label{eq:zcqz-numerical-residual}
\end{equation}

Because the retained numerical span
is contained in the full activation span,
\begin{equation}
\epsilon_{\min}
\leq
\frac{e_{\mathrm{rel}}}{100}.
\label{eq:activation_error_upper_bound}
\end{equation}

Thus, the measured numerical projection
error provides an upper bound on the
minimum achievable representation error
within the full activation span.
Numerical truncation may produce nonzero
errors even under SGD, where the exact
representation holds under the stated
assumptions.

\medskip
\noindent\textbf{Experimental setup.}
We compare SGD with Adam on ViT-B/32
and with AdamW on LLaMA-3.2-1B.
For each model, we sample 100 training
examples per task across eight tasks
using seed 42.

Each task is fine-tuned separately
with an effective batch size of 100.
One or five passes over the same
samples yield $K=1$ or $K=5$
optimizer updates, respectively.

All runs use FP32 precision,
a learning rate of $10^{-5}$,
zero weight decay, and no warmup
or learning-rate schedule.

For each evaluated weight matrix,
we collect token-level input
activations before every update
and construct $\bm{H}$ as defined above.
The relative projection error
is averaged equally across the
evaluated weight matrices.

\begin{table}[ht]
\centering
\begin{tabular}{l|c|rr}
\hline
\rowcolor{gray!25}
\textbf{Model}
& \textbf{Updates $K$}
& \textbf{SGD}
& \textbf{Adam(W)} \\
\hline
\multirow{2}{*}{ViT-B/32}
& 1 & 0.1003 & 1.1704 \\
& 5 & 0.0703 & 0.9694 \\
\hline
\multirow{2}{*}{LLaMA-3.2-1B}
& 1 & 0.2873 & 5.0244 \\
& 5 & 0.2422 & 1.3851 \\
\hline
\end{tabular}
\caption{
Mean relative numerical projection
error $e_{\mathrm{rel}}$ (\%) onto
training-path activation spans.
The Adam(W) column uses Adam
for ViT-B/32 and AdamW for
LLaMA-3.2-1B.
}
\label{tab:zcqz-projection-residual}
\end{table}

\medskip
\noindent\textbf{Results.}
Table~\ref{tab:zcqz-projection-residual}
shows that Adam-family optimizers yield
mean numerical projection errors
of $0.97$--$5.02\%$.

Increasing the number of updates
from $K=1$ to $K=5$ reduces the
errors from $1.17\%$ to $0.97\%$
on ViT-B/32 and from $5.02\%$
to $1.39\%$ on LLaMA-3.2-1B.

Although the errors are higher
than those under SGD, they remain
relatively small in the evaluated
controlled settings.

By Eq.~\ref{eq:activation_error_upper_bound},
these measurements also bound the
minimum representation errors within
the corresponding activation spans.
The results therefore support
approximate activation-span
representability under Adam-family
fine-tuning.

\subsubsection{2. Effect of activation-span projection on GTA performance.}

We next examine whether removing
components outside sampled activation
spans substantially affects GTA
merging performance.

Unlike the preceding controlled
experiment, this analysis uses
the original fine-tuned ViT-B/32
checkpoints.

\medskip
\noindent\textbf{Projection using sampled checkpoint inputs.}
For each task $t$, we collect
input activations from 100 sampled
training examples using the
corresponding fine-tuned checkpoint.

Let
\begin{equation}
\widetilde{\bm{H}}_t
=
[\widetilde{\bm{h}}_{t,1},
\ldots,\widetilde{\bm{h}}_{t,N_t}]
\in\mathbb{R}^{d_{\mathrm{in}}\times N_t}
\end{equation}
denote the collected activation
matrix, where $N_t$ is the number
of activation vectors.

Unlike the training-path activation
matrix $\bm{H}_t^{\mathrm{train}}$,
$\widetilde{\bm{H}}_t$ contains
activations from a fixed
fine-tuned checkpoint.

Let
\begin{equation}
\widetilde{\bm{H}}_t
=
\widetilde{\bm{U}}_t
\widetilde{\bm{\Sigma}}_t
\widetilde{\bm{Z}}_t^\top
\end{equation}
be its SVD.
Let $\widetilde{r}_t$ denote
the retained numerical rank,
and define
\begin{equation}
\widetilde{\bm{Q}}_t
=
[\widetilde{\bm{u}}_{t,1},
\ldots,
\widetilde{\bm{u}}_{t,\widetilde{r}_t}]
\in
\mathbb{R}^{d_{\mathrm{in}}\times\widetilde{r}_t},
\label{eq:sampled_activation_basis}
\end{equation}
where $\widetilde{\bm{u}}_{t,i}$
is a retained left singular
vector of $\widetilde{\bm{H}}_t$.

The orthogonal projector onto
the sampled numerical activation
span is
\begin{equation}
\widetilde{\bm{P}}_t
=
\widetilde{\bm{Q}}_t
\widetilde{\bm{Q}}_t^\top.
\end{equation}

We construct the projected
surrogate as
\begin{equation}
\begin{aligned}
\widehat{\bm{H}}_{t,\mathrm{proj}}
&=
\widetilde{\bm{P}}_t
\widehat{\bm{H}}_t\\
&=
\widetilde{\bm{Q}}_t
\widetilde{\bm{Q}}_t^\top
\bm{V}_t\bm{\Sigma}_t.
\end{aligned}
\label{eq:projected_surrogate}
\end{equation}

The projection retains the
components of
$\widehat{\bm{H}}_t$
within the sampled activation span.

We define the removed
component as
\begin{equation}
\begin{aligned}
\bm{R}_{\mathrm{obs},t}
&=
\widehat{\bm{H}}_t
-
\widehat{\bm{H}}_{t,\mathrm{proj}}\\
&=
(\bm{I}-\widetilde{\bm{P}}_t)
\bm{V}_t\bm{\Sigma}_t.
\end{aligned}
\label{eq:7kvw-ablation-surrogate}
\end{equation}

Its relative norm is
\begin{equation}
\epsilon_{\mathrm{obs},t}
=
100
\frac{
\|\bm{R}_{\mathrm{obs},t}\|_F
}{
\|\bm{V}_t\bm{\Sigma}_t\|_F
}.
\label{eq:observed_residual_norm}
\end{equation}

Here, $\bm{R}_{\mathrm{obs},t}$
is the projection residual
associated with sampled checkpoint
activations.
It is distinct from the
optimizer-induced
$\bm{R}_{\mathrm{scale},t}$
in Lemma~\ref{lem:adamw_representation}.

\medskip
\noindent\textbf{Experimental setup.}
We evaluate ViT-B/32 in the
8-, 14-, and 20-task settings.

For each setting, we independently
learn PSI-Gates using either
the original surrogate
$\bm{V}_t\bm{\Sigma}_t$
or the projected surrogate
$\widehat{\bm{H}}_{t,\mathrm{proj}}$,
while keeping the remaining
GTA settings unchanged.

We report the average task
accuracy and the mean relative
projection residual norm across
the evaluated tasks and
weight matrices.

\begin{table}[ht]
\centering
\resizebox{\linewidth}{!}{%
\begin{tabular}{l|cccccccc|c}
\hline
\rowcolor{gray!25}
\textbf{Method}
& \textbf{SUN397}
& \textbf{Cars}
& \textbf{RESISC45}
& \textbf{EuroSAT}
& \textbf{SVHN}
& \textbf{GTSRB}
& \textbf{MNIST}
& \textbf{DTD}
& \textbf{Average} \\
\hline
GTA ($\bm{V}\bm{\Sigma}$)
& 71.45 & 73.67 & 89.62 & 95.85
& 94.60 & 96.51 & 99.30 & 71.06 & 86.51 \\
GTA ($\widehat{\bm{H}}_{\mathrm{proj}}$)
& 71.65 & 73.82 & 89.94 & 95.93
& 94.68 & 96.55 & 99.29 & 71.17 & 86.63 \\
\hline
\end{tabular}%
}
\caption{
Task accuracy (\%) on ViT-B/32
with eight tasks using the original
and activation-span-projected surrogates.
}
\label{tab:7kvw-projected-ablation}
\end{table}

\begin{table}[ht]
\centering
\begin{tabular}{c|c|cc|c}
\hline
\rowcolor{gray!25}
\textbf{Tasks}
& $\bar{\epsilon}_{\mathrm{obs}}$ (\%)
& \textbf{Original}
& \textbf{Projected}
& $\Delta_{\mathrm{acc}}$ (pp) \\
\hline
8  & 1.0562 & 86.51 & 86.63 & +0.12 \\
14 & 1.0078 & 81.60 & 81.73 & +0.13 \\
20 & 1.1176 & 77.39 & 77.38 & -0.01 \\
\hline
\end{tabular}
\caption{
Mean relative projection residual
norm and average GTA accuracy (\%)
on ViT-B/32.
Original and Projected denote GTA
using $\bm{V}\bm{\Sigma}$ and
$\widehat{\bm{H}}_{\mathrm{proj}}$,
respectively.
$\Delta_{\mathrm{acc}}$ denotes
projected minus original accuracy.
}
\label{tab:7kvw-projected-surrogate-task-counts}
\end{table}

\medskip
\noindent\textbf{Results.}
Table~\ref{tab:7kvw-projected-ablation}
reports per-task accuracy for the
eight-task setting.
Table~\ref{tab:7kvw-projected-surrogate-task-counts}
summarizes the results across task counts.

The mean relative projection
residual norm is approximately
$1\%$ in all three settings.
Removing this component changes
average GTA accuracy by
$+0.12$, $+0.13$, and
$-0.01$ percentage points
for 8, 14, and 20 tasks,
respectively.

These results indicate that
removing components outside
the sampled activation spans
has a limited effect on GTA
accuracy in the evaluated
configurations.

This provides empirical support
for using the full
task-vector-derived surrogate
without additional
activation-based projection
during merging.

\subsubsection{3. Alignment with actual task inputs.}

Finally, we examine whether
the task-vector-derived surrogate
captures input information
more closely associated with
its corresponding task than
with other tasks.

\medskip
\noindent\textbf{Alignment of second-order input statistics.}
For each task $t$, we collect
input activations from 100
training examples using seed 42
at six representative attention
and MLP weight matrices per model.

For ViT, activations are
mean-pooled over vision tokens,
including the CLS token.
For LLMs, activations are
mean-pooled over non-padding
tokens, using prompts without
reference answers.

Let
\begin{equation}
\bm{H}_{\mathrm{obs},t}
=
[\bm{h}_{t,1}^{\mathrm{obs}},
\ldots,
\bm{h}_{t,100}^{\mathrm{obs}}]
\in\mathbb{R}^{d_{\mathrm{in}}\times100}
\end{equation}
denote the resulting input
activation matrix for task $t$.

We define the uncentered
second-order input statistic
as
\begin{equation}
\bm{C}_{\mathrm{act},t}
=
\bm{H}_{\mathrm{obs},t}
\bm{H}_{\mathrm{obs},t}^\top.
\label{eq:actual_input_statistics}
\end{equation}

For the task-vector-derived
surrogate of task $i$,
we similarly define
\begin{equation}
\begin{aligned}
\bm{C}_{\mathrm{sur},i}
&=
\widehat{\bm{H}}_i
\widehat{\bm{H}}_i^\top\\
&=
(\bm{V}_i\bm{\Sigma}_i)
(\bm{V}_i\bm{\Sigma}_i)^\top.
\end{aligned}
\label{eq:surrogate_input_statistics}
\end{equation}

Both matrices belong to
$\mathbb{R}^{d_{\mathrm{in}}\times d_{\mathrm{in}}}$.
We measure their alignment using
Frobenius cosine similarity:
\begin{equation}
s_{i,t}
=
\frac{
\langle
\bm{C}_{\mathrm{sur},i},
\bm{C}_{\mathrm{act},t}
\rangle_F
}{
\|\bm{C}_{\mathrm{sur},i}\|_F
\|\bm{C}_{\mathrm{act},t}\|_F
},
\label{eq:surrogate-input-alignment}
\end{equation}
where
$\langle\bm{A},\bm{B}\rangle_F
=\operatorname{tr}(\bm{A}^\top\bm{B})$
denotes the Frobenius inner product.

Same-task alignment uses $i=t$,
whereas other-task alignment
uses $i\neq t$.
The results are averaged over
the corresponding task pairs
and evaluated weight matrices.

\begin{table}[ht]
\centering
\begin{tabular}{l|rr}
\hline
\rowcolor{gray!25}
\textbf{Model}
& \textbf{Same-task}
& \textbf{Other-task} \\
\hline
ViT-B/32     & 0.1508 & 0.0572 \\
LLaMA-3.2-1B & 0.2017 & 0.1480 \\
Qwen2-7B     & 0.1268 & 0.0902 \\
\hline
\end{tabular}
\caption{
Mean Frobenius cosine similarity
between surrogate and actual-input
second-order statistics.
}
\label{tab:surrogate-input-alignment}
\end{table}

\medskip
\noindent\textbf{Results.}
Table~\ref{tab:surrogate-input-alignment}
shows higher same-task than
other-task alignment across
all three models.

The corresponding similarities
are $0.1508$ versus $0.0572$
for ViT-B/32, $0.2017$
versus $0.1480$ for
LLaMA-3.2-1B, and
$0.1268$ versus $0.0902$
for Qwen2-7B.

These results suggest that
the surrogate contains input
information more closely
associated with its corresponding
task, although the absolute
alignment remains limited.

\subsubsection{Discussion.}

The three analyses provide
complementary empirical support
for Approximation~\ref{app:datafree_surrogate_representation_AdamW}.

The controlled experiments support
approximate activation-span
representability under Adam-family
fine-tuning.
The projection ablation shows
limited sensitivity of GTA
accuracy to removing components
outside sampled activation spans.
The alignment analysis further
indicates that the surrogate
contains task-dependent input
information.

Together, these findings support
the practical use of
$\bm{V}\bm{\Sigma}$ as a data-free
surrogate, but do not establish
that the optimizer-induced
adaptive-scaling residual
is small in general.

Actual activations are used only
for post-hoc analyses and the
projection ablation.
Standard GTA constructs its
surrogate directly from task
vectors and learns PSI-Gates
without access to the original
training data or fine-tuning
trajectory.

\newpage

\subsection{Proof of Theorem 2: Analysis of Finite-Step PSI-Gate Optimization}
\label{sec:finite_step_analysis}

We provide the complete statement and proof of
Theorem~\ref{thm:finite_step_gate} under row-shared
Adam-type updates.
We first derive the optimal PSI-Gate and express
the optimization error in terms of the surrogate
covariance matrix.
We then establish the row-wise polynomial
representation, characterize its identity-preserving
behavior, and recover GD as a special case.
The surrogate representations remain fixed
throughout the analysis.

\begin{tcolorbox}[
    breakable,
    colback=gray!10,
    colframe=gray!65,
    boxrule=0.8pt,
    arc=2mm,
    left=10pt, right=10pt, top=8pt, bottom=8pt
]
\textbf{Theorem 2 (Identity-Preserving Bias of Finite-Step Optimization).}

For task $t$, consider the PSI surrogate loss
\begin{equation}
\mathcal{L}_{\mathrm{PSI}}^{(t)}(\bm{G}_t)
=
\sum_{\substack{i\in\mathcal{T}\\i\neq t}}
\|\bm{G}_t\widehat{\bm{H}}_i\|_F^2
+
\|\bm{G}_t\widehat{\bm{H}}_t
-\widehat{\bm{H}}_t\|_F^2,
\end{equation}
where
$\bm{G}_t\in
\mathbb{R}^{d_{\mathrm{in}}\times d_{\mathrm{in}}}$.

Define
\begin{equation}
\bm{C}_i
=
\widehat{\bm{H}}_i
\widehat{\bm{H}}_i^\top,
\qquad
\bm{S}
=
\sum_{i\in\mathcal{T}}\bm{C}_i,
\end{equation}
and assume $\bm{S}\succ\bm{0}$.
Then the loss is strictly convex, with the
unique minimizer
\begin{equation}
\bm{G}_t^*
=
\bm{C}_t\bm{S}^{-1}.
\label{eq:theorem2_optimal_gate}
\end{equation}

Consider Adam-type updates with zero weight decay,
zero-initialized first moments, and row-shared
adaptive scaling,
\begin{equation}
\bm{D}_{t,k}
=
\bm{a}_{t,k}\bm{1}^{\top},
\qquad k=1,\ldots,K,
\end{equation}
where
$\bm{a}_{t,k}\in\mathbb{R}^{d_{\mathrm{in}}}$
contains positive row-wise scaling factors.

Let $\beta_1\in[0,1)$ denote the first-moment
decay factor and $\zeta>0$ the learning rate.
The updates are
\begin{equation}
\begin{aligned}
\bm{\Gamma}_{t,k}
&=
\nabla_{\bm{G}_t}
\mathcal{L}_{\mathrm{PSI}}^{(t)}
(\bm{G}_t^{(k-1)}),\\
\bm{M}_{t,k}
&=
\beta_1\bm{M}_{t,k-1}
+(1-\beta_1)\bm{\Gamma}_{t,k},\\
\bm{G}_t^{(k)}
&=
\bm{G}_t^{(k-1)}
-\zeta\operatorname{diag}(\bm{a}_{t,k})
\widehat{\bm{M}}_{t,k},
\end{aligned}
\label{eq:theorem2_adaptive_updates}
\end{equation}
where
$\widehat{\bm{M}}_{t,k}
=\bm{M}_{t,k}/(1-\beta_1^k)$.

Initialize
$\bm{G}_t^{(0)}=\bm{I}$
and $\bm{M}_{t,0}=\bm{0}$.

\medskip
\noindent\textbf{Finite-step representation.}
After $K$ updates,
\begin{equation}
\bm{G}_t^{(K)}
=
\bm{G}_t^*
+
\sum_{j=1}^{d_{\mathrm{in}}}
\bm{e}_j\bm{e}_j^\top
(\bm{I}-\bm{G}_t^*)
p_{t,j,K}(\bm{S}),
\label{eq:theorem2_rowwise_finite_step}
\end{equation}
where $\bm{e}_j$ is the $j$th standard
basis vector and $p_{t,j,K}$ is a
row-specific polynomial.

For row $j$, let $a_{t,j,k}>0$ denote
the corresponding scaling factor.
Define
\begin{equation}
\nu_k
=
\frac{1-\beta_1}{1-\beta_1^k},
\qquad
\rho_{t,j,k}
=
\frac{\beta_1(1-\beta_1^{k-1})}
{1-\beta_1^k}
\frac{a_{t,j,k}}{a_{t,j,k-1}},
\end{equation}
where $\rho_{t,j,k}$ is defined for $k\geq2$.

The row-specific polynomials satisfy
\begin{equation}
\begin{aligned}
p_{t,j,0}(x)
&=1,\\
p_{t,j,1}(x)
&=1-2\zeta a_{t,j,1}x,\\
p_{t,j,k}(x)
&=
(1+\rho_{t,j,k}
-2\zeta\nu_k a_{t,j,k}x)
p_{t,j,k-1}(x)\\
&\quad
-\rho_{t,j,k}p_{t,j,k-2}(x),
\qquad k\geq2.
\end{aligned}
\label{eq:theorem2_rowwise_polynomial}
\end{equation}

For a polynomial
$p(x)=\sum_{\ell=0}^{m}c_\ell x^\ell$,
we define
$p(\bm{S})=\sum_{\ell=0}^{m}c_\ell\bm{S}^\ell$,
where $\bm{S}^0=\bm{I}$.

\medskip
\noindent\textbf{Identity-preserving behavior.}
For every fixed finite $K$ and
fixed scaling sequence,
\begin{equation}
p_{t,j,K}(0)=1,
\qquad
\lim_{x\to0}p_{t,j,K}(x)=1.
\label{eq:theorem2_identity_property}
\end{equation}

Thus, the displacement from identity
is attenuated along sufficiently
small-eigenvalue directions of $\bm{S}$,
conditional on the realized scaling sequence.

\medskip
\noindent\textbf{GD as a special case.}
Setting $\beta_1=0$ and
$\bm{a}_{t,k}=\bm{1}$ for all $k$
recovers GD, for which
\begin{equation}
p_{t,j,K}(\bm{S})
=
(\bm{I}-2\zeta\bm{S})^K.
\end{equation}

Consequently,
\begin{equation}
\bm{G}_t^{(K)}
=
\bm{G}_t^*
+
(\bm{I}-\bm{G}_t^*)
(\bm{I}-2\zeta\bm{S})^K.
\label{eq:theorem2_gd_special_case}
\end{equation}
\end{tcolorbox}

\begin{proof}
We prove the theorem in five steps.
We first derive the optimal gate and express
the gradient in terms of the optimization error.
We then obtain the row-wise error recurrence,
establish its polynomial representation, and
analyze the resulting identity-preserving behavior.

\medskip
\noindent\textbf{1. Optimal PSI-Gate and gradient.}

Using
$\|\bm{A}\|_F^2
=\operatorname{tr}(\bm{A}\bm{A}^{\top})$,
the PSI surrogate loss can be written as
\begin{equation}
\begin{aligned}
\mathcal{L}_{\mathrm{PSI}}^{(t)}(\bm{G}_t)
&=
\sum_{i\neq t}
\operatorname{tr}
(\bm{G}_t\bm{C}_i\bm{G}_t^\top)\\
&\quad+
\operatorname{tr}
\bigl[
(\bm{G}_t-\bm{I})\bm{C}_t
(\bm{G}_t-\bm{I})^\top
\bigr]\\
&=
\operatorname{tr}
(\bm{G}_t\bm{S}\bm{G}_t^\top)\\
&\quad
-2\operatorname{tr}(\bm{G}_t\bm{C}_t)
+\operatorname{tr}(\bm{C}_t).
\end{aligned}
\label{eq:theorem2_quadratic}
\end{equation}

Since $\bm{S}\succ\bm{0}$,
the loss is strictly convex in $\bm{G}_t$.
Its gradient is
\begin{equation}
\nabla_{\bm{G}_t}
\mathcal{L}_{\mathrm{PSI}}^{(t)}(\bm{G}_t)
=
2(\bm{G}_t\bm{S}-\bm{C}_t).
\label{eq:theorem2_gradient}
\end{equation}

Setting the gradient to zero gives
$\bm{G}_t^*\bm{S}=\bm{C}_t$.
Therefore,
\begin{equation}
\bm{G}_t^*=\bm{C}_t\bm{S}^{-1},
\end{equation}
which proves Eq.~\ref{eq:theorem2_optimal_gate}.

Define the optimization error as
\begin{equation}
\bm{E}_{t,k}
=
\bm{G}_t^{(k)}-\bm{G}_t^*.
\label{eq:theorem2_error_definition}
\end{equation}

Using $\bm{G}_t^*\bm{S}=\bm{C}_t$,
the gradient at update $k$ becomes
\begin{equation}
\begin{aligned}
\bm{\Gamma}_{t,k}
&=
2(\bm{G}_t^{(k-1)}\bm{S}
-\bm{C}_t)\\
&=
2\bm{E}_{t,k-1}\bm{S}.
\end{aligned}
\label{eq:theorem2_error_gradient}
\end{equation}

Thus, the gradient depends linearly
on the optimization error and the
surrogate covariance matrix $\bm{S}$.

\medskip
\noindent\textbf{2. Expanding the bias-corrected first moment.}

The first-moment update is
\begin{equation}
\bm{M}_{t,k}
=
\beta_1\bm{M}_{t,k-1}
+(1-\beta_1)\bm{\Gamma}_{t,k},
\end{equation}
with $\bm{M}_{t,0}=\bm{0}$.

Expanding the recurrence gives
\begin{equation}
\bm{M}_{t,k}
=
(1-\beta_1)
\sum_{s=1}^{k}
\beta_1^{k-s}\bm{\Gamma}_{t,s}.
\end{equation}

After bias correction,
\begin{equation}
\widehat{\bm{M}}_{t,k}
=
\frac{1-\beta_1}{1-\beta_1^k}
\sum_{s=1}^{k}
\beta_1^{k-s}\bm{\Gamma}_{t,s}.
\end{equation}

For $k\geq2$, this can be rewritten as
\begin{equation}
\widehat{\bm{M}}_{t,k}
=
\mu_k\widehat{\bm{M}}_{t,k-1}
+\nu_k\bm{\Gamma}_{t,k},
\label{eq:theorem2_moment_recurrence}
\end{equation}
where
\begin{equation}
\mu_k
=
\frac{\beta_1(1-\beta_1^{k-1})}
{1-\beta_1^k},
\qquad
\nu_k
=
\frac{1-\beta_1}{1-\beta_1^k}.
\end{equation}

At the first update,
$\widehat{\bm{M}}_{t,1}
=\bm{\Gamma}_{t,1}$.

Thus, the bias-corrected first moment
remains a weighted combination of
the previous first moment and the
current gradient.

\medskip
\noindent\textbf{3. Row-wise optimization-error recurrence.}

Under row-shared adaptive scaling,
$\bm{D}_{t,k}
=\bm{a}_{t,k}\bm{1}^{\top}$,
we have
\begin{equation}
\bm{D}_{t,k}\odot
\widehat{\bm{M}}_{t,k}
=
\operatorname{diag}(\bm{a}_{t,k})
\widehat{\bm{M}}_{t,k}.
\end{equation}

Subtracting $\bm{G}_t^*$ from
the gate update gives
\begin{equation}
\bm{E}_{t,k}
=
\bm{E}_{t,k-1}
-
\zeta\operatorname{diag}(\bm{a}_{t,k})
\widehat{\bm{M}}_{t,k}.
\label{eq:theorem2_error_update}
\end{equation}

For row $j$, define
\begin{equation}
\bm{r}_{t,j,k}^{\top}
=
\bm{e}_j^\top\bm{E}_{t,k},
\qquad
\widehat{\bm{m}}_{t,j,k}^{\top}
=
\bm{e}_j^\top\widehat{\bm{M}}_{t,k}.
\end{equation}

Because the scaling matrix acts
independently on each row,
Eq.~\ref{eq:theorem2_error_update} gives
\begin{equation}
\bm{r}_{t,j,k}^{\top}
=
\bm{r}_{t,j,k-1}^{\top}
-
\zeta a_{t,j,k}
\widehat{\bm{m}}_{t,j,k}^{\top}.
\label{eq:theorem2_row_error}
\end{equation}

Substituting
Eq.~\ref{eq:theorem2_moment_recurrence}
and using
Eq.~\ref{eq:theorem2_error_gradient},
we obtain
\begin{equation}
\begin{aligned}
\bm{r}_{t,j,k}^{\top}
={}&
\bm{r}_{t,j,k-1}^{\top}
-\zeta a_{t,j,k}\mu_k
\widehat{\bm{m}}_{t,j,k-1}^{\top}\\
&-2\zeta a_{t,j,k}\nu_k
\bm{r}_{t,j,k-1}^{\top}\bm{S}.
\end{aligned}
\label{eq:theorem2_row_error_moment}
\end{equation}

From the preceding update,
\begin{equation}
\bm{r}_{t,j,k-1}^{\top}
-
\bm{r}_{t,j,k-2}^{\top}
=
-\zeta a_{t,j,k-1}
\widehat{\bm{m}}_{t,j,k-1}^{\top}.
\end{equation}

Since $a_{t,j,k-1}>0$,
\begin{equation}
\widehat{\bm{m}}_{t,j,k-1}^{\top}
=
\frac{
\bm{r}_{t,j,k-2}^{\top}
-
\bm{r}_{t,j,k-1}^{\top}
}{
\zeta a_{t,j,k-1}
}.
\end{equation}

Substituting this expression into
Eq.~\ref{eq:theorem2_row_error_moment}
gives
\begin{equation}
\begin{aligned}
\bm{r}_{t,j,k}^{\top}
={}&
\bm{r}_{t,j,k-1}^{\top}
\bigl[
(1+\rho_{t,j,k})\bm{I}
-2\zeta\nu_k a_{t,j,k}\bm{S}
\bigr]\\
&-\rho_{t,j,k}
\bm{r}_{t,j,k-2}^{\top},
\end{aligned}
\label{eq:theorem2_row_recurrence}
\end{equation}
where
\begin{equation}
\rho_{t,j,k}
=
\mu_k
\frac{a_{t,j,k}}{a_{t,j,k-1}}.
\end{equation}

Thus, each row follows a second-order
recurrence with time-varying coefficients.
The first-moment accumulation introduces
dependence on the previous optimization
error, while adaptive scaling determines
the row-specific coefficients.

\medskip
\noindent\textbf{4. Row-wise polynomial representation.}

We now establish the polynomial
representation of the row-wise
optimization error.

From identity initialization,
\begin{equation}
\bm{E}_{t,0}
=
\bm{I}-\bm{G}_t^*,
\end{equation}
so
\begin{equation}
\bm{r}_{t,j,0}^{\top}
=
\bm{e}_j^\top
(\bm{I}-\bm{G}_t^*).
\end{equation}

At the first update,
$\widehat{\bm{M}}_{t,1}
=\bm{\Gamma}_{t,1}$.
Using
Eq.~\ref{eq:theorem2_error_gradient},
\begin{equation}
\begin{aligned}
\bm{r}_{t,j,1}^{\top}
&=
\bm{r}_{t,j,0}^{\top}
-2\zeta a_{t,j,1}
\bm{r}_{t,j,0}^{\top}\bm{S}\\
&=
\bm{r}_{t,j,0}^{\top}
(\bm{I}-2\zeta a_{t,j,1}\bm{S}).
\end{aligned}
\end{equation}

Define the row-specific polynomials
as in Eq.~\ref{eq:theorem2_rowwise_polynomial}.
We prove by induction that
\begin{equation}
\bm{r}_{t,j,k}^{\top}
=
\bm{r}_{t,j,0}^{\top}
p_{t,j,k}(\bm{S}).
\label{eq:theorem2_row_polynomial_identity}
\end{equation}

The identity holds for $k=0$ and $k=1$
by the initial conditions.

Assume it holds at steps $k-1$ and $k-2$.
Substituting into
Eq.~\ref{eq:theorem2_row_recurrence}
gives
\begin{equation}
\begin{aligned}
\bm{r}_{t,j,k}^{\top}
={}&
\bm{r}_{t,j,0}^{\top}
p_{t,j,k-1}(\bm{S})
\bigl[
(1+\rho_{t,j,k})\bm{I}\\
&\qquad
-2\zeta\nu_k a_{t,j,k}\bm{S}
\bigr]\\
&-\rho_{t,j,k}
\bm{r}_{t,j,0}^{\top}
p_{t,j,k-2}(\bm{S}).
\end{aligned}
\end{equation}

Since the polynomials are evaluated
at the same matrix $\bm{S}$,
they commute with $\bm{S}$.
Therefore,
\begin{equation}
\bm{r}_{t,j,k}^{\top}
=
\bm{r}_{t,j,0}^{\top}
p_{t,j,k}(\bm{S}).
\end{equation}

This establishes
Eq.~\ref{eq:theorem2_row_polynomial_identity}
for every $k$.

Collecting all rows,
\begin{equation}
\begin{aligned}
\bm{E}_{t,K}
&=
\sum_{j=1}^{d_{\mathrm{in}}}
\bm{e}_j
\bm{r}_{t,j,K}^{\top}\\
&=
\sum_{j=1}^{d_{\mathrm{in}}}
\bm{e}_j\bm{e}_j^\top
(\bm{I}-\bm{G}_t^*)
p_{t,j,K}(\bm{S}).
\end{aligned}
\end{equation}

Since
$\bm{G}_t^{(K)}
=\bm{G}_t^*+\bm{E}_{t,K}$,
we obtain
\begin{equation}
\bm{G}_t^{(K)}
=
\bm{G}_t^*
+
\sum_{j=1}^{d_{\mathrm{in}}}
\bm{e}_j\bm{e}_j^\top
(\bm{I}-\bm{G}_t^*)
p_{t,j,K}(\bm{S}),
\end{equation}
which proves the finite-step
representation in
Eq.~\ref{eq:theorem2_rowwise_finite_step}.

\medskip
\noindent\textbf{5. Identity-preserving behavior and GD special case.}

We first examine the polynomial
along eigen-directions of $\bm{S}$.
Let
\begin{equation}
\bm{S}\bm{q}_{\ell}
=
\lambda_{\ell}\bm{q}_{\ell},
\qquad
\|\bm{q}_{\ell}\|_2=1,
\end{equation}
where $\lambda_{\ell}>0$.

Since
$p_{t,j,K}(\bm{S})\bm{q}_{\ell}
=p_{t,j,K}(\lambda_{\ell})\bm{q}_{\ell}$,
the row-wise representation gives
\begin{equation}
\begin{aligned}
&\bm{e}_j^\top
(\bm{G}_t^{(K)}-\bm{I})
\bm{q}_{\ell}\\
&\quad=
[1-p_{t,j,K}(\lambda_{\ell})]
\bm{e}_j^\top
(\bm{G}_t^*-\bm{I})
\bm{q}_{\ell}.
\end{aligned}
\label{eq:theorem2_row_identity_displacement}
\end{equation}

Taking absolute values yields
\begin{equation}
\begin{aligned}
&\left|
\bm{e}_j^\top
(\bm{G}_t^{(K)}-\bm{I})\bm{q}_{\ell}
\right|\\
&\quad=
|1-p_{t,j,K}(\lambda_{\ell})|
\left|
\bm{e}_j^\top
(\bm{G}_t^*-\bm{I})\bm{q}_{\ell}
\right|.
\end{aligned}
\label{eq:theorem2_row_identity_norm}
\end{equation}

Thus, $|1-p_{t,j,K}(\lambda_{\ell})|$
measures the magnitude of the
displacement from identity relative
to the displacement toward the
optimal gate for row $j$ along
eigen-direction $\bm{q}_{\ell}$.

To examine small-eigenvalue directions,
evaluate the polynomial recurrence
at $x=0$:
\begin{equation}
\begin{aligned}
p_{t,j,k}(0)
={}&
(1+\rho_{t,j,k})
p_{t,j,k-1}(0)\\
&-\rho_{t,j,k}
p_{t,j,k-2}(0).
\end{aligned}
\end{equation}

Since
$p_{t,j,0}(0)=p_{t,j,1}(0)=1$,
induction gives
\begin{equation}
p_{t,j,K}(0)=1
\end{equation}
for every finite $K$.

For a fixed scaling sequence,
$p_{t,j,K}(x)$ is a polynomial
and is therefore continuous.
Consequently,
\begin{equation}
\lim_{x\to0}
|1-p_{t,j,K}(x)|=0.
\end{equation}

Together with
Eq.~\ref{eq:theorem2_row_identity_norm},
this shows that the displacement
from identity is attenuated along
sufficiently small-eigenvalue directions.

This conclusion holds for a fixed
finite optimization budget and
realized scaling sequence.
It does not imply monotone decay
or convergence under arbitrary
row-shared adaptive scaling.

\medskip
\noindent\textbf{GD special case.}

Finally, consider
$\beta_1=0$ and
$\bm{a}_{t,k}=\bm{1}$ for all $k$.

In this case,
$\widehat{\bm{M}}_{t,k}
=\bm{\Gamma}_{t,k}$,
and the gate update reduces to
\begin{equation}
\bm{G}_t^{(k)}
=
\bm{G}_t^{(k-1)}
-\zeta\bm{\Gamma}_{t,k},
\end{equation}
which is full-batch GD.

Furthermore,
$\nu_k=1$ and
$\rho_{t,j,k}=0$.
The polynomial recurrence becomes
\begin{equation}
p_{t,j,k}(x)
=
(1-2\zeta x)p_{t,j,k-1}(x).
\end{equation}

With $p_{t,j,0}(x)=1$,
\begin{equation}
p_{t,j,K}(x)
=
(1-2\zeta x)^K.
\end{equation}

The polynomial is now identical
across all rows. Therefore,
\begin{equation}
\begin{aligned}
\bm{G}_t^{(K)}
&=
\bm{G}_t^*
+
\sum_{j=1}^{d_{\mathrm{in}}}
\bm{e}_j\bm{e}_j^\top
(\bm{I}-\bm{G}_t^*)
(\bm{I}-2\zeta\bm{S})^K\\
&=
\bm{G}_t^*
+
(\bm{I}-\bm{G}_t^*)
(\bm{I}-2\zeta\bm{S})^K.
\end{aligned}
\end{equation}

Moreover, the stronger condition
$0<2\zeta\lambda_{\max}(\bm{S})<1$
ensures
\begin{equation}
0<p_K(\lambda_{\ell})
=
(1-2\zeta\lambda_{\ell})^K<1,
\qquad K\geq1.
\end{equation}

For a fixed $K$, smaller eigenvalues
yield larger residual multipliers,
retaining more of the identity
initialization.
These multipliers also decrease
monotonically with additional
GD updates.

This stronger monotonic relationship
is not guaranteed under general
row-shared adaptive scaling.

The GD representation follows,
completing the proof.
\end{proof}

\newpage

\subsection{Empirical Analysis of Finite-Step Gate Optimization}
\label{app:finite_step_beyond_gd}

Theorem~\ref{thm:finite_step_gate} establishes
a finite-step identity-preserving structure
under row-shared Adam-type updates, with GD
as a special case.
Since GTA uses entrywise Adam scaling, the
row-wise polynomial representation does not
generally apply to its actual optimization.
We therefore examine finite-step optimization
empirically, comparing momentum GD and Adam
with closed-form ACTMat and evaluating the
effect of the Adam update budget.

\begin{tcolorbox}[
    breakable,
    colback=gray!10,
    colframe=gray!65,
    boxrule=0.8pt,
    arc=2mm,
    left=10pt, right=10pt, top=8pt, bottom=8pt
]
\textbf{Empirical Support for Finite-Step Optimization under Entrywise Adam.}

We summarize three findings from the ViT-B/32
experiments across the 8-, 14-, and 20-task settings.

\begin{itemize}
    \item \textbf{Finite-step optimization outperforms
    closed-form ACTMat despite higher PSI losses.}
    At $K=300$, momentum GD improves merging accuracy
    over ACTMat by 2.08--2.63 percentage points,
    while Adam achieves gains of 3.68--5.16 points.
    Both optimizers yield lower preservation losses
    despite higher suppression losses.

    \item \textbf{Adam achieves higher accuracy and
    lower preservation loss than momentum GD.}
    At the same update budget ($K=300$), Adam
    improves accuracy by 1.48--3.08 percentage
    points across the three settings, while
    exhibiting higher suppression and overall
    PSI losses.

    \item \textbf{Additional Adam updates reduce
    PSI loss but degrade merging accuracy.}
    Increasing $K$ from 300 to 1200 consistently
    decreases the PSI surrogate loss, but increases
    preservation loss and reduces accuracy by
    1.50--2.79 percentage points.
    Among the tested budgets, $K=300$ achieves
    the highest accuracy in all three settings.
\end{itemize}

These findings support the role of finite-step
optimization in balancing task preservation
and interference suppression under entrywise Adam,
without assuming the row-wise polynomial dynamics
of Theorem~\ref{thm:finite_step_gate}.
\end{tcolorbox}

\paragraph{Entrywise Adam updates for PSI-Gate optimization.}
Following Algorithm~\ref{alg:adamw_matrix},
we optimize each PSI-Gate using Adam with
zero weight decay and a constant learning
rate $\zeta$.
The task vectors and surrogate input
representations remain fixed.

Using $\bm{C}_t$ and $\bm{S}$ defined in
Theorem~\ref{thm:finite_step_gate},
the full-batch gradient at update $k$ is
\begin{equation}
\begin{aligned}
\bm{\Gamma}_{t,k}
&=
\nabla_{\bm{G}_t}
\mathcal{L}_{\mathrm{PSI}}^{(t)}
(\bm{G}_t^{(k-1)})\\
&=
2(\bm{G}_t^{(k-1)}\bm{S}-\bm{C}_t).
\end{aligned}
\label{eq:adam_gate_gradient}
\end{equation}

The first and second moments follow
the recursions in
Algorithm~\ref{alg:adamw_matrix},
with
$\bm{M}_{t,0}=\bm{N}_{t,0}=\bm{0}$.
Their bias-corrected estimates are
$\widehat{\bm{M}}_{t,k}
=\bm{M}_{t,k}/(1-\beta_1^k)$
and
$\widehat{\bm{N}}_{t,k}
=\bm{N}_{t,k}/(1-\beta_2^k)$.

The gate update is
\begin{equation}
\bm{G}_t^{(k)}
=
\bm{G}_t^{(k-1)}
-
\zeta
(\bm{D}_{t,k}\odot
\widehat{\bm{M}}_{t,k}),
\label{eq:adam_gate_update}
\end{equation}
where the entrywise adaptive scaling is
\begin{equation}
[\bm{D}_{t,k}]_{p,q}
=
\frac{1}{
\sqrt{[\widehat{\bm{N}}_{t,k}]_{p,q}}
+\epsilon
}.
\label{eq:adam_gate_scaling}
\end{equation}

Unlike the row-shared scaling condition
in Eq.~\ref{eq:row_shared_adam_update},
the scaling factors in
Eq.~\ref{eq:adam_gate_scaling}
can differ across both rows and columns.
Consequently, the resulting error dynamics
need not admit the row-wise polynomial
representation of Theorem~\ref{thm:finite_step_gate}.

For comparison, momentum GD uses
\begin{equation}
\begin{aligned}
\bm{G}_t^{(k)}
&=
\bm{G}_t^{(k-1)}
-\zeta\bm{\Gamma}_{t,k}\\
&\quad+
\beta(\bm{G}_t^{(k-1)}
-\bm{G}_t^{(k-2)}),
\end{aligned}
\label{eq:empirical_momentum_update}
\end{equation}
where $\beta=0.9$ and
$\bm{G}_t^{(-1)}=\bm{G}_t^{(0)}=\bm{I}$.

\paragraph{Experimental setup and evaluation.}
We evaluate ViT-B/32 in the 8-, 14-, and
20-task settings.
All finite-step runs use identity initialization,
a constant learning rate of $10^{-3}$,
a global merging coefficient $\alpha=1$,
and FP32 computation.

We first compare momentum GD and Adam
using the same PSI surrogate and
$K=300$ updates.
Closed-form ACTMat serves as the
surrogate-optimum reference.
We then evaluate Adam with
$K\in\{50,300,1200\}$.

To characterize the preservation--suppression
balance, we separately evaluate the two
components of the PSI surrogate:
\begin{equation}
\begin{aligned}
\mathcal{L}_{\mathrm{pres}}^{(t)}
&=
\|\bm{G}_t\widehat{\bm{H}}_t
-\widehat{\bm{H}}_t\|_F^2,\\
\mathcal{L}_{\mathrm{supp}}^{(t)}
&=
\sum_{\substack{i\in\mathcal{T}\\i\neq t}}
\|\bm{G}_t\widehat{\bm{H}}_i\|_F^2.
\end{aligned}
\label{eq:empirical_psi_components}
\end{equation}

Their sum gives
$\mathcal{L}_{\mathrm{PSI}}^{(t)}$.
All reported losses within each task
setting are evaluated using the same
surrogate and aggregation protocol.

\paragraph{Comparison with closed-form ACTMat.}

\begin{table}[ht]
    \centering
    \begin{tabular}{lrrrr}
        \hline
        \rowcolor{gray!25}
        \textbf{Method}
        & \textbf{Avg. (\%)}
        & \textbf{Pres. loss}
        & \textbf{Supp. loss}
        & \textbf{PSI loss} \\
        \hline
        \multicolumn{5}{c}{\textbf{8-task setting}} \\
        \hline
        GTA (momentum GD)
        & 85.03 & 7.63 & 29.30 & 36.93 \\
        GTA (Adam)
        & \textbf{86.51} & 5.87 & 49.24 & 55.11 \\
        ACTMat (closed form)
        & 82.83 & 9.12 & 5.64 & 14.76 \\
        \hline
        \multicolumn{5}{c}{\textbf{14-task setting}} \\
        \hline
        GTA (momentum GD)
        & 79.59 & 18.66 & 109.02 & 127.68 \\
        GTA (Adam)
        & \textbf{81.60} & 14.58 & 191.85 & 206.44 \\
        ACTMat (closed form)
        & 76.96 & 23.52 & 11.06 & 34.58 \\
        \hline
        \multicolumn{5}{c}{\textbf{20-task setting}} \\
        \hline
        GTA (momentum GD)
        & 74.31 & 33.95 & 290.76 & 324.70 \\
        GTA (Adam)
        & \textbf{77.39} & 26.94 & 509.84 & 536.78 \\
        ACTMat (closed form)
        & 72.23 & 45.80 & 17.83 & 63.64 \\
        \hline
    \end{tabular}
    \caption{
        Finite-step PSI-Gate optimization with
        momentum GD and Adam, compared with
        closed-form ACTMat on ViT-B/32.
        Both optimizers use $K=300$ updates
        and a learning rate of $10^{-3}$;
        momentum GD uses $\beta=0.9$.
        Avg.\ denotes mean task accuracy.
        Pres.\ and Supp.\ denote preservation
        and suppression losses, respectively.
        Losses within each setting are
        evaluated using the same PSI surrogate.
    }
    \label{tab:adam_momentum_comparison}
\end{table}

Table~\ref{tab:adam_momentum_comparison}
shows that both finite-step optimizers
achieve higher merging accuracy than
closed-form ACTMat across all three
task settings.

Compared with ACTMat, momentum GD
improves accuracy by 2.20, 2.63, and
2.08 percentage points in the 8-,
14-, and 20-task settings, respectively.
The corresponding improvements for
Adam are 3.68, 4.64, and 5.16 points.

Both optimizers yield lower preservation
losses than ACTMat, although their
suppression and overall PSI losses
are higher.
Thus, lower surrogate loss does not
necessarily correspond to higher
downstream merging accuracy.

At the same update budget, Adam
outperforms momentum GD by 1.48,
2.01, and 3.08 percentage points.
Adam also achieves lower preservation
losses, despite higher suppression
and overall PSI losses.
These results indicate that the
two optimizers reach different
preservation--suppression balances,
even when optimizing the same surrogate.

The consistent improvement over
closed-form ACTMat motivates a closer
examination of how the finite update
budget affects Adam-based gate optimization.

\paragraph{Effect of the Adam update budget.}

\begin{table}[ht]
    \centering
    \begin{tabular}{lrrrr}
        \hline
        \rowcolor{gray!25}
        \textbf{Method}
        & \textbf{Avg. (\%)}
        & \textbf{Pres. loss}
        & \textbf{Supp. loss}
        & \textbf{PSI loss} \\
        \hline
        \multicolumn{5}{c}{\textbf{8-task setting}} \\
        \hline
        GTA (Adam, $K=50$)
        & 85.33 & 6.08 & 80.06 & 86.14 \\
        GTA (Adam, $K=300$)
        & \textbf{86.51} & 5.87 & 49.24 & 55.11 \\
        GTA (Adam, $K=1200$)
        & 83.99 & 7.07 & 10.24 & 17.30 \\
        ACTMat (closed form)
        & 82.83 & 9.12 & 5.64 & 14.76 \\
        \hline
        \multicolumn{5}{c}{\textbf{14-task setting}} \\
        \hline
        GTA (Adam, $K=50$)
        & 79.64 & 14.47 & 299.31 & 313.78 \\
        GTA (Adam, $K=300$)
        & \textbf{81.60} & 14.58 & 191.85 & 206.44 \\
        GTA (Adam, $K=1200$)
        & 78.81 & 18.47 & 29.36 & 47.83 \\
        ACTMat (closed form)
        & 76.96 & 23.52 & 11.06 & 34.58 \\
        \hline
        \multicolumn{5}{c}{\textbf{20-task setting}} \\
        \hline
        GTA (Adam, $K=50$)
        & 74.50 & 26.21 & 773.83 & 800.05 \\
        GTA (Adam, $K=300$)
        & \textbf{77.39} & 26.94 & 509.84 & 536.78 \\
        GTA (Adam, $K=1200$)
        & 75.89 & 35.97 & 63.06 & 99.02 \\
        ACTMat (closed form)
        & 72.23 & 45.80 & 17.83 & 63.64 \\
        \hline
    \end{tabular}
    \caption{
        Effect of the Adam update budget on
        ViT-B/32 merging performance.
        All runs use identical surrogate
        objectives and optimization settings,
        except for the number of updates $K$.
        Avg.\ denotes mean task accuracy;
        Pres.\ and Supp.\ denote preservation
        and suppression losses, respectively.
        Losses within each task setting are
        evaluated using the same PSI surrogate.
    }
    \label{tab:adam_finite_step}
\end{table}

Table~\ref{tab:adam_finite_step}
examines the effect of increasing the
number of Adam updates.
Among the tested budgets, $K=300$
achieves the highest average accuracy:
$86.51\%$, $81.60\%$, and $77.39\%$
in the 8-, 14-, and 20-task settings,
respectively.

Increasing $K$ from 50 to 300
improves accuracy in all three settings,
while reducing suppression and overall
PSI losses.
However, further increasing $K$ from
300 to 1200 decreases accuracy by
2.52, 2.79, and 1.50 percentage points,
respectively.

Over the latter interval, the PSI
surrogate loss consistently decreases,
from 55.11 to 17.30, 206.44 to 47.83,
and 536.78 to 99.02.
Suppression losses also decrease
substantially, whereas preservation
losses increase in every setting.

Thus, additional Adam updates improve
the surrogate objective but shift the
preservation--suppression balance
toward stronger suppression and
weaker preservation.
This shift is accompanied by lower
downstream merging accuracy.

Importantly, the preservation loss
does not decrease monotonically with
the update budget across all settings.
The results therefore support the
specific comparison between $K=300$
and $K=1200$, rather than a general
monotonic relationship between the
update budget and preservation.

\paragraph{Relation to Theorem 2.}
Theorem~\ref{thm:finite_step_gate}
provides an analytical characterization
of finite-step identity preservation
under row-shared adaptive scaling.
The experiments in this section
evaluate the actual entrywise Adam
optimizer, for which the same
polynomial representation is not
guaranteed.

The results show that finite-step
optimization can yield higher
merging accuracy than more complete
minimization of the PSI surrogate.
In particular, $K=300$ achieves a
more favorable empirical
preservation--suppression balance
than $K=1200$ in all three settings.

These observations support
Empirical Support~\ref{emp:finite_step_adam}
and motivate GTA's finite-step
optimization design.
They do not, however, establish
the identity-preserving spectral
property of Theorem~\ref{thm:finite_step_gate}
for general entrywise Adam.

\newpage

\section{Algorithm}
\label{sec:algorithm}

\begin{algorithm}[htbp]
\caption{Matrix-Wise Gated Task Arithmetic (GTA)}
\label{alg:gta}
\algrenewcommand{\algorithmicrequire}{\textbf{Input:}}
\algrenewcommand{\algorithmicensure}{\textbf{Output:}}
\begin{algorithmic}[1]
\Require Base weights $\bm{W}_{\mathrm{base}}$, task-specific weights
$\{\bm{W}_t\}_{t\in\mathcal{T}}$, number of gate updates $K$,
gate learning rate $\zeta$
\Ensure Merged weights $\bm{W}_m$

\ForAll{$t\in\mathcal{T}$}
    \State $\bm{\tau}_t\gets\bm{W}_t-\bm{W}_{\mathrm{base}}$
    \State Compute the compact SVD
    $\bm{\tau}_t=\bm{U}_t\bm{\Sigma}_t\bm{V}_t^\top$
    \State $\widehat{\bm{H}}_t\gets\bm{V}_t\bm{\Sigma}_t$
    \State $\bm{G}_t^{(0)}\gets\bm{I}_{d_{\mathrm{in}}}$
\EndFor

\ForAll{$t\in\mathcal{T}$}
    \For{$k=0,\dots,K-1$}
        \State $\mathcal{L}_{\mathrm{PSI}}^{(t)}\gets
        \displaystyle
        \sum_{\substack{i\in\mathcal{T}\\i\neq t}}
        \left\|
            \bm{G}_t^{(k)}\widehat{\bm{H}}_i
        \right\|_F^2
        +
        \left\|
            \bm{G}_t^{(k)}\widehat{\bm{H}}_t
            -
            \widehat{\bm{H}}_t
        \right\|_F^2$
        
        \State Update $\bm{G}_t^{(k)}$ to $\bm{G}_t^{(k+1)}$
        using Adam with learning rate $\zeta$
        and zero weight decay to minimize
        $\mathcal{L}_{\mathrm{PSI}}^{(t)}$

        %\State Update $\bm{G}_t^{(k)}$ to $\bm{G}_t^{(k+1)}$ using Adam with learning rate $\zeta$ to minimize        $\mathcal{L}_{\mathrm{PSI}}^{(t)}$
    \EndFor
\EndFor

\State $\bm{\tau}_m^{(\mathrm{GTA})}
\gets
\displaystyle\sum_{t\in\mathcal{T}}
\bm{\tau}_t\bm{G}_t^{(K)}$
\State $\bm{W}_m
\gets
\bm{W}_{\mathrm{base}}+\bm{\tau}_m^{(\mathrm{GTA})}$
\State \Return $\bm{W}_m$
\end{algorithmic}
\end{algorithm}

Algorithm~\ref{alg:gta} summarizes GTA for a single weight matrix;
the same procedure is applied independently to each matrix being merged.
We first compute the task vectors and their surrogate input representations
$\widehat{\bm{H}}_t=\bm{V}_t\bm{\Sigma}_t$, and initialize each
PSI-Gate with the identity matrix.
Keeping the task vectors and surrogate input representations fixed,
we optimize each PSI-Gate for $K$ steps using entrywise Adam with
zero weight decay and the PSI surrogate loss in Eq.~\ref{equ:psi_loss}.
Finally, each learned PSI-Gate is absorbed into its corresponding
task vector by right multiplication, and the resulting gated task
vectors are summed and added to the base weights.
The entire procedure uses only model weights and requires no additional data.

\newpage

\section{Models \& Datasets}
\label{sec:models_and_datasets}
We first examine merging performance as the number
of vision tasks increases.
We then evaluate natural language classification
through label prediction and reasoning tasks
through answer generation.
Together, these settings cover diverse task types,
model architectures, and model sizes.

\begin{comment}
We first examine merging performance as the number of vision tasks increases
and then extend the evaluation to natural language classification and
reasoning tasks evaluated through answer generation.
Together, these settings cover diverse task types, model architectures, and
model sizes.
\end{comment}

\paragraph{Model Preparation}
For vision, we use task-specific checkpoints provided by
\emph{FusionBench}~\citep{tang2025fusionbench} without retraining:
ViT-B/32, ViT-B/16, and ViT-L/14~\citep{dosovitskiy2021an}.
For natural language classification and reasoning, we construct
LLaMA~\citep{grattafiori2024llama3herdmodels} and
Qwen2~\citep{yang2024qwen2technicalreport} checkpoints, respectively,
through full-parameter supervised fine-tuning (SFT) with AdamW,
without parameter-efficient methods such as LoRA.
Within each experimental setting, we merge only task-specific checkpoints
derived from the same base model.

\paragraph{Relation to Adam-Family Fine-Tuning}
Theorem~\ref{thm:input_activation} establishes an exact
input-activation representation under AdamW with zero weight decay
and row-shared adaptive scaling, including plain SGD as a special case.
Our LLaMA and Qwen2 checkpoints are fine-tuned using AdamW with
\texttt{weight\_decay=0.0}, eliminating the decoupled weight-decay term.
With zero-initialized moments, first-moment accumulation preserves
the required gradient structure, whereas general entrywise adaptive
scaling need not satisfy the row-shared condition.
Appendix~\ref{sec:proof_of_theorem1} characterizes the resulting
representation residual under general AdamW updates.

\paragraph{Vision Tasks: ViT}
We evaluate vision model merging with 8, 14, and 20 tasks using
task-specific ViT checkpoints provided by
\emph{FusionBench}~\citep{tang2025fusionbench}.
These checkpoints were fine-tuned using Adam, and we use them without
retraining.
The task sets are nested: each larger set contains all datasets in the
preceding set and adds new ones, allowing us to examine merging performance
as the number of tasks increases.
We use the same task sets for ViT-B/32, ViT-B/16, and ViT-L/14.
The datasets are listed below.

\begin{description}
    \item[8 Tasks:]
    SUN397~\citep{5539970},
    Stanford Cars~\citep{Krause_2013_ICCV_Workshops},
    RESISC45~\citep{7891544},
    EuroSAT~\citep{8519248},
    SVHN~\citep{netzer2011svhn},
    GTSRB~\citep{STALLKAMP2012323},
    MNIST~\citep{726791},
    DTD~\citep{Cimpoi_2014_CVPR}.

    \item[14 Tasks:]
    8 Tasks +
    Oxford Flowers102~\citep{4756141},
    PCAM~\citep{veeling2018rotationequivariantcnnsdigital},
    FER2013~\citep{goodfellow2013challengesrepresentationlearningreport},
    Oxford-IIIT Pet~\citep{6248092},
    STL10~\citep{pmlr-v15-coates11a},
    CIFAR100~\citep{Krizhevsky2009LearningML}.

    \item[20 Tasks:]
    14 Tasks +
    CIFAR10~\citep{Krizhevsky2009LearningML},
    Food101~\citep{bossard14},
    FashionMNIST~\citep{xiao2017fashionmnistnovelimagedataset},
    EMNIST Letters~\citep{cohen2017emnistextensionmnisthandwritten},
    KMNIST~\citep{Clanuwat2018DeepLF},
    Rendered SST2~\citep{menon2022visualclassificationdescriptionlarge}.
\end{description}

\paragraph{Language Evaluation Implementation}
We evaluate LLaMA and Qwen2 using custom evaluation
loops implemented with Transformers and PyTorch.
For LLaMA, we follow the label-prediction approach
of the LM Evaluation Harness~\citep{eval-harness},
without invoking the Harness itself.
Qwen2 is evaluated through answer generation.
Both settings use zero-shot prompting without
in-context demonstrations.

\begin{comment}We evaluate LLaMA and Qwen2 using custom evaluation loops implemented with
Transformers and PyTorch.
Our LLaMA evaluation follows the label-prediction approach of the
LM Evaluation Harness, but the Harness itself is not invoked.
For both language settings, we use zero-shot prompting without in-context
demonstrations.
\end{comment}

\paragraph{Natural Language Classification Tasks: LLaMA}
To examine merging performance across different model sizes, we use
LLaMA-3.2-1B, LLaMA-3.2-3B, and LLaMA-3.1-8B.
For each base model, we perform full-parameter SFT with AdamW separately on
the same 8 natural language classification tasks.
The datasets are MMLU~\citep{hendrycks2021measuring},
HellaSwag~\citep{zellers-etal-2019-hellaswag},
AG News~\citep{zhang2016characterlevelconvolutionalnetworkstext},
CommonsenseQA~\citep{talmor-etal-2019-commonsenseqa},
MNLI~\citep{williams-etal-2018-broad},
WinoGrande~\citep{sakaguchi2019winograndeadversarialwinogradschema},
MRPC~\citep{dolan-brockett-2005-automatically}, and
WiC~\citep{pilehvar-camacho-collados-2019-wic}.

%Following the evaluation approach of the\emph{LM Evaluation Harness}~\citep{eval-harness},
%we evaluate LLaMA using a custom evaluation loop implemented with Transformers and PyTorch.
Each evaluation prompt contains a task instruction, a question or sentence,
and answer choices.
We predict the answer by taking the argmax over the logits of the
single-token candidate labels at the answer position on the line following
\texttt{<answer>}.
The candidate labels are A--D for MMLU, HellaSwag, and AG News;
A--E for CommonsenseQA; A--C for MNLI; and A--B for WinoGrande, MRPC,
and WiC.
We use identical stored inputs and labels across all three LLaMA scales
and report the unweighted mean accuracy across the eight tasks.

\paragraph{Natural Language Reasoning Tasks: Qwen2}
To extend the evaluation to reasoning and explanation tasks, we use
five datasets:
GSM8K~\citep{cobbe2021trainingverifierssolvemath},
StrategyQA~\citep{geva-etal-2021-aristotle},
OpenBookQA~\citep{mihaylov-etal-2018-suit},
e-SNLI~\citep{camburu2018esnlinaturallanguageinference}, and
Explanations for CommonsenseQA
(ECQA)~\citep{aggarwal-etal-2021-explanations}.
We perform full-parameter SFT of Qwen2-7B with AdamW separately
on each dataset and merge the resulting five task-specific models.

We use zero-shot evaluation without in-context demonstrations.
Each evaluation prompt contains a task-specific instruction,
\texttt{Question: \{question\}}, an optional \texttt{Choices:}
section with one choice per line, and a final \texttt{Solution:}
prefix, with blank lines separating the sections.
For e-SNLI, the question includes both the premise and hypothesis.
Evaluation prompts contain no reference answers or explanations,
and we use neither system messages nor chat templates.
The task-specific instructions are reproduced verbatim below:

\begin{itemize}
    \item \textbf{GSM8K:}
    ``This is a GSM8K task. Read the question and solve it
    step by step. Give the final answer on the last line in
    the format: \texttt{"\#\#\#\# <answer>"}.''

    \item \textbf{StrategyQA:}
    ``This is a StrategyQA task. Read the question and reason
    step by step privately. Output ONLY in this exact format:
    \texttt{"\#\#\#\# true"} or
    \texttt{"\#\#\#\# false"}.''

    \item \textbf{OpenBookQA:}
    ``This is an OpenBookQA task. Read the question carefully
    and reason step by step. Select the correct answer from
    choices A, B, C, or D. Output format:
    \texttt{"\#\#\#\# A"} or
    \texttt{"\#\#\#\# B"} or
    \texttt{"\#\#\#\# C"} or
    \texttt{"\#\#\#\# D"}.''

    \item \textbf{e-SNLI:}
    ``This is an e-SNLI task. Read the two sentences in the
    question and explain the relationship of the (hypothesis)
    with respect to the (premise). Give the final answer on
    the last line in the format:
    \texttt{"\#\#\#\# entailment"} or
    \texttt{"\#\#\#\# neutral"} or
    \texttt{"\#\#\#\# contradiction"}.''

    \item \textbf{ECQA:}
    ``This is an Explainable CommonsenseQA task. Read the
    question carefully and reason step by step. Select the
    correct answer from choices A, B, C, D, or E.
    Output format:
    \texttt{"\#\#\#\# A"} or
    \texttt{"\#\#\#\# B"} or
    \texttt{"\#\#\#\# C"} or
    \texttt{"\#\#\#\# D"} or
    \texttt{"\#\#\#\# E"}.''
\end{itemize}

We use greedy decoding with \texttt{max\_new\_tokens=256}
and require final answers in the
\texttt{\#\#\#\# <answer>} format.
The expected answer is an integer for GSM8K; the other tasks
use the label sets specified above.
We extract the answer from the text following the last
\texttt{\#\#\#\#} marker.
If the marker is absent, we apply the same extraction rules
to the full generated text.
Exact match (EM) is computed by string comparison between
the extracted answer and the reference label, with extraction
failures counted as incorrect.
We report the unweighted mean EM across the five tasks.
This setting evaluates whether merging preserves fine-tuning
gains on reasoning and explanation tasks based on final-answer
correctness; the generated reasoning steps are not scored separately.

\newpage

\section{Merging Results}
\label{sec:results}

\begin{table}[ht]
    \centering
    \renewcommand{\arraystretch}{1.1}
    \resizebox{\textwidth}{!}{
    \begin{tabular}{l|cccccccc|c}
        \hline
        \rowcolor{blue!10}
        \textbf{Method} & \textbf{MMLU} & \textbf{HS} & \textbf{AGN} & \textbf{CQA} & \textbf{MNLI} & \textbf{WG} & \textbf{MRPC} & \textbf{WiC} & \textbf{Avg.} \\
        \hline \hline
        \rowcolor{cyan!5}
        \multicolumn{10}{l}{\textbf{Non-Merged}} \\
        \hline
        \textit{Base} & 27.65 & 25.03 & 31.32 & 21.29 & 35.45 & 49.42 & 66.49 & 50.00 & 38.33 \\
        \hline
        \textit{Fine-Tuned} & 49.28 & 84.45 & 95.03 & 71.74 & 88.58 & 70.48 & 86.72 & 71.79 & 77.26 \\
        \hline \hline
        \rowcolor{cyan!5}
        \multicolumn{10}{l}{\textbf{Merged}} \\
        \hline
        \multirow{2}{*}{TA}
        & 38.06 & 38.02 & 77.38 & 51.52 & 37.05 & 55.42 & 66.96 & 50.21 & 51.83 \\
        & \textcolor{gray}{(48.1\%)} & \textcolor{gray}{(21.9\%)} & \textcolor{gray}{(72.3\%)} & \textcolor{gray}{(59.9\%)} & \textcolor{gray}{(3.0\%)}  & \textcolor{gray}{(28.5\%)} & \textcolor{gray}{(2.3\%)}  & \textcolor{gray}{(1.0\%)}  & \textcolor{gray}{(34.7\%)} \\
        \hline
        \multirow{2}{*}{TIES}
        & 39.32 & 50.09 & 76.13 & 52.50 & 43.12 & 60.91 & 68.75 & 52.79 & 55.45 \\
        & \textcolor{gray}{(54.0\%)} & \textcolor{gray}{(42.2\%)} & \textcolor{gray}{(70.3\%)} & \textcolor{gray}{(61.9\%)} & \textcolor{gray}{(14.4\%)} & \textcolor{gray}{(54.5\%)} & \textcolor{gray}{(11.2\%)} & \textcolor{gray}{(12.8\%)} & \textcolor{gray}{(44.0\%)} \\
        \hline
        \multirow{2}{*}{TSV}
        & 43.53 & 70.17 & 87.34 & 66.34 & 48.27 & 65.21 & 70.43 & 53.86 & 63.14 \\
        & \textcolor{gray}{(73.4\%)} & \textcolor{gray}{(76.0\%)} & \textcolor{gray}{(87.9\%)} & \textcolor{gray}{(89.3\%)} & \textcolor{gray}{(24.1\%)} & \textcolor{gray}{(75.0\%)} & \textcolor{gray}{(19.5\%)} & \textcolor{gray}{(17.7\%)} & \textcolor{gray}{(63.7\%)} \\
        \hline
        Subspace & 44.06 & 67.47 & 87.21 & 65.36 & 46.81 & 63.33 & 69.74 & 53.21 & 62.15 \\
        Boosting & \textcolor{gray}{(75.9\%)} & \textcolor{gray}{(71.4\%)} & \textcolor{gray}{(87.7\%)} & \textcolor{gray}{(87.3\%)} & \textcolor{gray}{(21.4\%)} & \textcolor{gray}{(66.0\%)} & \textcolor{gray}{(16.0\%)} & \textcolor{gray}{(14.8\%)} & \textcolor{gray}{(61.2\%)} \\
        \hline
        \multirow{2}{*}{WUDI}
        & 42.88 & 74.38 & 88.32 & 66.50 & 53.88 & 65.51 & 75.59 & 59.36 & 65.80 \\
        & \textcolor{gray}{(70.4\%)} & \textcolor{gray}{(83.1\%)} & \textcolor{gray}{(89.5\%)} & \textcolor{gray}{(89.6\%)} & \textcolor{gray}{(34.7\%)} & \textcolor{gray}{(76.4\%)} & \textcolor{gray}{(45.0\%)} & \textcolor{gray}{(43.0\%)} & \textcolor{gray}{(70.6\%)} \\
        \hline
        \multirow{2}{*}{ACTMat}
        & 44.37    & 74.47    & 90.38    & 64.62    & 53.95    & 68.11    & 73.22    & 56.00    & 65.64    \\
        & \textcolor{gray}{(77.3\%)} & \textcolor{gray}{(83.2\%)} & \textcolor{gray}{(92.7\%)} & \textcolor{gray}{(85.9\%)} & \textcolor{gray}{(34.8\%)} & \textcolor{gray}{(88.8\%)} & \textcolor{gray}{(33.2\%)} & \textcolor{gray}{(27.5\%)} & \textcolor{gray}{(70.2\%)} \\
        \hline
        \rowcolor{gray!8}
        & \textbf{43.96} & \textbf{74.73} & \textbf{90.79} & \textbf{66.42} & \textbf{59.62} & \textbf{68.92} & \textbf{75.01} & \textbf{57.29} & \textbf{67.09} \\
        \rowcolor{gray!8}
        \multirow{-2}{*}{\textbf{GTA}}
        & \textcolor{gray}{\textbf{(75.4\%)}} & \textcolor{gray}{\textbf{(83.6\%)}} & \textcolor{gray}{\textbf{(93.3\%)}} & \textcolor{gray}{\textbf{(89.4\%)}} & \textcolor{gray}{\textbf{(45.5\%)}} & \textcolor{gray}{\textbf{(92.6\%)}} & \textcolor{gray}{\textbf{(42.1\%)}} & \textcolor{gray}{\textbf{(33.4\%)}} & \textcolor{gray}{\textbf{(73.9\%)}} \\
        \hline
    \end{tabular}
    }
    \caption{Model merging performance on eight natural language classification
    tasks using LLaMA-3.2-1B. Each task column reports accuracy (\%), while
    \textit{Avg.} reports the average accuracy over all eight tasks. Gray values
    in parentheses indicate the Task Recovery Rate (TRR, \%). For \textit{Avg.},
    TRR is computed using the average accuracies of the merged, base, and
    task-specific fine-tuned models. \textit{Base} and \textit{Fine-Tuned} are
    shown as non-merged references.}
    \label{tab:main_llama-1b}
\end{table}

\begin{table}[ht]
    \centering
    \renewcommand{\arraystretch}{1.1}
    \resizebox{\textwidth}{!}{
    \begin{tabular}{l|cccccccc|c}
        \hline
        \rowcolor{blue!10}
        \textbf{Method} & \textbf{MMLU} & \textbf{HS} & \textbf{AGN} & \textbf{CQA} & \textbf{MNLI} & \textbf{WG} & \textbf{MRPC} & \textbf{WiC} & \textbf{Avg.} \\
        \hline \hline
        \rowcolor{cyan!5}
        \multicolumn{10}{l}{\textbf{Non-Merged}} \\
        \hline
        \textit{Base} & 30.77 & 27.08 & 63.55 & 51.35 & 35.42 & 51.17 & 64.41 & 49.79 & 46.69 \\
        \hline
        \textit{Fine-Tuned} & 61.32 & 93.03 & 95.16 & 79.28 & 90.37 & 85.82 & 87.01 & 75.21 & 83.40 \\
        \hline \hline
        \rowcolor{cyan!5}
        \multicolumn{10}{l}{\textbf{Merged}} \\
        \hline
        \multirow{2}{*}{TA}
        & 53.08 & 63.90 & 85.61 & 68.47 & 47.92 & 59.87 & 66.84 & 51.21 & 62.11 \\
        & \textcolor{gray}{(73.0\%)} & \textcolor{gray}{(55.8\%)} & \textcolor{gray}{(69.8\%)}  & \textcolor{gray}{(61.3\%)}  & \textcolor{gray}{(22.7\%)} & \textcolor{gray}{(25.1\%)} & \textcolor{gray}{(10.8\%)}   & \textcolor{gray}{(5.6\%)}  & \textcolor{gray}{(42.0\%)}  \\
        \hline
        \multirow{2}{*}{TIES}
        & 51.87 & 70.70 & 85.43 & 71.33 & 40.54 & 73.80 & 67.88 & 47.93 & 63.69 \\
        & \textcolor{gray}{(69.1\%)} & \textcolor{gray}{(66.1\%)} & \textcolor{gray}{(69.2\%)}  & \textcolor{gray}{(71.6\%)}  & \textcolor{gray}{(9.3\%)}  & \textcolor{gray}{(65.3\%)} & \textcolor{gray}{(15.4\%)}   & \textcolor{gray}{(-7.3\%)} & \textcolor{gray}{(46.3\%)}  \\
        \hline
        \multirow{2}{*}{TSV}
        & 54.85 & 83.05 & 91.17 & 75.43 & 72.66 & 80.68 & 75.83 & 53.57 & 73.40 \\
        & \textcolor{gray}{(78.8\%)} & \textcolor{gray}{(84.9\%)} & \textcolor{gray}{(87.4\%)}  & \textcolor{gray}{(86.2\%)}  & \textcolor{gray}{(67.8\%)} & \textcolor{gray}{(85.2\%)} & \textcolor{gray}{(50.5\%)}   & \textcolor{gray}{(14.9\%)} & \textcolor{gray}{(72.8\%)}  \\
        \hline
        Subspace & 55.88 & 84.41 & 91.62 & 75.84 & 74.56 & 79.90 & 71.83 & 53.50 & 73.44 \\
        Boosting & \textcolor{gray}{(82.2\%)} & \textcolor{gray}{(86.9\%)} & \textcolor{gray}{(88.8\%)}  & \textcolor{gray}{(87.7\%)}  & \textcolor{gray}{(71.2\%)} & \textcolor{gray}{(82.9\%)} & \textcolor{gray}{(32.8\%)}   & \textcolor{gray}{(14.6\%)} & \textcolor{gray}{(72.9\%)}  \\
        \hline
        \multirow{2}{*}{WUDI}
        & 54.47 & 87.48 & 91.30 & 76.49 & 77.86 & 82.39 & 82.32 & 62.36 & 76.83 \\
        & \textcolor{gray}{(77.6\%)} & \textcolor{gray}{(91.6\%)} & \textcolor{gray}{(87.8\%)}  & \textcolor{gray}{(90.0\%)}  & \textcolor{gray}{(77.2\%)} & \textcolor{gray}{(90.1\%)} & \textcolor{gray}{(79.2\%)}   & \textcolor{gray}{(49.4\%)} & \textcolor{gray}{(82.1\%)}  \\
        \hline
        \multirow{2}{*}{ACTMat}
        & 56.30    & 88.53    & 92.58    & 76.00    & 81.54    & 82.08    & 82.61    & 65.07    & 78.09    \\
        & \textcolor{gray}{(83.6\%)} & \textcolor{gray}{(93.2\%)} & \textcolor{gray}{(91.8\%)} & \textcolor{gray}{(88.3\%)} & \textcolor{gray}{(83.9\%)} & \textcolor{gray}{(89.2\%)} & \textcolor{gray}{(80.5\%)} & \textcolor{gray}{(60.1\%)} & \textcolor{gray}{(85.5\%)} \\
        \hline
        \rowcolor{gray!8}
        & \textbf{56.24} & \textbf{89.13} & \textbf{93.04} & \textbf{77.48} & \textbf{79.40} & \textbf{84.36} & \textbf{82.96} & \textbf{61.93} & \textbf{78.07} \\
        \rowcolor{gray!8}
        \multirow{-2}{*}{\textbf{GTA}}
        & \textcolor{gray}{\textbf{(83.4\%)}} & \textcolor{gray}{\textbf{(94.1\%)}} & \textcolor{gray}{\textbf{(93.3\%)}}  & \textcolor{gray}{\textbf{(93.5\%)}}  & \textcolor{gray}{\textbf{(80.0\%)}} & \textcolor{gray}{\textbf{(95.8\%)}} & \textcolor{gray}{\textbf{(82.1\%)}}   & \textcolor{gray}{\textbf{(47.8\%)}} & \textcolor{gray}{\textbf{(85.5\%)}} \\
        \hline
    \end{tabular}
    }
    \caption{Model merging performance on eight natural language classification
tasks using LLaMA-3.2-3B. Each task column reports accuracy (\%), while
\textit{Avg.} reports the average accuracy over all eight tasks.
Gray values in parentheses indicate the Task Recovery Rate (TRR, \%).
For \textit{Avg.}, TRR is computed using the average accuracies of the
merged, base, and task-specific fine-tuned models.
\textit{Base} and \textit{Fine-Tuned} are shown as non-merged references.}
    \label{tab:main_llama-3b}
\end{table}

\begin{table}[ht]
    \centering
    \renewcommand{\arraystretch}{1.1}
    \resizebox{\textwidth}{!}{
    \begin{tabular}{l|cccccccc|c}
        \hline
        \rowcolor{blue!10}
        \textbf{Method} & \textbf{MMLU} & \textbf{HS} & \textbf{AGN} & \textbf{CQA} & \textbf{MNLI} & \textbf{WG} & \textbf{MRPC} & \textbf{WiC} & \textbf{Avg.} \\
        \hline \hline
        \rowcolor{cyan!5}
        \multicolumn{10}{l}{\textbf{Non-Merged}} \\
        \hline
        \textit{Base} & 57.13 & 49.03 & 64.16 & 63.47 & 38.13 & 49.61 & 66.49 & 50.07 & 54.76 \\
        \hline
        \textit{Fine-Tuned} & 69.02 & 96.05 & 95.53 & 82.31 & 92.08 & 88.62 & 88.70 & 75.64 & 85.99 \\
        \hline \hline
        \rowcolor{cyan!5}
        \multicolumn{10}{l}{\textbf{Merged}} \\
        \hline
        \multirow{2}{*}{TA}
        & 60.87 & 56.22 & 79.12 & 71.09 & 45.15 & 56.26 & 67.77 & 60.57 & 62.13 \\
        & \textcolor{gray}{(31.4\%)}   & \textcolor{gray}{(15.3\%)}  & \textcolor{gray}{(47.7\%)}  & \textcolor{gray}{(40.4\%)}   & \textcolor{gray}{(13.0\%)} & \textcolor{gray}{(17.1\%)}  & \textcolor{gray}{(5.7\%)}    & \textcolor{gray}{(41.1\%)} & \textcolor{gray}{(23.6\%)}  \\
        \hline
        \multirow{2}{*}{TIES}
        & 48.09 & 52.30 & 88.46 & 63.88 & 42.80 & 80.90 & 74.09 & 49.14 & 62.46 \\
        & \textcolor{gray}{(-76.0\%)}  & \textcolor{gray}{(6.9\%)}   & \textcolor{gray}{(77.5\%)}  & \textcolor{gray}{(2.2\%)}    & \textcolor{gray}{(8.7\%)}  & \textcolor{gray}{(80.2\%)}  & \textcolor{gray}{(34.2\%)}   & \textcolor{gray}{(-3.6\%)} & \textcolor{gray}{(24.6\%)}  \\
        \hline
        \multirow{2}{*}{TSV}
        & 59.78 & 88.90 & 93.55 & 79.20 & 81.70 & 86.64 & 81.68 & 51.00 & 77.81 \\
        & \textcolor{gray}{(22.3\%)}   & \textcolor{gray}{(84.8\%)}  & \textcolor{gray}{(93.7\%)}  & \textcolor{gray}{(83.5\%)}   & \textcolor{gray}{(80.8\%)} & \textcolor{gray}{(94.9\%)}  & \textcolor{gray}{(68.4\%)}   & \textcolor{gray}{(3.6\%)}  & \textcolor{gray}{(73.8\%)}  \\
        \hline
        Subspace & 59.89 & 90.54 & 94.18 & 79.36 & 80.19 & 87.08 & 80.17 & 51.79 & 77.90 \\
        Boosting & \textcolor{gray}{(23.2\%)}   & \textcolor{gray}{(88.3\%)}  & \textcolor{gray}{(95.7\%)}  & \textcolor{gray}{(84.3\%)}   & \textcolor{gray}{(78.0\%)} & \textcolor{gray}{(96.1\%)}  & \textcolor{gray}{(61.6\%)}   & \textcolor{gray}{(6.7\%)}  & \textcolor{gray}{(74.1\%)}  \\
        \hline
        \multirow{2}{*}{WUDI}
        & 56.33 & 91.45 & 93.66 & 79.85 & 75.00 & 87.42 & 85.45 & 62.36 & 78.94 \\
        & \textcolor{gray}{(-6.7\%)}   & \textcolor{gray}{(90.2\%)}  & \textcolor{gray}{(94.0\%)}  & \textcolor{gray}{(87.0\%)}   & \textcolor{gray}{(68.3\%)} & \textcolor{gray}{(96.9\%)}  & \textcolor{gray}{(85.4\%)}   & \textcolor{gray}{(48.0\%)} & \textcolor{gray}{(77.4\%)}  \\
        \hline
        \multirow{2}{*}{ACTMat}
        & 61.41 & 92.45 & 94.64 & 81.41 & 86.46 & 87.73 & 85.16 & 61.86 & 81.39 \\
        & \textcolor{gray}{(36.0\%)} & \textcolor{gray}{(92.4\%)} & \textcolor{gray}{(97.2\%)} & \textcolor{gray}{(95.2\%)} & \textcolor{gray}{(89.6\%)} & \textcolor{gray}{(97.7\%)} & \textcolor{gray}{(84.1\%)} & \textcolor{gray}{(46.1\%)} & \textcolor{gray}{(85.3\%)} \\
        \hline
        \rowcolor{gray!8}
        & \textbf{61.57} & \textbf{92.91} & \textbf{95.07} & \textbf{82.56} & \textbf{89.21} & \textbf{88.82} & \textbf{85.22} & \textbf{58.86} & \textbf{81.78} \\
        \rowcolor{gray!8}
        \multirow{-2}{*}{\textbf{GTA}}
        & \textcolor{gray}{\textbf{(37.4\%)}}   & \textcolor{gray}{\textbf{(93.3\%)}}  & \textcolor{gray}{\textbf{(98.5\%)}}  & \textcolor{gray}{\textbf{(101.3\%)}}  & \textcolor{gray}{\textbf{(94.7\%)}} & \textcolor{gray}{\textbf{(100.5\%)}} & \textcolor{gray}{\textbf{(84.3\%)}}   & \textcolor{gray}{\textbf{(34.4\%)}} & \textcolor{gray}{\textbf{(86.5\%)}} \\
        \hline
    \end{tabular}
    }
    \caption{Model merging performance on eight natural language classification
tasks using LLaMA-3.1-8B. Each task column reports accuracy (\%), while
\textit{Avg.} reports the average accuracy over all eight tasks.
Gray values in parentheses indicate the Task Recovery Rate (TRR, \%).
For \textit{Avg.}, TRR is computed using the average accuracies of the
merged, base, and task-specific fine-tuned models.
\textit{Base} and \textit{Fine-Tuned} are shown as non-merged references.}
    \label{tab:main_llama-8b}
\end{table}

Tables~\ref{tab:main_llama-1b}, \ref{tab:main_llama-8b}, and
\ref{tab:main_llama-3b} provide task-level results for all three
evaluated LLaMA model sizes.
Relative to ACTMat, GTA improves average accuracy by $1.45$ percentage
points on LLaMA-3.2-1B, performs comparably on LLaMA-3.2-3B
($78.07$ vs.\ $78.09$), and improves average accuracy by $0.39$
percentage points on LLaMA-3.1-8B.
The corresponding average TRRs are $73.9\%$, $85.5\%$, and $86.5\%$
for GTA, compared with $70.2\%$, $85.5\%$, and $85.3\%$ for ACTMat.

This comparison is informative because, under the same
task-vector Gram covariance estimates, the optimal
PSI-Gates yield the closed-form ACTMat merge,
independently of the gate optimizer.
Across the evaluated ViT, LLaMA, and Qwen2 models,
finite-step GTA is competitive with, and often
outperforms, this closed-form baseline.
These comparisons provide empirical support for
GTA's finite-step Adam optimization.

\begin{comment}
This comparison is informative because, under the assumptions of
Theorem~\ref{thm:finite_step_gate}, merging the optimal PSI-Gates
coincides with closed-form ACTMat when task-vector Gram matrices
are used as covariance estimates.
Across the evaluated ViT, LLaMA, and Qwen2 models, finite-step GTA
is consistently competitive with, and often outperforms, this
closed-form baseline.
These comparisons provide empirical support for GTA's finite-step
Adam optimization.
\end{comment}

\paragraph{Comparison with Isotropic Merging.}
Isotropic Merging~\citep{marczak2025no} adjusts task-vector
singular-value spectra to balance common and task-specific
information.
We evaluate its Iso-C and Iso-CTS variants using the same
checkpoints and evaluation settings as GTA.
For ViTs, we use the merging coefficients reported in
the original paper.
For LLMs, where coefficients for our settings are not
provided, we use $\alpha=1$ without additional tuning.
The common-space ratio of Iso-CTS is fixed at 0.8.
We report these comparisons in
Tables~\ref{tab:iso_clip}--\ref{tab:iso_qwen},
noting that the LLM results correspond to an
untuned hyperparameter setting.

\begin{comment}
\paragraph{Comparison with Isotropic Merging.}
Isotropic Merging~\citep{marczak2025no} adjusts task-vector singular-value
spectra to balance common and task-specific information.
We evaluate its Iso-C and Iso-CTS variants using the same checkpoints
and evaluation settings as GTA.
For ViTs, we use the merging coefficients reported in the original paper
without further tuning.
For LLMs, no coefficients are provided for our model settings,
so we fix $\alpha=1$ without further tuning.
The common-space ratio of Iso-CTS is set to 0.8 throughout.
Given the limited LLM performance under this untuned setting,
we report these comparisons separately in the appendix
rather than include them in the main results.
\end{comment}

\begin{table}[ht]
    \centering
    \renewcommand{\arraystretch}{1.1}
    \resizebox{\textwidth}{!}{
    \begin{tabular}{l|ccc|ccc|ccc}
        \hline
        \rowcolor{blue!10}
        & \multicolumn{3}{c|}{\textbf{ViT-B/32}}
        & \multicolumn{3}{c|}{\textbf{ViT-B/16}}
        & \multicolumn{3}{c}{\textbf{ViT-L/14}} \\
        \cline{2-10}
        \rowcolor{blue!10}
        \multirow{-2}{*}{\textbf{Method}}
        & \textbf{8 Tasks} & \textbf{14 Tasks} & \textbf{20 Tasks}
        & \textbf{8 Tasks} & \textbf{14 Tasks} & \textbf{20 Tasks}
        & \textbf{8 Tasks} & \textbf{14 Tasks} & \textbf{20 Tasks} \\
        \hline
        \textit{Base}
        & 48.08 & 56.94 & 55.65
        & 55.36 & 61.97 & 59.85
        & 64.93 & 69.10 & 65.61 \\
        \textit{Fine-Tuned}
        & 90.38 & 90.38 & 89.77
        & 92.38 & 91.33 & 91.62
        & 94.30 & 93.37 & 93.52 \\
        \hline
        TSV
        & 83.07 & 78.79 & 73.22
        & 87.10 & 82.13 & 78.31
        & 90.57 & 88.21 & 83.19 \\
        SB
        & 84.04 & 77.32 & 70.19
        & 89.03 & 81.75 & 73.55
        & 91.57 & 88.33 & 80.71 \\
        Iso-C
        & 82.51 & 78.05 & 71.16
        & 87.87 & 82.45 & 75.91
        & 92.14 & 89.63 & 83.45 \\
        Iso-CTS
        & 82.71 & 79.44 & 73.41
        & 88.32 & 84.49 & 78.50
        & 92.72 & 90.53 & 85.75 \\
        \hline
        \rowcolor{gray!8}
        \textbf{GTA}
        & \textbf{86.51} & \textbf{81.60} & \textbf{77.39}
        & \textbf{90.28} & \textbf{85.22} & \textbf{83.38}
        & \textbf{93.09} & \textbf{91.13} & \textbf{89.37} \\
        \hline
    \end{tabular}
    }
    \caption{Comparison with Isotropic Merging on vision tasks using
    the same FusionBench checkpoints and evaluation settings.
    Each column reports the average accuracy (\%) over the corresponding
    task set. SB denotes Subspace Boosting.
    \textit{Base} and \textit{Fine-Tuned} provide non-merged references.}
    \label{tab:iso_clip}
\end{table}

\newpage

\begin{table}[!ht]
    \centering
    \resizebox{\textwidth}{!}{
    \begin{tabular}{l|cccccccc|c}
        \hline
        \rowcolor{blue!10}
        \textbf{Method}
        & \textbf{MMLU} & \textbf{HS} & \textbf{AGN}
        & \textbf{CQA} & \textbf{MNLI} & \textbf{WG}
        & \textbf{MRPC} & \textbf{WiC} & \textbf{Avg.} \\
        \hline
        \textit{Base}
        & 27.65 & 25.03 & 31.32 & 21.29 & 35.45
        & 49.42 & 66.49 & 50.00 & 38.33 \\
        \textit{Fine-Tuned}
        & 49.28 & 84.45 & 95.03 & 71.74 & 88.58
        & 70.48 & 86.72 & 71.79 & 77.26 \\
        \hline
        TSV
        & 43.53 & 70.17 & 87.34 & 66.34 & 48.27
        & 65.21 & 70.43 & 53.86 & 63.14 \\
        SB
        & 44.06 & 67.47 & 87.21 & 65.36 & 46.81
        & 63.33 & 69.74 & 53.21 & 62.15 \\
        Iso-C
        & 35.93 & 30.57 & 73.29 & 46.68 & 35.42
        & 49.96 & 66.61 & 47.93 & 48.30 \\
        Iso-CTS
        & 36.01 & 28.64 & 75.39 & 45.78 & 35.45
        & 49.64 & 63.42 & 50.07 & 48.05 \\
        \hline
        \rowcolor{gray!8}
        \textbf{GTA}
        & \textbf{43.96} & \textbf{74.73} & \textbf{90.79}
        & \textbf{66.42} & \textbf{59.62} & \textbf{68.92}
        & \textbf{75.01} & \textbf{57.29} & \textbf{67.09} \\
        \hline
    \end{tabular}
    }
    \caption{Comparison with Isotropic Merging on eight classification
    tasks using LLaMA-3.2-1B. Each task column reports accuracy (\%),
    and Avg.\ reports the average across tasks.}
    \label{tab:iso_llama1b}
\end{table}

\begin{table}[!ht]
    \centering
    \resizebox{\textwidth}{!}{
    \begin{tabular}{l|cccccccc|c}
        \hline
        \rowcolor{blue!10}
        \textbf{Method}
        & \textbf{MMLU} & \textbf{HS} & \textbf{AGN}
        & \textbf{CQA} & \textbf{MNLI} & \textbf{WG}
        & \textbf{MRPC} & \textbf{WiC} & \textbf{Avg.} \\
        \hline
        \textit{Base}
        & 30.77 & 27.08 & 63.55 & 51.35 & 35.42
        & 51.17 & 64.41 & 49.79 & 46.69 \\
        \textit{Fine-Tuned}
        & 61.32 & 93.03 & 95.16 & 79.28 & 90.37
        & 85.82 & 87.01 & 75.21 & 83.40 \\
        \hline
        TSV
        & 54.85 & 83.05 & 91.17 & 75.43 & 72.66
        & 80.68 & 75.83 & 53.57 & 73.40 \\
        SB
        & 55.88 & 84.41 & 91.62 & 75.84 & 74.56
        & 79.90 & 71.83 & 53.50 & 73.44 \\
        Iso-C
        & 51.41 & 60.96 & 82.51 & 63.39 & 43.96
        & 50.97 & 66.72 & 50.00 & 58.74 \\
        Iso-CTS
        & 50.71 & 61.18 & 82.80 & 61.43 & 44.22
        & 49.96 & 66.55 & 49.86 & 58.34 \\
        \hline
        \rowcolor{gray!8}
        \textbf{GTA}
        & \textbf{56.24} & \textbf{89.13} & \textbf{93.04}
        & \textbf{77.48} & \textbf{79.40} & \textbf{84.36}
        & \textbf{82.96} & \textbf{61.93} & \textbf{78.07} \\
        \hline
    \end{tabular}
    }
    \caption{Comparison with Isotropic Merging on eight classification
    tasks using LLaMA-3.2-3B. Each task column reports accuracy (\%),
    and Avg.\ reports the average across tasks.}
    \label{tab:iso_llama3b}
\end{table}

\begin{table}[h!t]
    \centering
    \resizebox{\textwidth}{!}{
    \begin{tabular}{l|cccccccc|c}
        \hline
        \rowcolor{blue!10}
        \textbf{Method}
        & \textbf{MMLU} & \textbf{HS} & \textbf{AGN}
        & \textbf{CQA} & \textbf{MNLI} & \textbf{WG}
        & \textbf{MRPC} & \textbf{WiC} & \textbf{Avg.} \\
        \hline
        \textit{Base}
        & 57.13 & 49.03 & 64.16 & 63.47 & 38.13
        & 49.61 & 66.49 & 50.07 & 54.76 \\
        \textit{Fine-Tuned}
        & 69.02 & 96.05 & 95.53 & 82.31 & 92.08
        & 88.62 & 88.70 & 75.64 & 85.99 \\
        \hline
        TSV
        & 59.78 & 88.90 & 93.55 & 79.20 & 81.70
        & 86.64 & 81.68 & 51.00 & 77.81 \\
        SB
        & 59.89 & 90.54 & 94.18 & 79.36 & 80.19
        & 87.08 & 80.17 & 51.79 & 77.90 \\
        Iso-C
        & 61.27 & 75.25 & 89.39 & 73.96 & 55.42
        & 63.55 & 60.46 & 52.21 & 66.44 \\
        Iso-CTS
        & 61.74 & 78.00 & 89.84 & 74.61 & 59.47
        & 61.79 & 36.64 & 51.21 & 64.16 \\
        \hline
        \rowcolor{gray!8}
        \textbf{GTA}
        & \textbf{61.57} & \textbf{92.91} & \textbf{95.07}
        & \textbf{82.56} & \textbf{89.21} & \textbf{88.82}
        & \textbf{85.22} & \textbf{58.86} & \textbf{81.78} \\
        \hline
    \end{tabular}
    }
    \caption{Comparison with Isotropic Merging on eight classification
    tasks using LLaMA-3.1-8B. Each task column reports accuracy (\%),
    and Avg.\ reports the average across tasks.}
    \label{tab:iso_llama8b}
\end{table}

\begin{table}[h!t]
    \centering
    \begin{tabular}{l|ccccc|c}
        \hline
        \rowcolor{blue!10}
        \textbf{Method}
        & \textbf{GSM8K} & \textbf{SQA} & \textbf{OBQA}
        & \textbf{E-SNLI} & \textbf{ECQA} & \textbf{Avg.} \\
        \hline
        \textit{Base}
        & 18.20 & 62.30 & 78.60 & 71.97 & 67.59 & 59.73 \\
        \textit{Fine-Tuned}
        & 76.04 & 74.24 & 88.60 & 90.60 & 79.54 & 81.80 \\
        \hline
        TSV
        & 74.83 & 72.78 & 83.40
        & 90.78 & 78.90 & 80.14 \\
        SB
        & 74.45 & 75.25 & 83.60 & 90.39 & 78.53 & 80.45 \\
        Iso-C
        & 70.36 & 71.91 & 81.20 & 89.47 & 76.16 & 77.82 \\
        Iso-CTS
        & 70.20 & 70.60 & 82.40 & 89.03 & 75.84 & 77.61 \\
        \hline
        \rowcolor{gray!8}
        \textbf{GTA}
        & \textbf{75.21} & \textbf{75.55} & \textbf{86.00}
        & \textbf{90.54} & \textbf{78.76} & \textbf{81.21} \\
        \hline
    \end{tabular}
    \caption{Comparison with Isotropic Merging on five reasoning
    tasks using Qwen2-7B. Each task column reports exact match (EM, \%)
    for the extracted final answers, and Avg.\ reports the average EM
    across tasks.}
    \label{tab:iso_qwen}
\end{table}

\newpage

\section{Interference Analysis Results}
\label{sec:interference_results}

\begin{figure}[ht]
    \centering
    \includegraphics[width=1.0\linewidth]{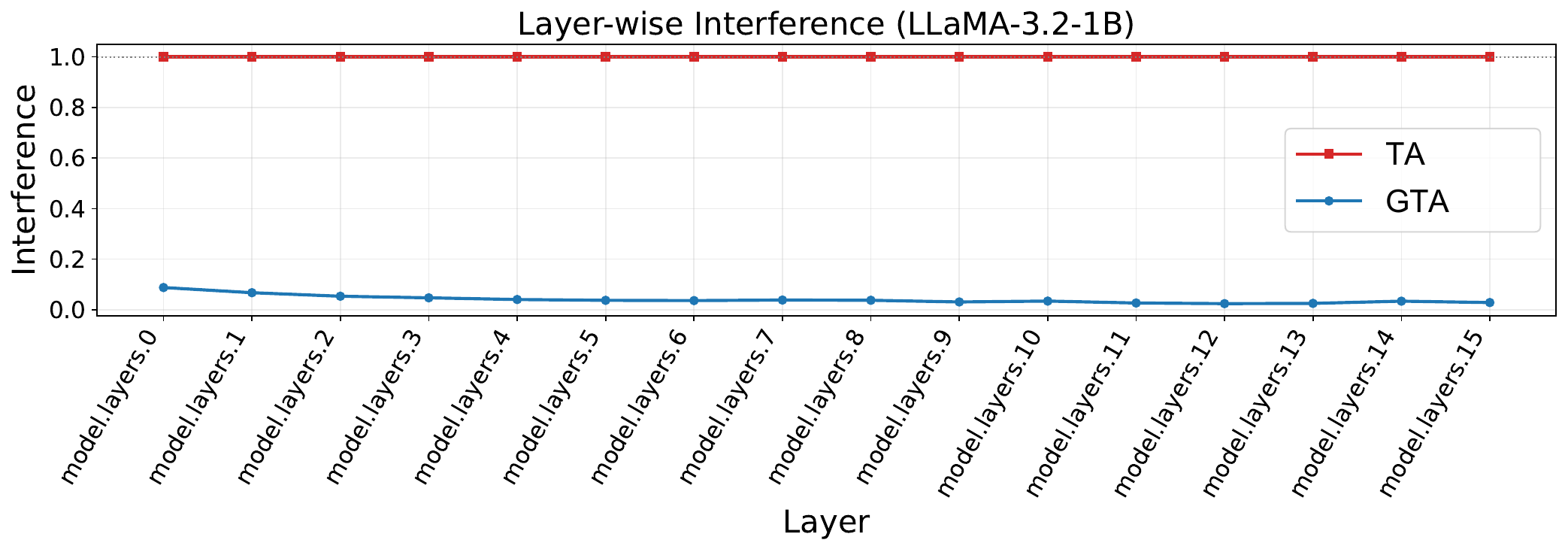}
    \par\vspace{5mm}
    \includegraphics[width=1.0\linewidth]{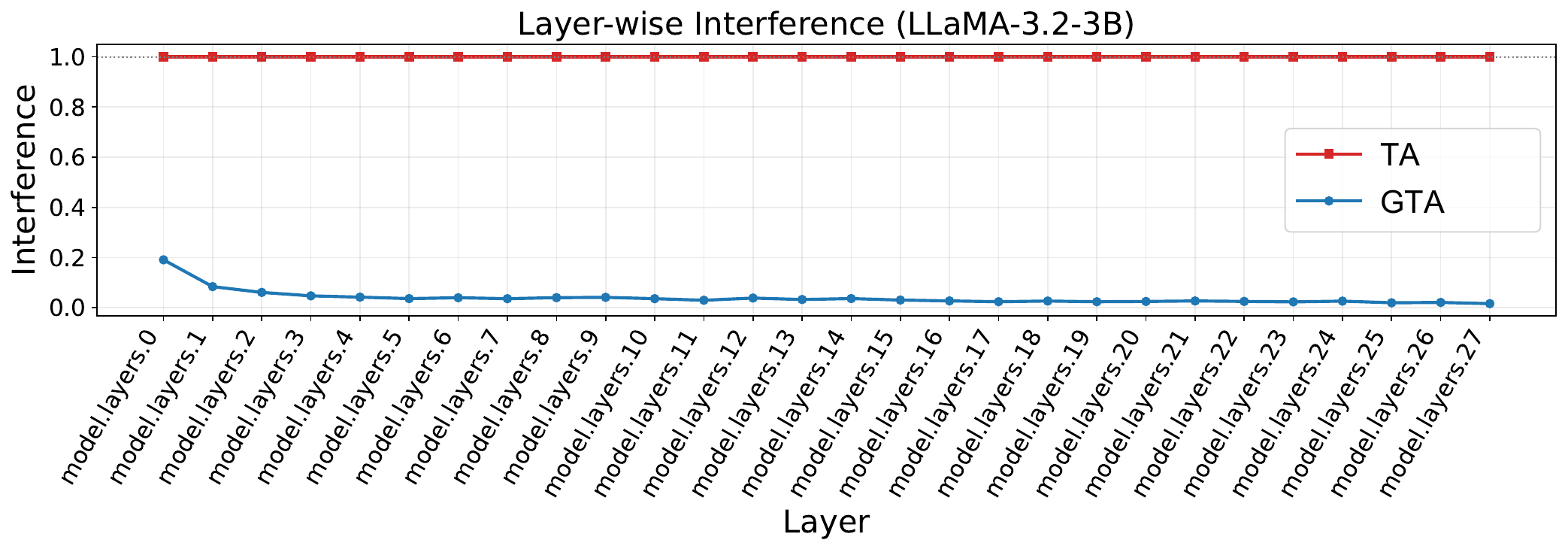}
    \par\vspace{5mm}
    \includegraphics[width=1.0\linewidth]{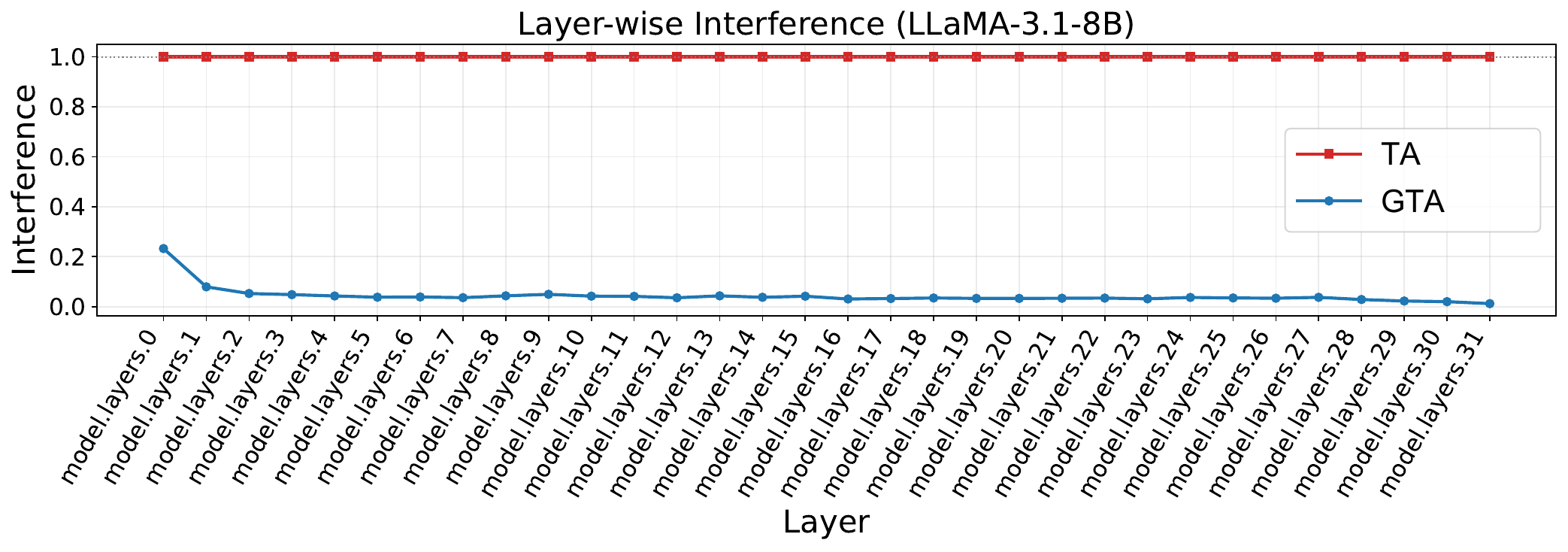}
    \setlength{\abovecaptionskip}{0pt}
    \caption{Layer-level task interference on real input activations for
    LLaMA-3.2-1B (top), LLaMA-3.2-3B (middle), and LLaMA-3.1-8B (bottom)
    when merging eight natural language classification tasks.
    Measurements use 100 samples per task with a fixed random seed of 42.
    TA and GTA are evaluated using the same fixed input activations,
    with unscaled Task Arithmetic ($\alpha=1$) as the reference.
    ``TA'' corresponds to
    $\mathcal{I}^{(\mathrm{TA})}/\mathcal{I}^{(\mathrm{TA})}=1$,
    while ``GTA'' corresponds to
    $\mathcal{I}^{(\mathrm{GTA})}/\mathcal{I}^{(\mathrm{TA})}$.
    Values are averaged within each layer for visualization.
    Ratios below 1 indicate reduced interference after gating.}
    \label{fig:interference_llama_sizes}
\end{figure}

\newpage

\begin{figure}[ht]
    \centering
    \includegraphics[width=1.0\linewidth]{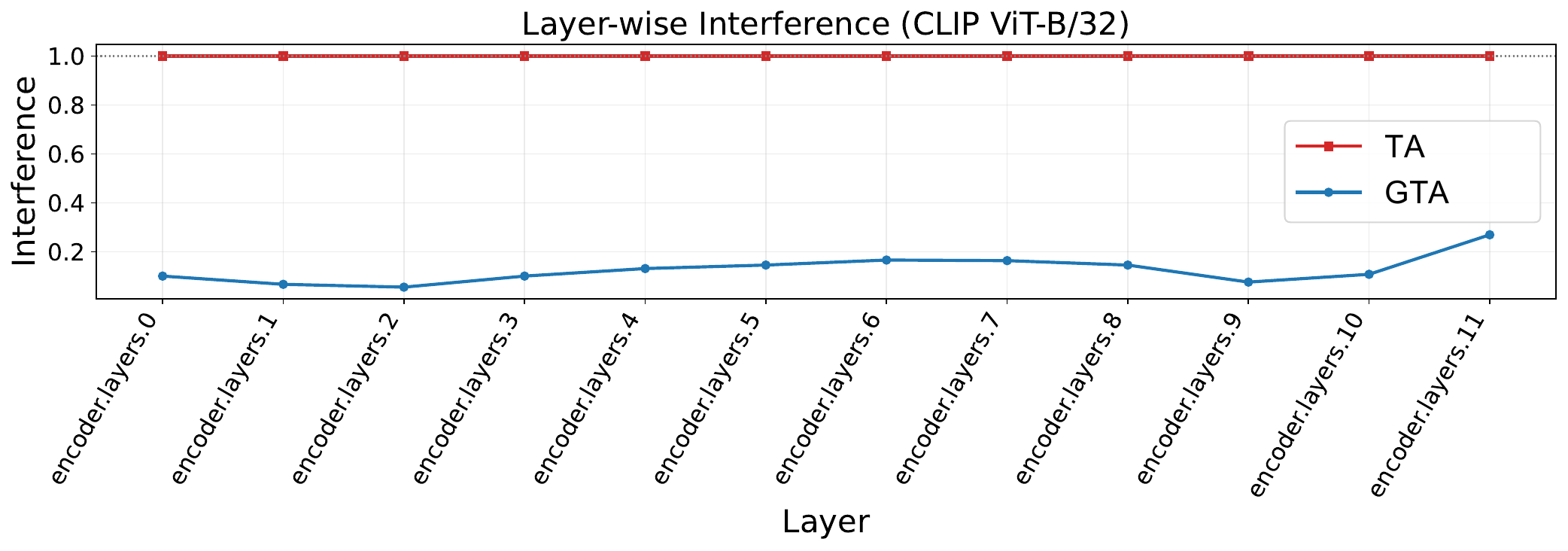}
    \setlength{\abovecaptionskip}{0pt}
    \caption{Layer-level task interference on real input activations for
    CLIP ViT-B/32 when merging eight vision classification tasks.
    CLIP ViT-B/32 serves as a representative setting for the vision
    model merging experiments.
    Measurements use 100 samples per task with a fixed random seed of 42.
    TA and GTA are evaluated using the same fixed input activations,
    with unscaled Task Arithmetic ($\alpha=1$) as the reference.
    ``TA'' corresponds to
    $\mathcal{I}^{(\mathrm{TA})}/\mathcal{I}^{(\mathrm{TA})}=1$,
    while ``GTA'' corresponds to
    $\mathcal{I}^{(\mathrm{GTA})}/\mathcal{I}^{(\mathrm{TA})}$.
    Values are averaged within each layer for visualization.
    Ratios below 1 indicate reduced interference after gating.}
    \label{fig:interference_clip}
\end{figure}

\paragraph{Layer-level interference reduction.}
Figures~\ref{fig:interference_llama_sizes}
and~\ref{fig:interference_clip} compare task interference before
and after gating for LLaMA-3.2-1B, LLaMA-3.2-3B,
LLaMA-3.1-8B, and CLIP ViT-B/32.
For each task $t$, both methods are evaluated using the same fixed
real input activation matrix $\bm{H}_t$.
We normalize the unscaled TA interference to $1$ and report
$\mathcal{I}^{(\mathrm{GTA})}/\mathcal{I}^{(\mathrm{TA})}$.
GTA consistently reduces interference across the evaluated models.
The gates are learned solely from task-vector-derived surrogate
representations
$\widehat{\bm{H}}_t=\bm{V}_t\bm{\Sigma}_t$;
real activations are used only for post-hoc analysis.

\paragraph{Comparison with Scaled TA and ACTMat.}
The figures isolate the effect of gating at $\alpha=1$.
To assess its benefit relative to global scaling, we additionally
compare Unscaled TA ($\alpha=1$), Scaled TA ($\alpha=1/n$),
GTA, and ACTMat, where $n$ is the number of merged tasks.
GTA and ACTMat both use $\alpha=1$.
All four methods are evaluated on the same 100 samples per task
with seed 42.
ViT-B/32 and the three LLaMA models merge eight tasks,
while Qwen2-7B merges five reasoning tasks.

For the tabulated comparison, we measure output errors at fixed
FT-model inputs.
Within each Transformer block, errors are averaged across target
matrices and normalized by the corresponding Unscaled TA error.
We then average the normalized values equally across evaluated
blocks, obtaining $\overline{\mathcal{I}}$.

\begin{table}[ht]
    \centering
    \small
    \setlength{\tabcolsep}{4pt}
    \resizebox{\linewidth}{!}{%
    \begin{tabular}{l|ccccc}
        \hline
        \rowcolor{gray!25}
        \textbf{Method}
        & \textbf{ViT-B/32}
        & \textbf{LLaMA-3.2-1B}
        & \textbf{LLaMA-3.2-3B}
        & \textbf{LLaMA-3.1-8B}
        & \textbf{Qwen2-7B} \\
        \hline
        Unscaled TA
        & 1.0000 & 1.0000 & 1.0000 & 1.0000 & 1.0000 \\
        Scaled TA
        & 0.1627 & 0.0497 & 0.0482 & 0.0593 & 0.1608 \\
        GTA
        & 0.1273 & 0.0407 & 0.0394 & 0.0435 & 0.1749 \\
        ACTMat
        & 0.2606 & 0.0339 & 0.0304
        & 0.0357 & 0.1413 \\
        \hline
    \end{tabular}%
    }
    \caption{Block-averaged normalized output error
    $\overline{\mathcal{I}}$ at fixed FT-model inputs.
    Unscaled TA is normalized to $1$.
    Lower values indicate closer agreement with FT outputs
    on these fixed inputs.}
    \label{tab:interference_scaled_ta}
\end{table}

\paragraph{Results and scope.}
The primary goal of this analysis is to examine whether
GTA can reduce task interference through learned gates
without relying on additional global scaling.
Table~\ref{tab:interference_scaled_ta} shows that GTA
substantially reduces output error relative to Unscaled TA
while maintaining the same merging coefficient $\alpha=1$.

Scaled TA also achieves substantially lower error than
Unscaled TA by averaging task vectors with $\alpha=1/n$.
However, global scaling uniformly reduces task-vector
contributions and can lower the measured output error
without selectively suppressing cross-task interference.
We therefore compare GTA directly with Scaled TA to
examine whether task-specific gating provides further
reductions in output error.

\begin{comment}
Scaled TA also achieves substantially lower error than
Unscaled TA by averaging task vectors with $\alpha=1/n$.
However, this averaging reduces the overall update magnitude,
which can itself lower the measured output error without
explicitly suppressing task-specific interference.
Therefore, the low error of Scaled TA partly reflects
the effect of global scaling rather than selective
interference reduction.
\end{comment}

Compared with Scaled TA, GTA reduces normalized
output error by 21.8\% on ViT-B/32 and by
18.1\%, 18.3\%, and 26.6\% on LLaMA-3.2-1B,
LLaMA-3.2-3B, and LLaMA-3.1-8B, respectively.
On Qwen2-7B, Scaled TA achieves lower error
than GTA (0.1608 vs.\ 0.1749).
Among the four methods, GTA achieves the
lowest error on ViT-B/32, whereas ACTMat
achieves the lowest error on all four
language models.

\begin{comment}
Compared with Scaled TA, GTA achieves lower error on
ViT-B/32 and all three LLaMA models, whereas Scaled TA
achieves lower error on Qwen2-7B.
Among the four methods, GTA has the lowest error on ViT-B/32,
while ACTMat has the lowest error on all four language models.
These results demonstrate that GTA can reduce interference
through task-specific gating even without global scaling,
and provide additional reductions beyond Scaled TA in
four of the five evaluated settings.
\end{comment}

Importantly, this diagnostic measures agreement with
FT outputs at fixed layer inputs.
Lower output error does not necessarily imply higher
downstream accuracy or exact match.
The complementary analysis in Appendix~\ref{sec:gated_results} examines
preservation of the task-specific capabilities of
individual task vectors.

\section{Preservation of Individual Task-Vector Performance}
\label{sec:gated_results}

\begin{table}[ht]
    \centering
    \renewcommand{\arraystretch}{1.1}
    \resizebox{\textwidth}{!}{
    \begin{tabular}{l|cccccccc|c}
        \hline
        \rowcolor{green!10}
        \textbf{Method} & \textbf{SUN397} & \textbf{Cars} & \textbf{RESISC45} & \textbf{EuroSAT} & \textbf{SVHN} & \textbf{GTSRB} & \textbf{MNIST} & \textbf{DTD} & \textbf{Avg.}\\
        \hline \hline
        \rowcolor{lime!10}
        \multicolumn{10}{l}{\textbf{Original}} \\
        \hline
        $\bm{W}_{\mathrm{base}}$ & 63.18     & 59.58    & 60.27    & 45.00    & 31.63    & 32.53    & 48.26    & 44.20    & 48.08    \\
        \hline
        $\bm{\tau}_t$ & 74.86     & 78.52    & 95.14    & 99.07    & 97.27    & 98.91    & 99.58    & 79.68    & 90.38    \\
        \hline \hline
        \rowcolor{lime!10}
        \multicolumn{10}{l}{\textbf{Gated}} \\
        \hline
        \multirow{3}{*}{$\bm{\tau}_t\bm{G}_t$}
        & 75.31     & 76.98    & 94.00    & 98.15    & 95.35    & 97.64    & 99.42    & 76.49    & 89.17    \\
        & \textcolor{gray}{(103.8\%)} & \textcolor{gray}{(91.9\%)} & \textcolor{gray}{(96.7\%)} & \textcolor{gray}{(98.3\%)} & \textcolor{gray}{(97.1\%)} & \textcolor{gray}{(98.1\%)} & \textcolor{gray}{(99.7\%)} & \textcolor{gray}{(91.0\%)} & \textcolor{gray}{(97.1\%)} \\
        & \textcolor{cyan}{+0.45}     & \textcolor{red}{-1.54}    & \textcolor{red}{-1.14}    & \textcolor{red}{-0.93}    & \textcolor{red}{-1.92}    & \textcolor{red}{-1.27}    & \textcolor{red}{-0.16}    & \textcolor{red}{-3.19}    & \textcolor{red}{-1.21}  \\
        \hline
    \end{tabular}
    }
    \caption{Individual task-vector performance before and after applying the
learned PSI-Gates on CLIP ViT-B/32, using the eight-task setting as a
representative case for the vision merging experiments.
For each task $t$, $\bm{\tau}_t$ denotes the original task vector, while
$\bm{\tau}_t\bm{G}_t^{(K)}$ denotes its gated counterpart.
Each entry reports accuracy (\%) on task $t$ when the corresponding task
vector is applied individually to the base model.
Gray values in parentheses indicate the Task Recovery Rate (TRR, \%),
computed using $\bm{W}_{\mathrm{base}}$,
$\bm{W}_{\mathrm{base}}+\bm{\tau}_t$, and
$\bm{W}_{\mathrm{base}}+\bm{\tau}_t\bm{G}_t^{(K)}$, with the original task
vector serving as the task-specific reference.
The bottom row reports the accuracy difference
$\operatorname{ACC}_t(\bm{W}_{\mathrm{base}}+\bm{\tau}_t\bm{G}_t^{(K)})
-\operatorname{ACC}_t(\bm{W}_{\mathrm{base}}+\bm{\tau}_t)$.}
    \label{tab:gated_clip}
\end{table}

\begin{table}[ht]
    \centering
    \renewcommand{\arraystretch}{1.1}
    \resizebox{\textwidth}{!}{
    \begin{tabular}{l|cccccccc|c}
        \hline
        \rowcolor{green!10}
        \textbf{Method} & \textbf{MMLU} & \textbf{HS} & \textbf{AGN} & \textbf{CQA} & \textbf{MNLI} & \textbf{WG} & \textbf{MRPC} & \textbf{WiC} & \textbf{Avg.}\\
        \hline \hline
        \rowcolor{lime!10}
        \multicolumn{10}{l}{\textbf{Original}} \\
        \hline
        $\bm{W}_{\mathrm{base}}$ & 27.65    & 25.03    & 31.32     & 21.29    & 35.45    & 49.42     & 66.49    & 50.00    & 38.33    \\
        \hline
        $\bm{\tau}_t$ & 49.28    & 84.45    & 95.03     & 71.74    & 88.58    & 70.48     & 86.72    & 71.79    & 77.26    \\
        \hline \hline
        \rowcolor{lime!10}
        \multicolumn{10}{l}{\textbf{Gated}} \\
        \hline
        \multirow{3}{*}{$\bm{\tau}_t\bm{G}_t$}
        & 46.55    & 80.98    & 95.22     & 67.49    & 84.36    & 70.68     & 82.43    & 67.93    & 74.46    \\
        & \textcolor{gray}{(87.4\%)} & \textcolor{gray}{(94.2\%)} & \textcolor{gray}{(100.3\%)} & \textcolor{gray}{(91.6\%)} & \textcolor{gray}{(92.1\%)} & \textcolor{gray}{(100.9\%)} & \textcolor{gray}{(78.8\%)} & \textcolor{gray}{(82.3\%)} & \textcolor{gray}{(92.8\%)} \\
        & \textcolor{red}{-2.73}    & \textcolor{red}{-3.47}    & \textcolor{cyan}{+0.20}     & \textcolor{red}{-4.26}    & \textcolor{red}{-4.22}    & \textcolor{cyan}{+0.20}     & \textcolor{red}{-4.29}    & \textcolor{red}{-3.86}    & \textcolor{red}{-2.80}  \\
        \hline
    \end{tabular}
    }
    \caption{Individual task-vector performance before and after applying the
learned PSI-Gates on LLaMA-3.2-1B.
For each task $t$, $\bm{\tau}_t$ denotes the original task vector, while
$\bm{\tau}_t\bm{G}_t^{(K)}$ denotes its gated counterpart.
Each entry reports accuracy (\%) on task $t$ when the corresponding task
vector is applied individually to the base model.
Gray values in parentheses indicate the Task Recovery Rate (TRR, \%),
computed using $\bm{W}_{\mathrm{base}}$,
$\bm{W}_{\mathrm{base}}+\bm{\tau}_t$, and
$\bm{W}_{\mathrm{base}}+\bm{\tau}_t\bm{G}_t^{(K)}$, with the original task
vector serving as the task-specific reference.
The bottom row reports the accuracy difference
$\operatorname{ACC}_t(\bm{W}_{\mathrm{base}}+\bm{\tau}_t\bm{G}_t^{(K)})
-\operatorname{ACC}_t(\bm{W}_{\mathrm{base}}+\bm{\tau}_t)$.}
    \label{tab:gated_llama-3.2-1b}
\end{table}

\begin{table}[ht]
    \centering
    \renewcommand{\arraystretch}{1.1}
    \resizebox{\textwidth}{!}{
    \begin{tabular}{l|cccccccc|c}
        \hline
        \rowcolor{green!10}
        \textbf{Method} & \textbf{MMLU} & \textbf{HS} & \textbf{AGN} & \textbf{CQA} & \textbf{MNLI} & \textbf{WG} & \textbf{MRPC} & \textbf{WiC} & \textbf{Avg.}\\
        \hline \hline
        \rowcolor{lime!10}
        \multicolumn{10}{l}{\textbf{Original}} \\
        \hline
        $\bm{W}_{\mathrm{base}}$ & 30.77    & 27.08    & 63.55     & 51.35    & 35.42    & 51.17    & 64.41    & 49.79     & 46.69    \\
        \hline
        $\bm{\tau}_t$ & 61.32    & 93.03    & 95.16     & 79.28    & 90.37    & 85.82    & 87.01    & 75.21     & 83.40    \\
        \hline \hline
        \rowcolor{lime!10}
        \multicolumn{10}{l}{\textbf{Gated}} \\
        \hline
        \multirow{3}{*}{$\bm{\tau}_t\bm{G}_t$}
        & 59.63    & 92.10    & 95.18     & 77.31    & 87.23    & 84.18    & 86.49    & 75.29     & 82.18    \\
        & \textcolor{gray}{(94.5\%)} & \textcolor{gray}{(98.6\%)} & \textcolor{gray}{(100.1\%)} & \textcolor{gray}{(93.0\%)} & \textcolor{gray}{(94.3\%)} & \textcolor{gray}{(95.3\%)} & \textcolor{gray}{(97.7\%)} & \textcolor{gray}{(100.3\%)} & \textcolor{gray}{(96.7\%)} \\
        & \textcolor{red}{-1.69}    & \textcolor{red}{-0.93}    & \textcolor{cyan}{+0.03}     & \textcolor{red}{-1.97}    & \textcolor{red}{-3.14}    & \textcolor{red}{-1.64}    & \textcolor{red}{-0.52}    & \textcolor{cyan}{+0.07}     & \textcolor{red}{-1.22}  \\
        \hline
    \end{tabular}
    }
    \caption{Individual task-vector performance before and after applying the
learned PSI-Gates on LLaMA-3.2-3B.
For each task $t$, $\bm{\tau}_t$ denotes the original task vector, while
$\bm{\tau}_t\bm{G}_t^{(K)}$ denotes its gated counterpart.
Each entry reports accuracy (\%) on task $t$ when the corresponding task
vector is applied individually to the base model.
Gray values in parentheses indicate the Task Recovery Rate (TRR, \%),
computed using $\bm{W}_{\mathrm{base}}$,
$\bm{W}_{\mathrm{base}}+\bm{\tau}_t$, and
$\bm{W}_{\mathrm{base}}+\bm{\tau}_t\bm{G}_t^{(K)}$, with the original task
vector serving as the task-specific reference.
The bottom row reports the accuracy difference
$\operatorname{ACC}_t(\bm{W}_{\mathrm{base}}+\bm{\tau}_t\bm{G}_t^{(K)})
-\operatorname{ACC}_t(\bm{W}_{\mathrm{base}}+\bm{\tau}_t)$.}
    \label{tab:gated_llama-3.2-3b}
\end{table}

\newpage

\begin{table}[ht]
    \centering
    \renewcommand{\arraystretch}{1.1}
    \resizebox{\textwidth}{!}{
    \begin{tabular}{l|cccccccc|c}
        \hline
        \rowcolor{green!10}
        \textbf{Method} & \textbf{MMLU} & \textbf{HS} & \textbf{AGN} & \textbf{CQA} & \textbf{MNLI} & \textbf{WG} & \textbf{MRPC} & \textbf{WiC} & \textbf{Avg.}\\
        \hline \hline
        \rowcolor{lime!10}
        \multicolumn{10}{l}{\textbf{Original}} \\
        \hline
        $\bm{W}_{\mathrm{base}}$ & 57.13 & 49.03 & 64.16 & 63.47 & 38.13 & 49.61 & 66.49 & 50.07 & 54.76 \\
        \hline
        $\bm{\tau}_t$ & 69.02 & 96.05 & 95.53 & 82.31 & 92.08 & 88.62 & 88.70 & 75.64 & 85.99 \\
        \hline \hline
        \rowcolor{lime!10}
        \multicolumn{10}{l}{\textbf{Gated}} \\
        \hline
        \multirow{3}{*}{$\bm{\tau}_t\bm{G}_t$}
        & 68.70 & 95.55 & 95.55 & 83.46 & 91.49 & 88.66 & 88.29 & 73.57 & 85.66 \\
        & \textcolor{gray}{(97.3\%)} & \textcolor{gray}{(98.9\%)} & \textcolor{gray}{(100.1\%)} & \textcolor{gray}{(106.1\%)} & \textcolor{gray}{(98.9\%)} & \textcolor{gray}{(100.1\%)} & \textcolor{gray}{(98.2\%)} & \textcolor{gray}{(91.9\%)} & \textcolor{gray}{(98.9\%)} \\
        & \textcolor{red}{-0.32} & \textcolor{red}{-0.50} & \textcolor{cyan}{+0.03} & \textcolor{cyan}{+1.15} & \textcolor{red}{-0.59} & \textcolor{cyan}{+0.04} & \textcolor{red}{-0.41} & \textcolor{red}{-2.07} & \textcolor{red}{-0.33} \\
        \hline
    \end{tabular}
    }
    \caption{Individual task-vector performance before and after applying the
learned PSI-Gates on LLaMA-3.1-8B.
For each task $t$, $\bm{\tau}_t$ denotes the original task vector, while
$\bm{\tau}_t\bm{G}_t^{(K)}$ denotes its gated counterpart.
Each entry reports accuracy (\%) on task $t$ when the corresponding
task vector is applied individually to the base model.
Gray values in parentheses indicate the Task Recovery Rate (TRR, \%),
computed using $\bm{W}_{\mathrm{base}}$,
$\bm{W}_{\mathrm{base}}+\bm{\tau}_t$, and
$\bm{W}_{\mathrm{base}}+\bm{\tau}_t\bm{G}_t^{(K)}$, with the original task
vector serving as the task-specific reference.
The bottom row reports the accuracy difference
$\operatorname{ACC}_t(\bm{W}_{\mathrm{base}}+\bm{\tau}_t\bm{G}_t^{(K)})
-\operatorname{ACC}_t(\bm{W}_{\mathrm{base}}+\bm{\tau}_t)$.}
    \label{tab:gated_llama-3.1-8b}
\end{table}

Tables~\ref{tab:gated_clip}--\ref{tab:gated_llama-3.1-8b}
extend the analysis of individual task-vector preservation
to the remaining evaluated models.
The gated task vectors achieve average task recovery rates
of 97.1\% on CLIP ViT-B/32 and 92.8\%, 96.7\%, and
98.9\% on LLaMA-3.2-1B, LLaMA-3.2-3B, and LLaMA-3.1-8B,
respectively.
Although much of the fine-tuned performance is retained,
preservation varies across tasks and models, with some
tasks exhibiting noticeable accuracy decreases.
Thus, minimizing the layerwise surrogate preservation loss
does not guarantee preservation of end-to-end task accuracy.

Appendix~\ref{app:psi-gate-feasibility} provides a complementary
analysis of ideal-gate feasibility, input-statistic similarity,
and surrogate subspace overlap.
In the evaluated language-model settings, input statistics
show higher between-task similarity and smaller
within--between gaps than in ViT-B/32.
These observations suggest that separating task-specific
input representations may be more challenging, potentially
contributing to incomplete expert preservation.

\begin{comment}
Tables~\ref{tab:gated_clip}--\ref{tab:gated_llama-3.1-8b}
extend the analysis of individual task-vector preservation
to the remaining evaluated models.
Across CLIP ViT-B/32 and the three LLaMA models,
gated task vectors retain much of the performance gains acquired
through fine-tuning, although preservation is incomplete.
The effect varies across tasks and models:
some tasks maintain comparable accuracy or improve slightly,
whereas others exhibit noticeable decreases.
The layerwise surrogate preservation objective therefore
does not guarantee preservation of end-to-end task accuracy.

Appendix~\ref{app:psi-gate-feasibility} provides a complementary
analysis of ideal-gate feasibility, input-statistic similarity,
and surrogate subspace overlap.
In the evaluated language-model settings, input statistics show
higher between-task similarity and smaller within--between gaps
than in ViT-B/32.
These observations suggest that selectively preserving
task-specific inputs while suppressing other tasks' inputs
may be more challenging in these settings, providing a possible
contributing factor to incomplete expert preservation.
\end{comment}

\newpage
\section{Sensitivity Analysis of Finite-Step Gate Optimization}
\label{sec:hyperparameter_sensitivity}

\begin{figure}[ht]
    \centering
    \includegraphics[width=\linewidth]{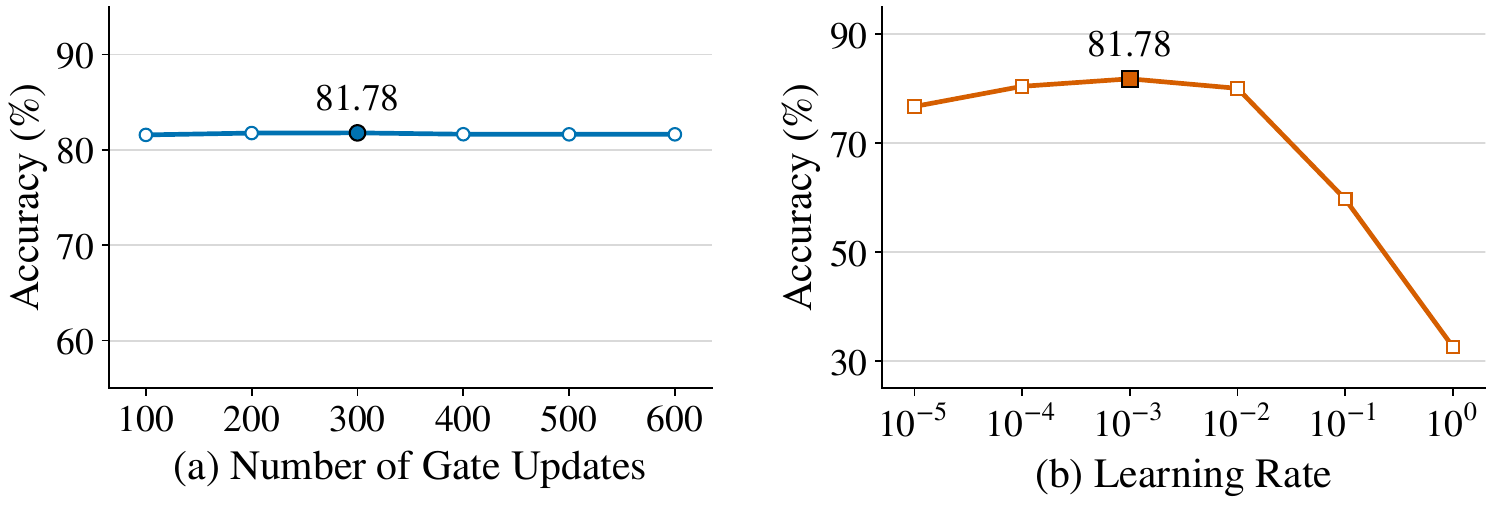}
    \caption{Sensitivity analysis of finite-step PSI-Gate optimization on
    LLaMA-3.1-8B, reporting average accuracy across eight tasks on their
    final evaluation splits. The left panel varies the number of gate
    updates $K$ with the learning rate fixed at $\zeta=10^{-3}$,
    while the right panel varies $\zeta$ with $K=300$.
    Identity initialization and Adam are fixed throughout.
    Filled markers indicate the default configuration used in our
    experiments.}
    \label{fig:hyperparameter_sensitivity1}
\end{figure}

Theorem~\ref{thm:finite_step_gate} characterizes finite-step identity
preservation under row-shared Adam-type updates.
To assess the practical sensitivity of GTA's entrywise Adam optimization,
Figure~\ref{fig:hyperparameter_sensitivity1} examines the number of
gate updates $K$ and learning rate $\zeta$ on LLaMA-3.1-8B.

We report average accuracy across eight tasks using the same final
evaluation splits as in the main experiments.
Keeping identity initialization and Adam fixed, we vary one
hyperparameter at a time around the default configuration of
$K=300$ and $\zeta=10^{-3}$.
The default configuration was fixed independently of these
sensitivity experiments, which were not used for
hyperparameter selection or retuning.

With $\zeta=10^{-3}$, varying $K$ from 100 to 600 keeps average
accuracy within approximately 81--82\%, with the default $K=300$
achieving 81.78\%.
Increasing $K$ provides no systematic improvement within this range.
These findings complement the ViT results in
Appendix~\ref{app:finite_step_beyond_gd}, where extending optimization
from $K=300$ to $K=1200$ reduces accuracy despite lowering the
PSI surrogate loss.
Together, these observations indicate robustness over the evaluated
LLaMA update budgets and show that further surrogate minimization
need not improve downstream performance.

With $K=300$, the default learning rate $\zeta=10^{-3}$
achieves 81.78\% accuracy, with comparable performance
at $10^{-4}$ and $10^{-2}$.
Accuracy is lower at $10^{-5}$ and decreases substantially
at $10^{-1}$ and further at $10^{0}$.
Thus, performance remains relatively stable over the
evaluated range of moderate learning rates, whereas
substantially larger learning rates degrade merging accuracy.
Overall, these results support the robustness of GTA's
default finite-step configuration within the evaluated
hyperparameter ranges.

\newpage
\section{Gate Initialization and the Suppression--Preservation Trade-off}
\label{sec:gate_init}

Theorem~\ref{thm:finite_step_gate} characterizes finite-step identity
preservation under row-shared Adam-type updates.
Motivated by this analysis, we compare Identity with Constant and Random
on LLaMA-3.1-8B and LLaMA-3.2-1B using GTA's entrywise Adam optimizer,
while keeping all other settings fixed.
Constant assigns the same value to every gate entry, whereas Random
samples each entry using the entry-wise statistics of the surrogate
input representation
$\widehat{\bm{H}}_t=\bm{V}_t\bm{\Sigma}_t$.
The three initialization schemes are defined as follows:
\begin{equation}
\begin{aligned}
\text{Identity:}\quad
& \bm{G}_t^{(0)} = \bm{I}, \\
\text{Constant:}\quad
& \bm{G}_t^{(0)}
  = \operatorname{Mean}\!\left(
      \lvert\widehat{\bm{H}}_t\rvert
    \right)
    \bm{1}_{d_{\mathrm{in}}\times d_{\mathrm{in}}}, \\
\text{Random:}\quad
& [\bm{G}_t^{(0)}]_{ij}
  = \operatorname{Mean}(\widehat{\bm{H}}_t)
  + \operatorname{Std}(\widehat{\bm{H}}_t)R_{ij},
  \qquad R_{ij}\sim\mathcal{N}(0,1).
\end{aligned}
\label{equ:init}
\end{equation}

Here, $\bm{1}_{d_{\mathrm{in}}\times d_{\mathrm{in}}}$ denotes the
all-ones matrix, and $\operatorname{Mean}(\cdot)$ and
$\operatorname{Std}(\cdot)$ denote the mean and standard deviation
over all entries of their matrix argument.
Identity applies no initial filtering, so
$\bm{\tau}_t\bm{G}_t^{(0)}=\bm{\tau}_t$.
Constant and Random construct the initial PSI-Gate from the magnitude
or distributional statistics of $\widehat{\bm{H}}_t$, respectively.

Under the assumptions of Theorem~\ref{thm:finite_step_gate},
let $\bm{G}_t^*$ and $\bm{S}$ be defined as in the theorem.
The row-wise polynomial representation extends to arbitrary
initialization as
\begin{equation}
    \bm{G}_t^{(K)}
    =
    \bm{G}_t^*
    +
    \sum_{j=1}^{d_{\mathrm{in}}}
    \bm{e}_j\bm{e}_j^\top
    (\bm{G}_t^{(0)}-\bm{G}_t^*)
    p_{t,j,K}(\bm{S}),
    \label{equ:finite_step_general_init}
\end{equation}
where $\bm{e}_j$ is the $j$th standard basis vector and
$p_{t,j,K}$ is the row-specific residual polynomial.
These polynomials depend on the realized adaptive scaling sequence,
which may itself vary with initialization.
For a fixed finite budget and realized scaling sequence,
$p_{t,j,K}(0)=1$, so the effect of initialization can persist
along sufficiently small-eigenvalue directions.
The experiments below examine this effect under entrywise Adam,
for which the same polynomial representation is not guaranteed.

\begin{comment}
For a fixed finite budget and scaling sequence,
$p_{t,j,K}(0)=1$, so initialization-dependent effects can persist
along sufficiently small-eigenvalue directions.
This does not imply monotone residual decay or convergence.
The experiments below evaluate initialization effects under
entrywise Adam without assuming this polynomial representation.
\end{comment}

To distinguish how initialization affects the two roles of a PSI-Gate,
we track the task-preservation and interference-suppression components
of the PSI surrogate loss separately:
\begin{equation}
\begin{aligned}
\mathcal{L}_{\mathrm{pre}}^{(t)}
    &= \left\lVert
       \bm{G}_t\widehat{\bm{H}}_t-\widehat{\bm{H}}_t
       \right\rVert_F^2, \\
\mathcal{L}_{\mathrm{sup}}^{(t)}
    &= \sum_{\substack{i\in\mathcal{T}\\i\neq t}}
       \left\lVert
       \bm{G}_t\widehat{\bm{H}}_i
       \right\rVert_F^2.
\end{aligned}
\label{equ:loss_divide}
\end{equation}

The task-preservation loss measures the distortion of task $t$'s
surrogate input representation, whereas the interference-suppression
loss measures the residual energy of the other tasks' surrogate
representations after gating.
Lower values indicate closer satisfaction of the corresponding ideal
PSI-Gate conditions in Eq.~\ref{equ:psi_ideal}.
Under Identity initialization,
$\bm{G}_t^{(0)}\widehat{\bm{H}}_t=\widehat{\bm{H}}_t$,
and hence $\mathcal{L}_{\mathrm{pre}}^{(t)}=0$ at the beginning
of optimization.
Constant and Random generally lack this exact initial preservation
property.

We track these loss components for both model sizes.
Because LLaMA-3.2-1B exhibits the same qualitative trajectories
as LLaMA-3.1-8B, we present the loss curves only for LLaMA-3.1-8B.
Downstream accuracies for both models are reported below.

\begin{figure}[ht]
    \centering
    \includegraphics[page=1,width=1\linewidth]{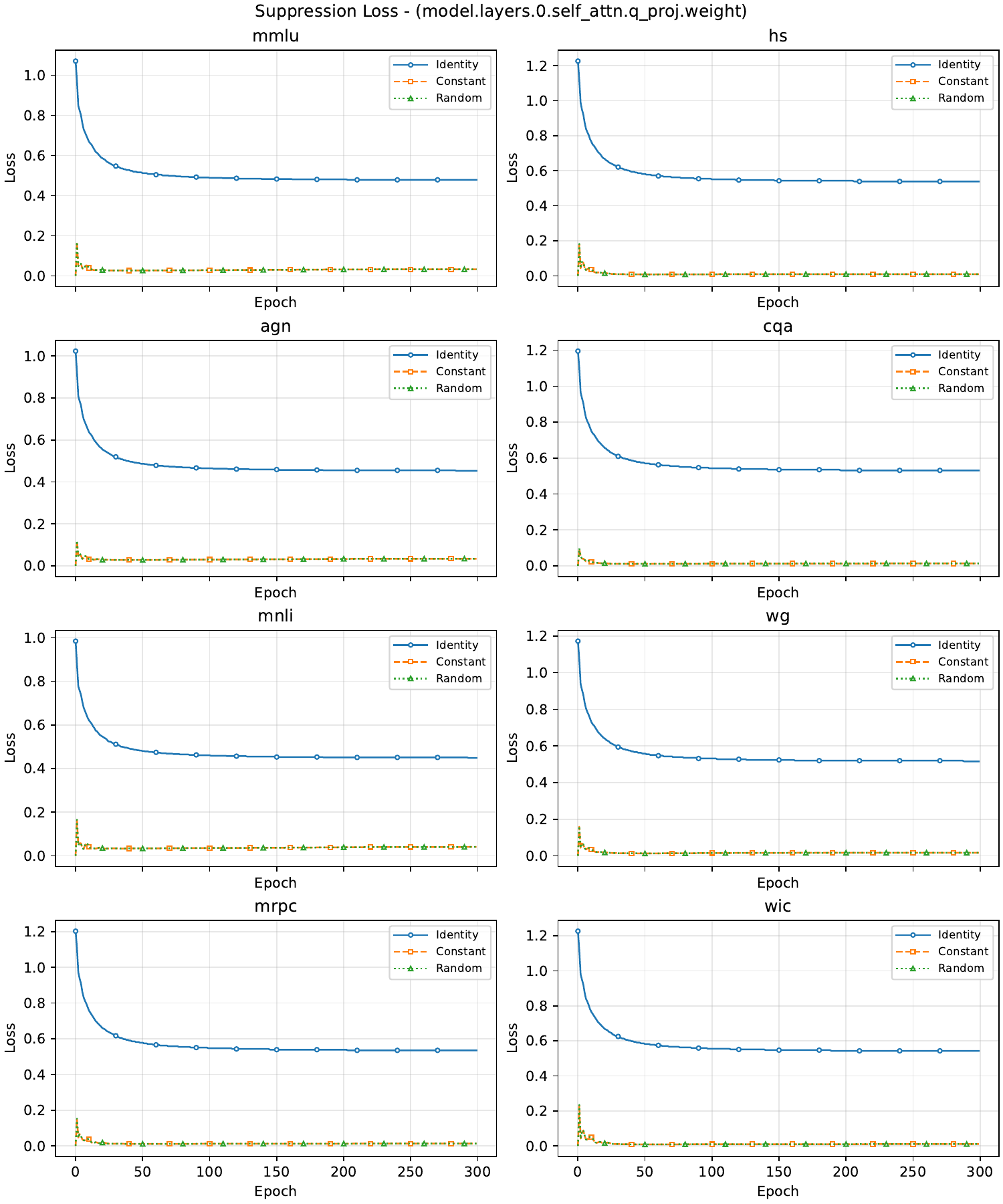}
    \caption{Suppression-loss trajectories for different gate initialization
    schemes on LLaMA-3.1-8B. Each panel corresponds to one task and reports
    the loss over 300 gate-update steps for
    \texttt{model.layers.0.self\_attn.q\_proj.weight}. Identity initialization
    generally yields a higher suppression loss than Constant and Random,
    indicating weaker suppression of surrogate input representations from other
    tasks.}
    \label{fig:suppression_loss}
\end{figure}

\clearpage

\begin{figure}[ht]
    \centering
    \includegraphics[page=2,width=1\linewidth]{figures/loss.pdf}
    \caption{Preservation-loss trajectories for different gate initialization
    schemes on LLaMA-3.1-8B. Each panel corresponds to one task and reports
    the loss over 300 gate-update steps for
    \texttt{model.layers.0.self\_attn.q\_proj.weight}. Because
    $\bm{G}_t^{(0)}=\bm{I}$, Identity starts with zero preservation loss and generally
    remains below Constant and Random throughout optimization, indicating
    better preservation of the target task's surrogate input representation.}
    \label{fig:preservation_loss}
\end{figure}

\clearpage

\begin{figure}[ht]
    \centering
    \includegraphics[page=3,width=1\linewidth]{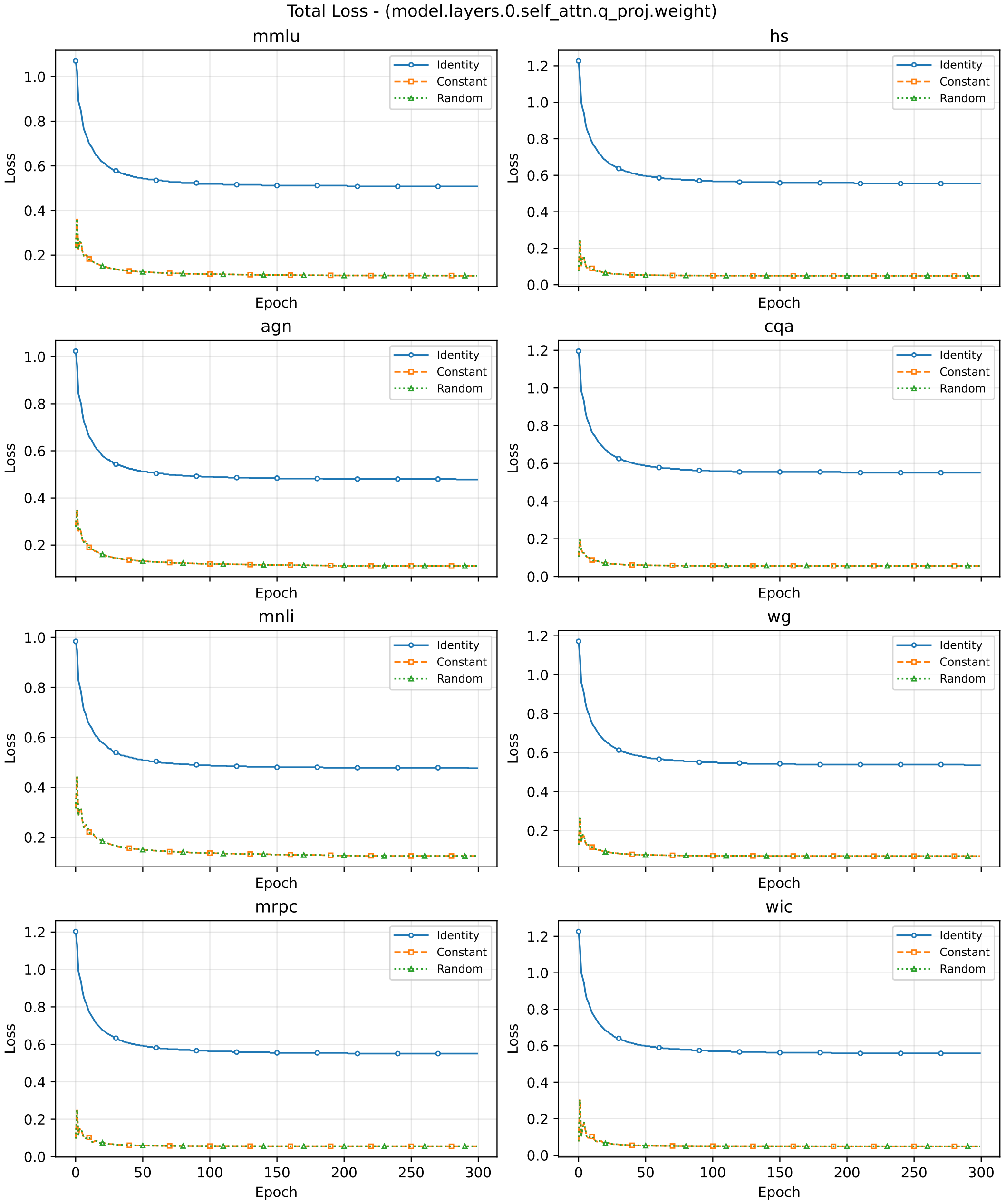}
    \caption{Total-loss trajectories for different gate initialization
    schemes on LLaMA-3.1-8B. The total loss is the sum of the suppression and
    preservation losses. Despite its lower preservation loss, Identity
    generally yields a higher total loss than Constant and Random because of
    its substantially larger suppression loss.}
    \label{fig:total_loss}
\end{figure}

\clearpage

\begin{table}[H]
    \centering
    \renewcommand{\arraystretch}{1.1}
    \resizebox{\textwidth}{!}{
    \begin{tabular}{l|cccccccc|c}
        \hline
        \rowcolor{red!10}
        \textbf{Method} & \textbf{MMLU} & \textbf{HS} & \textbf{AGN} & \textbf{CQA} & \textbf{MNLI} & \textbf{WG} & \textbf{MRPC} & \textbf{WiC} & \textbf{Avg.} \\
        \hline \hline
        \rowcolor{magenta!5}
        \multicolumn{10}{l}{\textbf{Non-Merged}} \\
        \hline
        \textit{Base} & 57.13 & 49.03 & 64.16 & 63.47 & 38.13 & 49.61 & 66.49 & 50.07 & 54.76 \\
        \hline
        \textit{Fine-Tuned} & 69.02 & 96.05 & 95.53 & 82.31 & 92.08 & 88.62 & 88.70 & 75.64 & 85.99 \\
        \hline \hline
        \rowcolor{magenta!5}
        \multicolumn{10}{l}{\textbf{Merged}} \\
        \hline
        \rowcolor{gray!8}
        \textbf{Identity} & 61.57 & 92.91 & 95.07 & 82.56 & 89.21 & 88.82 & 85.22 & 58.86 & \textbf{81.78} \\
        \hline
        Constant & 61.54 & 92.62 & 94.72 & 81.16 & 87.79 & 87.41 & 85.28 & 60.21 & 81.34 \\
        \hline
        Random & 61.50 & 92.61 & 94.70 & 81.24 & 87.75 & 87.35 & 84.99 & 60.00 & 81.27 \\
        \hline
    \end{tabular}
    }
    \caption{Downstream accuracy (\%) after merging eight natural language
    tasks with LLaMA-3.1-8B under different gate initialization schemes.
    Base and Fine-Tuned report the pre-trained model and the individual
    task-specific models before merging, respectively. Identity, Constant,
    and Random use the same GTA optimization settings and differ only in
    gate initialization. The best average performance among the three
    initialization schemes is shown in bold.}
    \label{tab:loss_llama-8b}
\end{table}

\begin{table}[H]
    \centering
    \renewcommand{\arraystretch}{1.1}
    \resizebox{\textwidth}{!}{
    \begin{tabular}{l|cccccccc|c}
        \hline
        \rowcolor{red!10}
        \textbf{Method} & \textbf{MMLU} & \textbf{HS} & \textbf{AGN} & \textbf{CQA} & \textbf{MNLI} & \textbf{WG} & \textbf{MRPC} & \textbf{WiC} & \textbf{Avg.} \\
        \hline \hline
        \rowcolor{magenta!5}
        \multicolumn{10}{l}{\textbf{Non-Merged}} \\
        \hline
        \textit{Base} & 27.65 & 25.03 & 31.32 & 21.29 & 35.45 & 49.42 & 66.49 & 50.00 & 38.33 \\
        \hline
        \textit{Fine-Tuned} & 49.28 & 84.45 & 95.03 & 71.74 & 88.58 & 70.48 & 86.72 & 71.79 & 77.26 \\
        \hline \hline
        \rowcolor{magenta!5}
        \multicolumn{10}{l}{\textbf{Merged}} \\
        \hline
        \rowcolor{gray!8}
        \textbf{Identity} & 43.96 & 74.73 & 90.79 & 66.42 & 59.62 & 68.92 & 75.01 & 57.29 & \textbf{67.09} \\
        \hline
        Constant & 44.66 & 74.94 & 90.42 & 65.77 & 55.34 & 67.46 & 73.51 & 56.29 & 66.05 \\
        \hline
        Random & 44.54 & 74.91 & 90.42 & 65.68 & 55.55 & 67.44 & 73.28 & 56.57 & 66.05 \\
        \hline
    \end{tabular}
    }
    \caption{Downstream accuracy (\%) after merging eight natural language
    tasks with LLaMA-3.2-1B under different gate initialization schemes.
    Base and Fine-Tuned report the pre-trained model and the individual
    task-specific models before merging, respectively. Identity, Constant,
    and Random use the same GTA optimization settings and differ only in
    gate initialization. The best average performance among the three
    initialization schemes is shown in bold.}
    \label{tab:loss_llama-1b}
\end{table}

Figures~\ref{fig:suppression_loss}--\ref{fig:total_loss}, shown for
LLaMA-3.1-8B, demonstrate that the initialization scheme changes the
optimization trade-off between suppression and preservation. Identity
produces a higher suppression loss but a lower preservation loss than Constant
and Random. Consequently, Identity also exhibits a higher total loss and does
not provide the lowest value of the aggregate surrogate objective. We observe
the same qualitative ordering for LLaMA-3.2-1B, whose corresponding curves are
omitted for concision. This behavior is qualitatively consistent with the
finite-step perspective in Eq.~\ref{equ:finite_step_general_init}: Identity
begins with an exact preservation property, and the effect of this initial
condition remains visible after a finite number of updates. Constant and
Random, by contrast, reach lower values of the aggregate surrogate loss within
the same optimization budget but do not retain the same
preservation-oriented bias.

Nevertheless, Tables~\ref{tab:loss_llama-8b}
and~\ref{tab:loss_llama-1b} show that Identity achieves the highest
average merged-model accuracy at both scales.
On LLaMA-3.1-8B, Identity reaches 81.78\%, compared with
81.34\% for Constant and 81.27\% for Random.
On LLaMA-3.2-1B, it reaches 67.09\%, compared with
66.05\% for both alternatives.
Thus, lower total PSI surrogate loss does not necessarily
translate into better downstream accuracy.
Together with the preservation-loss trajectories,
these results show that identity initialization
provides a more favorable preservation--suppression
balance than the evaluated alternatives.
This behavior is consistent with the finite-step
analysis, although the experiments use entrywise Adam
rather than row-shared adaptive scaling.

%Together with the preservation-loss trajectories, these findings support identity initialization as a preservation-oriented choice for GTA's finite-step Adam optimization.

\newpage
\paragraph{Comparison with Identity--ACTMat Interpolation}

To examine whether a simple bias toward the identity can reproduce
GTA's merging performance, we compare GTA with linear interpolation
between the identity and the closed-form ACTMat gates.
For each weight matrix, let $\bm{\tau}_t = \bm{W}_t - \bm{W}_{\mathrm{base}}$,
$\bm{C}_t = \bm{\tau}_t^\top \bm{\tau}_t$, and $\bm{S} = \sum_j \bm{C}_j$.
The task-vector-based ACTMat gate is
$\bm{G}_t^{\mathrm{ACTMat}} = \bm{C}_t \bm{S}^\dagger$,
where $\dagger$ denotes the Moore--Penrose pseudoinverse.
We define the interpolated gate as
\begin{equation}
    \bm{G}_t^{(\beta)}
    =
    (1-\beta)\bm{I} + \beta \bm{G}_t^{\mathrm{ACTMat}},
    \qquad \beta \in [0,1].
    \label{eq:identity_actmat_gate_interp}
\end{equation}
The resulting merged task vector is
\begin{equation}
    \begin{aligned}
        \bm{\tau}_{\mathrm{interp}}^{(\beta)}
        &=
        \sum_t \bm{\tau}_t \bm{G}_t^{(\beta)} \\
        &=
        (1-\beta)\sum_t \bm{\tau}_t
        + \beta \bm{\tau}_{\mathrm{ACTMat}},
    \end{aligned}
    \label{eq:identity_actmat_merge_interp}
\end{equation}
where
$\bm{\tau}_{\mathrm{ACTMat}}
= \sum_t \bm{\tau}_t \bm{G}_t^{\mathrm{ACTMat}}$.

We evaluate
$\beta \in \{0, 0.25, 0.5, 0.75, 0.9, 0.95, 0.99, 1\}$
in the eight-task settings of ViT-B/32 and LLaMA-3.2-1B,
using the same checkpoints and evaluation settings as in the main
experiments.
A single coefficient $\beta$ is shared across all tasks and weight
matrices, and the global merging coefficient is fixed at $\alpha=1$.
The merged weights are therefore
$\bm{W}_{\mathrm{base}}+\bm{\tau}_{\mathrm{interp}}^{(\beta)}$.
The endpoints $\beta=0$ and $\beta=1$ correspond to unscaled
Task Arithmetic and ACTMat, respectively.

\begin{table}[htbp]
    \centering
    \begin{tabular}{l|rr}
        \hline
        \rowcolor{gray!25}
        \textbf{Setting} & \textbf{ViT-B/32} & \textbf{LLaMA-3.2-1B} \\
        \hline
        $\beta=0$ (unscaled TA) & 19.25 & 39.06 \\
        $\beta=0.25$           & 30.48 & 42.23 \\
        $\beta=0.5$            & 45.48 & 50.27 \\
        $\beta=0.75$           & 66.51 & 59.99 \\
        $\beta=0.9$            & 78.04 & 64.39 \\
        $\beta=0.95$           & 80.88 & 65.24 \\
        $\beta=0.99$           & 82.51 & 65.61 \\
        $\beta=1$ (ACTMat)     & 82.83 & 65.64 \\
        \hline
        \rowcolor{gray!8}
        \textbf{GTA} & \textbf{86.51} & \textbf{67.09} \\
        \hline
    \end{tabular}
    \caption{
        Comparison of identity--ACTMat interpolation and GTA.
        Each entry reports the unweighted mean accuracy (\%)
        across eight tasks.
        The global merging coefficient is fixed at $\alpha=1$.
        The best accuracy for each model is shown in bold.
    }
    \label{tab:identity_actmat_interpolation}
\end{table}

Table~\ref{tab:identity_actmat_interpolation}
shows that accuracy increases with $\beta$ over
the tested values, with ACTMat ($\beta=1$)
achieving the highest interpolation accuracy
in both settings.

GTA further improves accuracy by 3.68 percentage
points on ViT-B/32 and 1.45 points on LLaMA-3.2-1B.
Thus, a single shared interpolation coefficient
between identity and ACTMat does not reproduce
GTA's performance in these settings.
These results indicate that GTA's gains cannot
be explained solely by the evaluated static
identity--ACTMat interpolation.

\begin{comment}

Table~\ref{tab:identity_actmat_interpolation} shows that average
accuracy increases with $\beta$ over the tested values for both models,
with the best interpolation result attained at $\beta=1$, corresponding
to ACTMat.
GTA exceeds this result by 3.68 percentage points on ViT-B/32
and 1.45 percentage points on LLaMA-3.2-1B.
Thus, in these two eight-task settings with $\alpha=1$,
linear interpolation between identity and ACTMat gates using a single
shared coefficient does not reproduce GTA's average performance
over the tested coefficient range.
These results complement the initialization analysis by showing that
the performance obtained through finite-step optimization from identity
is not recovered by the evaluated static interpolation.
\end{comment}

\newpage
\section{Feasibility of Ideal PSI-Gates under Subspace Overlap}
\label{app:psi-gate-feasibility}

\paragraph{Feasibility of ideal PSI-Gates.}
The ideal conditions in Eq.~\ref{equ:psi_ideal} describe a design
objective whose exact realizability depends on the task subspaces.
Let $\mathcal{S}_t=\operatorname{col}(\bm{H}_t)$ and
$\mathcal{S}_{-t}=\sum_{j\in\mathcal{T},\,j\ne t}\mathcal{S}_j$.
An unrestricted linear gate that preserves every vector in
$\mathcal{S}_t$ and maps every vector in $\mathcal{S}_{-t}$ to zero
exists if and only if
\begin{equation}
    \mathcal{S}_t\cap\mathcal{S}_{-t}=\{\bm{0}\}.
    \label{eq:psi-gate-feasibility}
\end{equation}
Necessity follows because a shared nonzero direction would have
to be both preserved and mapped to zero.
For sufficiency, a trivial intersection makes the decomposition
$\bm{x}=\bm{u}+\bm{v}$, with $\bm{u}\in\mathcal{S}_t$ and
$\bm{v}\in\mathcal{S}_{-t}$, unique.
Hence, $\bm{G}_t(\bm{u}+\bm{v})=\bm{u}$ defines a linear map on
$\mathcal{S}_t+\mathcal{S}_{-t}$ that can be extended to the entire
input space.
For any shared nonzero vector
$\bm{x}\in\mathcal{S}_t\cap\mathcal{S}_{-t}$,
\begin{equation}
    \|\bm{G}_t\bm{x}-\bm{x}\|_2^2
    +\|\bm{G}_t\bm{x}\|_2^2
    =
    2\left\|\bm{G}_t\bm{x}-\frac{\bm{x}}{2}\right\|_2^2
    +\frac{1}{2}\|\bm{x}\|_2^2
    \ge \frac{1}{2}\|\bm{x}\|_2^2,
    \label{eq:psi-gate-shared-direction}
\end{equation}
so preservation and suppression cannot both be exact on that
direction.
The same criterion applies to surrogate subspaces after replacing
$\operatorname{col}(\bm{H}_t)$ with
$\operatorname{col}(\widehat{\bm{H}}_t)$.
It must be applied separately to actual-input and surrogate
spaces, which need not coincide.

In particular, if a task vector $\bm{\tau}_t$
has full column rank, then
$\operatorname{col}(\widehat{\bm{H}}_t)
=\mathbb{R}^{d_{\mathrm{in}}}$.
In the presence of another nonzero task
subspace, exact preservation and suppression
cannot be achieved simultaneously.
Thus, the ideal conditions are not assumed
to be jointly feasible in general;
the PSI surrogate loss instead balances
the two objectives.

\paragraph{Analysis setup.}
We examine six attention/MLP weight matrices from the early,
middle, and final transformer blocks of CLIP ViT-B/32 and
LLaMA-3.2-1B, each with eight tasks, and Qwen2-7B with five tasks.
For the actual-input analysis, we sample 100 training examples
per task with seed 42 and collect activations from the corresponding
fine-tuned expert.
We mean-pool token activations to obtain one input vector per
sample, excluding padding tokens for the LLMs and including the
CLS token for ViT.
The LLM inputs contain prompts without the answers.
We denote the resulting input matrices by $\widetilde{\bm{H}}_t$
to distinguish these sampled checkpoint activations from
training-path activations.
Real activations are used only for post-hoc analysis;
standard GTA learns gates solely from task-vector-derived
surrogates.

\paragraph{Similarity of actual input statistics.}
We partition each task's fixed 100 samples into two disjoint
groups of 50, with input matrices
$\widetilde{\bm{H}}_t^{(A)}$ and
$\widetilde{\bm{H}}_t^{(B)}$.
For each group, we define the uncentered second-order statistic
\begin{equation}
    \widetilde{\bm{C}}_t^{(a)}
    =
    \frac{1}{50}
    \widetilde{\bm{H}}_t^{(a)}
    \bigl(\widetilde{\bm{H}}_t^{(a)}\bigr)^\top,
    \qquad a\in\{A,B\}.
    \label{eq:psi-gate-input-statistics}
\end{equation}
At the same weight-matrix location, we compare these statistics
using Frobenius cosine similarity:
\begin{equation}
    s_{i,j}
    =
    \frac{
        \langle
            \widetilde{\bm{C}}_i^{(A)},
            \widetilde{\bm{C}}_j^{(B)}
        \rangle_F
    }{
        \|\widetilde{\bm{C}}_i^{(A)}\|_F
        \|\widetilde{\bm{C}}_j^{(B)}\|_F
    }.
    \label{eq:psi-gate-input-similarity}
\end{equation}
Within-task similarity uses $i=j$, whereas between-task similarity
uses $i\ne j$.
For each split, we average equally over the corresponding task
pairs and six matrices, and then average over ten sample splits
generated with split seed 42.

\begin{table}[htbp]
    \centering
    \small
    \begin{tabular}{l|rr|r}
        \hline
        \rowcolor{gray!25}
        \textbf{Model} & \textbf{Within-task} & \textbf{Between-task} & \textbf{Gap} \\
        \hline
        ViT-B/32     & 0.9676 & 0.5312 & 0.4364 \\
        LLaMA-3.2-1B & 0.9926 & 0.6711 & 0.3215 \\
        Qwen2-7B     & 0.9978 & 0.7444 & 0.2534 \\
        \hline
    \end{tabular}
    \caption{
        Frobenius cosine similarity of uncentered second-order
        input statistics collected from fine-tuned experts.
        Each group contains 50 samples.
        Results are averaged over task pairs, six weight matrices
        per model, and ten splits of the fixed 100 samples per task.
        Gap denotes within-task minus between-task similarity.
    }
    \label{tab:psi-gate-input-statistic-similarity}
\end{table}

\paragraph{Surrogate subspace overlap.}
We use a separate geometric diagnostic to examine alignment
between task-vector-derived surrogate subspaces at the same six
matrices.
For $r\in\{32,64,128\}$, let $\bm{V}_{t,r}$ contain the top-$r$
right singular vectors of task vector $\bm{\tau}_t$, and let
$\bm{Q}_{t,r}$ be their QR-orthonormalized basis.
With $n=|\mathcal{T}|$, we measure pairwise overlap and its
task-wise average as
\begin{equation}
    O_{t,j}(r)
    =
    \frac{
        \|\bm{Q}_{t,r}^{\top}\bm{Q}_{j,r}\|_F^2
    }{r},
    \qquad
    \overline O_t(r)
    =
    \frac{1}{n-1}
    \sum_{\substack{j\in\mathcal{T}\\j\ne t}}O_{t,j}(r).
    \label{eq:psi-gate-subspace-overlap}
\end{equation}
Here, $O_{t,j}(r)$ is the mean squared cosine of the principal
angles between the two subspaces.
For independently and uniformly sampled $r$-dimensional subspaces
in a $d$-dimensional input space, its expectation is $r/d$.
This metric measures pairwise nonorthogonality.
It does not directly test the intersection condition in
Eq.~\ref{eq:psi-gate-feasibility}: nonorthogonal subspaces can
have a trivial intersection, and pairwise alignment does not
determine the intersection of one task subspace with the sum of
all other task subspaces.

\paragraph{Preservation and suppression diagnostics.}
We hold the learned gates fixed across analysis ranks, without
retraining, and evaluate them on the truncated surrogates
$\widehat{\bm{H}}_{j,r}
=\bm{V}_{j,r}\bm{\Sigma}_{j,r}$:
\begin{equation}
    \begin{aligned}
        P_t(r)
        &=
        \frac{
            \|\bm{G}_t\widehat{\bm{H}}_{t,r}
            -\widehat{\bm{H}}_{t,r}\|_F^2
        }{
            \|\widehat{\bm{H}}_{t,r}\|_F^2
        },\\
        R_{\mathrm{other},t}(r)
        &=
        \frac{1}{n-1}
        \sum_{\substack{j\in\mathcal{T}\\j\ne t}}
        \frac{
            \|\bm{G}_t\widehat{\bm{H}}_{j,r}\|_F^2
        }{
            \|\widehat{\bm{H}}_{j,r}\|_F^2
        }.
    \end{aligned}
    \label{eq:psi-gate-overlap-diagnostics}
\end{equation}
Lower $P_t$ indicates better preservation, whereas lower
$R_{\mathrm{other},t}$ indicates stronger suppression.
QR-orthonormalized bases are used only for overlap measurement;
gate diagnostics use the original
$\bm{V}_{j,r}\bm{\Sigma}_{j,r}$.
For each matrix and rank, we compute Pearson correlations across
tasks between $\overline O_t$ and either $P_t$ or
$R_{\mathrm{other},t}$.
Their medians across the six matrices are denoted by $\rho_P$
and $\rho_R$, respectively.

\begin{table}[htbp]
    \centering
    \begin{tabular}{l|r|rrrr}
        \hline
        \rowcolor{gray!25}
        \textbf{Model} & \textbf{Rank} & \textbf{Overlap} & \textbf{Random} & $\bm{\rho_P}$ & $\bm{\rho_R}$ \\
        \hline
        & 32  & 0.1596 & 0.0417 & $-0.150$ & $0.437$ \\
        ViT-B/32 & 64  & 0.2329 & 0.0833 & $0.112$  & $0.478$ \\
        & 128 & 0.3370 & 0.1667 & $0.275$  & $0.392$ \\
        \hline
        & 32  & 0.1850 & 0.0156 & $0.795$ & $-0.203$ \\
        LLaMA-3.2-1B & 64  & 0.1500 & 0.0313 & $0.753$ & $-0.234$ \\
        & 128 & 0.1465 & 0.0625 & $0.550$ & $-0.126$ \\
        \hline
        & 32  & 0.2029 & 0.0089 & $0.733$ & $0.388$ \\
        Qwen2-7B & 64  & 0.1658 & 0.0179 & $0.638$ & $0.520$ \\
        & 128 & 0.1420 & 0.0357 & $0.534$ & $0.563$ \\
        \hline
    \end{tabular}
    \caption{
        Surrogate subspace overlap and its association with gate
        preservation and suppression.
        Overlap is averaged equally over tasks and six weight
        matrices.
        Random is the matrix-averaged expectation $r/d_m$ for
        independent random subspaces, where $d_m$ is the input
        dimension of matrix $m$.
        $\rho_P$ and $\rho_R$ are the median, across six matrices,
        of Pearson correlations computed across tasks with
        preservation error and other-task residual energy,
        respectively.
    }
    \label{tab:psi-gate-subspace-overlap}
\end{table}

\paragraph{Results and interpretation.}
Table~\ref{tab:psi-gate-input-statistic-similarity} shows higher
within-task than between-task similarity in all three models.
Both language-model settings exhibit higher between-task
similarity and smaller within--between gaps than ViT-B/32.
This suggests that selective preservation and suppression may
be more challenging in these settings, providing a possible
contributing factor to the limited gains and incomplete expert
preservation observed on language tasks.

Table~\ref{tab:psi-gate-subspace-overlap} shows above-random
surrogate overlap for all evaluated models and ranks.
Median preservation-error correlations are positive at every
rank for both LLMs, but change sign across ranks for ViT-B/32.
Residual-energy correlations are positive for ViT-B/32 and
Qwen2-7B, but negative for LLaMA-3.2-1B.
Thus, greater overlap is not consistently associated with both
larger preservation errors and weaker suppression across models.

These diagnostics characterize subspace alignment and its
association with gate behavior, rather than directly establishing
the feasibility of the full surrogate subspaces.
When the feasibility condition is violated, the preservation
and suppression components of the PSI surrogate loss cannot
both be zero.
GTA therefore seeks approximate preservation and suppression
through the two-term objective, without assuming that exact
ideal PSI-Gates exist.

\begin{comment}
\paragraph{Results and interpretation.}
Table~\ref{tab:psi-gate-input-statistic-similarity} shows higher
within-task than between-task similarity in all three models.
Both language-model settings exhibit higher between-task
similarity and smaller within--between gaps than ViT-B/32.
This suggests that selective preservation and suppression may
be more challenging in these settings, providing a possible
contributing factor to the limited gains and incomplete expert
preservation observed on language tasks.

Table~\ref{tab:psi-gate-subspace-overlap} shows above-random
surrogate overlap for all evaluated models and ranks.
Median preservation-error correlations are positive at every
rank for both LLMs, but change sign across ranks for ViT-B/32.
Residual-energy correlations are positive for ViT-B/32 and
Qwen2-7B, but negative for LLaMA-3.2-1B.
Thus, greater overlap is not consistently associated with both
larger preservation errors and weaker suppression across models.

When the surrogate subspaces violate the feasibility condition,
the preservation and suppression components of the PSI surrogate
loss cannot both be zero.
GTA therefore seeks approximate preservation and suppression
through the two-term objective, without assuming that exact
ideal PSI-Gates exist.
\end{comment}

\newpage
\section{Computational Cost and Runtime Comparison}
\label{app:runtime_comparison}

\paragraph{Experimental setup.}
We evaluate the computational cost of GTA in terms of
merging runtime and peak GPU memory usage.
All measurements are conducted on a single NVIDIA RTX
A6000 GPU.
For merging methods, task vectors are stored on CPU
and transferred to GPU matrix by matrix.
Runtime is measured from the first CPU-to-GPU transfer
until the final merged-weight transfer back to CPU,
including merging computation, data transfers, and
CUDA synchronization.
We exclude model loading, CPU task-vector construction,
addition of merged updates to base weights, saving,
and evaluation.
GPU memory is measured using PyTorch peak allocated
memory, excluding CPU-offloaded storage and CUDA
allocations outside the PyTorch allocator.
Each configuration is measured once.

\paragraph{Comparison with existing merging methods.}
We first compare WUDI, ACTMat, and GTA using all
two-dimensional attention and MLP weights in the first
Transformer block.
The comparison covers six matrices for ViT-B/32 and
seven matrices for each language model.
We merge eight tasks for ViT-B/32 and the three LLaMA
models, and five tasks for Qwen2-7B.
The methods use their respective hyperparameters
described in Section~4.1, with FP32 precision for
ViT-B/32 and BF16 precision for language models.

\begin{table}[H]
    \centering
    \begin{tabular}{l|rr|rr|rr}
        \hline
        \rowcolor{gray!25}
        & \multicolumn{2}{c|}{\textbf{WUDI}}
        & \multicolumn{2}{c|}{\textbf{ACTMat}}
        & \multicolumn{2}{c|}{\textbf{GTA}} \\
        \cline{2-7}
        \rowcolor{gray!25}
        \multirow{-2}{*}{\textbf{Model}}
        & \textbf{Time} & \textbf{Mem.}
        & \textbf{Time} & \textbf{Mem.}
        & \textbf{Time} & \textbf{Mem.} \\
        \hline
        ViT-B/32
        & 16.08 & 1.59
        & 1.87 & 0.58
        & 92.57 & 2.08 \\
        LLaMA-3.2-1B
        & 44.64 & 5.61
        & 24.84 & 4.32
        & 512.46 & 7.36 \\
        LLaMA-3.2-3B
        & 74.75 & 5.91
        & 30.08 & 4.73
        & 639.02 & 7.59 \\
        LLaMA-3.1-8B
        & 272.17 & 17.41
        & 138.52 & 13.58
        & 2589.67 & 22.71 \\
        Qwen2-7B
        & 242.91 & 18.37
        & 404.35 & 16.88
        & 2060.14 & 23.89 \\
        \hline
    \end{tabular}%
    \caption{Merging runtime (Time, seconds) and peak
    allocated GPU memory (Mem., GiB) for the first
    Transformer block.
    Each entry is measured in a single run and includes
    merging computation and CPU--GPU transfers.}
    \label{tab:runtime_firstblock}
\end{table}

Table~\ref{tab:runtime_firstblock} shows that GTA
requires more runtime and GPU memory than WUDI and
ACTMat across all evaluated settings.
This additional cost arises from the dense PSI-Gates,
each containing $d^2$ parameters for input dimension
$d$, together with Adam's moment states and iterative
gate optimization.

\paragraph{Effect of optimization steps on computational cost.}
To examine the trade-off between merging accuracy and
computational cost, we evaluate GTA with
$K \in \{10,20,30,40,50\}$ Adam updates on ViT-B/32
with eight tasks.
All experiments use FP32 precision, learning rate
$\zeta=10^{-3}$, merging coefficient $\alpha=1$,
and seed 42.
Unlike the first-block comparison, this experiment
measures merging across the entire vision encoder.
We include ACTMat as a closed-form reference.

\begin{table}[H]
    \centering
    \begin{tabular}{l|rrr}
        \hline
        \rowcolor{gray!25}
        \textbf{Method} & \textbf{ACC (\%)} & \textbf{Time (s)} & \textbf{Mem. (GiB)} \\
        \hline
        ACTMat        & 82.83 & 19.58  & 0.580 \\
        GTA ($K=10$)  & 74.67 & 69.18  & 2.081 \\
        GTA ($K=20$)  & 85.29 & 124.11 & 2.081 \\
        GTA ($K=30$)  & 83.46 & 178.74 & 2.081 \\
        GTA ($K=40$)  & 83.06 & 233.57 & 2.081 \\
        GTA ($K=50$)  & 85.33 & 288.39 & 2.081 \\
        \hline
    \end{tabular}
    \caption{Average accuracy and full vision-encoder
    merging costs on ViT-B/32 with eight tasks under
    different numbers of Adam updates.
    Runtime excludes model loading, CPU task-vector
    construction, base-weight addition, evaluation,
    and saving.
    Mem. denotes peak allocated GPU memory.}
    \label{tab:runtime_steps}
\end{table}

A strictly matched-budget comparison is not
straightforward because ACTMat computes a closed-form
solution, whereas GTA performs iterative optimization.
We therefore examine how reducing the number of
optimization steps affects GTA's computational cost
and merging accuracy.

As shown in Table~\ref{tab:runtime_steps}, GTA with
$K=20$ achieves 85.29\% average accuracy, exceeding
ACTMat by 2.46 percentage points while requiring
124.11 seconds.
Compared with $K=50$, it reduces runtime by
approximately 57\% with only a 0.04 percentage-point
accuracy decrease.
Although accuracy does not improve monotonically
with the number of updates, these results indicate
that short finite-step optimization can retain strong
merging performance while substantially reducing
the additional computational cost.

\paragraph{Comparison with multi-task learning.}
To provide practical context for GTA's additional
merging cost, we compare full-model GTA merging
with a five-epoch multi-task learning (MTL) reference
on ViT-B/32, ViT-B/16, and ViT-L/14 with eight tasks.

MTL starts from the original base model and uses
all 232,151 training samples, shuffled each epoch.
We use Adam with learning rate $10^{-5}$, batch
size 64, and FP32 precision, without task balancing,
validation, warmup, or learning-rate scheduling.
Both methods are evaluated on the same RTX A6000 GPU.

\begin{table}[H]
    \centering
    \begin{tabular}{l|rrr|rrr}
        \hline
        \rowcolor{gray!25}
        & \multicolumn{3}{c|}{\textbf{MTL (5 epochs)}}
        & \multicolumn{3}{c}{\textbf{GTA}} \\
        \cline{2-7}
        \rowcolor{gray!25}
        \multirow{-2}{*}{\textbf{Model}}
        & \textbf{Time} & \textbf{Mem.} & \textbf{ACC}
        & \textbf{Time} & \textbf{Mem.} & \textbf{ACC} \\
        \hline
        ViT-B/32
        & 41.06 & 3.36 & 85.71
        & 18.50 & 2.08 & 86.51 \\
        ViT-B/16
        & 144.64 & 10.06 & 89.08
        & 18.54 & 2.08 & 90.28 \\
        ViT-L/14
        & 596.94 & 34.33 & 91.57
        & 82.89 & 3.69 & 93.09 \\
        \hline
    \end{tabular}%
    \caption{Reference comparison between five-epoch
    MTL and full-model GTA merging on eight vision tasks.
    Time is measured in minutes, Mem. denotes peak
    allocated GPU memory (GiB), and ACC denotes
    average accuracy (\%).
    The comparison measures additional computation
    under the assumption that task-specific expert
    checkpoints are already available.}
    \label{tab:runtime_mtl}
\end{table}

Table~\ref{tab:runtime_mtl} reports MTL training
time, including batch loading, and GTA merging time,
including CPU--GPU transfers.
Both measurements exclude model loading, saving,
and evaluation.
GTA additionally excludes the cost of training
the individual experts, constructing task vectors
on CPU, and adding merged updates to the base weights.
Thus, this comparison represents the additional
computational cost of checkpoint consolidation
rather than the total cost of producing the experts.

Under this checkpoint-reuse setting, GTA achieves
0.80--1.52 percentage points higher average accuracy
than the evaluated five-epoch MTL reference while
requiring less additional runtime and peak GPU memory.

\paragraph{Discussion.}
Although GTA incurs higher offline computational
costs than the compared data-free merging methods,
the results demonstrate its practical value when
existing task-specific checkpoints can be reused.
In this setting, GTA consolidates the checkpoints
without accessing the original task data and
requires less additional computation than the
evaluated MTL reference.

Furthermore, PSI-Gate optimization is performed
entirely offline, and the learned gates are absorbed
into the merged task vectors.
Therefore, GTA introduces neither additional gate
computation nor input-dependent routing at inference
time.
These advantages make GTA a practical option despite
its higher merging-time cost.

Structured or low-rank gate parameterizations may
further reduce the memory and optimization costs of
dense PSI-Gates.
However, such constraints may also affect gate
expressiveness, and the trade-off between computational
efficiency and merging performance remains an
important direction for future work.

\end{document}